\documentclass[10pt,twocolumn,letterpaper]{article}

 \usepackage[pagenumbers]{cvpr} 

\usepackage{multirow}
\usepackage{makecell}
\usepackage{bm}
\usepackage{rotating}
\usepackage{adjustbox}
\usepackage{algorithm}
\usepackage{algpseudocode}
\usepackage{tikz}
\usepackage{colortbl}   
\graphicspath{{figures/}}   
\usetikzlibrary{arrows.meta,positioning,calc,fit,backgrounds,shapes.geometric,decorations.pathreplacing,patterns}
\usepackage{amsthm}
\usepackage{thmtools}
\usepackage{etoc}

\theoremstyle{plain}

\theoremstyle{definition}

\definecolor{refgray}{gray}{0.45}
\definecolor{prelimgray}{gray}{0.55}
\definecolor{upgreen}{rgb}{0.0,0.45,0.25}
\definecolor{downred}{rgb}{0.75,0.15,0.1}
\newcommand{\best}[1]{\textbf{#1}}
\newcommand{\second}[1]{\underline{#1}}

\newcommand{\rot}[1]{\rotatebox{60}{#1}}

\definecolor{nfpblue}{HTML}{2A78D6}
\definecolor{nfporange}{HTML}{EB6834}
\definecolor{nfpaqua}{HTML}{1BAF7A}
\definecolor{nfpink}{HTML}{0B0B0B}
\definecolor{nfpmuted}{HTML}{6B6A66}
\definecolor{nfpgrid}{HTML}{E4E3DF}
\definecolor{nfpdark}{HTML}{52514E}
\definecolor{phpos}{HTML}{C98A0A}   
\definecolor{phneg}{HTML}{4D5BB8}   
\definecolor{camgreen}{HTML}{009E73}  
\definecolor{genred}{HTML}{D55E00}    

\newcommand{\methodname}{\textcolor{nfpblue}{ESPER}\xspace}
\newcommand{\methodlong}{Exact Scale and Phase Evidence from Residuals\xspace}
\newcommand{\stepbadge}[1]{%
  \tikz[baseline=-0.7ex]{%
    \node[
      circle,
      fill=nfpdark,
      text=white,
      font=\small\bfseries,
      inner sep=1pt
    ] {#1};
  }%
}
\newcommand{\step}[1]{({step \stepbadge{#1} in \cref{fig:teaser}})}

\DeclareMathOperator*{\argmin}{arg\,min}

\newcommand{\uu}{\bm{u}}
\newcommand{\lam}{\lambda}
\newcommand{\SSq}{\mathrm{SS}}
\newcommand{\df}{\nu}
\newcommand{\LRT}{\Lambda}
\newcommand{\ofs}{OpenFake-core\xspace}

\definecolor{pink}{RGB}{249,168,212} 
\definecolor{orange}{RGB}{255, 127, 0}
\definecolor{verdescuro}{RGB}{0, 100, 0}
\definecolor{white}{RGB}{255, 255, 255}

\definecolor{cvprblue}{rgb}{0.21,0.49,0.74}
\usepackage[pagebackref,breaklinks,colorlinks,allcolors=cvprblue]{hyperref}

\newcommand{\noind}[0]{\par \noindent}
\newcommand{\noindpar}[1]{\noind {\bf #1}}

\AtEndPreamble{%
  \crefname{appendix}{Supp.}{Supp.}\Crefname{appendix}{Supplementary}{Supplementary}
  \crefname{subappendix}{Supp.}{Supp.}\Crefname{subappendix}{Supplementary}{Supplementary}
  \crefname{subsubappendix}{Supp.}{Supp.}\Crefname{subsubappendix}{Supplementary}{Supplementary}}

\def\confName{CVPR}
\def\confYear{2027}

\title{I've Seen Noise You People Wouldn't Believe: A Training-Free \\Quadtree-based Approach for Detecting AI-Generated Images}

\author{Erik Nielsen\thanks{Equal contribution.}\textsuperscript{ }\thanks{Corresponding author: \texttt{erik.nielsen@unitn.it}} \quad
Carlotta Giacchetta\footnotemark[1] \quad
Marcus Vukojevic\footnotemark[1] \quad
Giovanni Iacca\\
University of Trento\\
{\tt\small \{erik.nielsen, carlotta.giacchetta, marcus.vukojevic, giovanni.iacca\}@unitn.it}
}

\makeatletter
\patchcmd{\@ShipoutPicture}
  {\bgroup}
  {\bgroup\everypar{}}
  {}
  {\PackageError{cvpr-fix}{Shipout patch failed}{}}
\makeatother
\begin{document}
\etocdepthtag.toc{main}
\maketitle


\begin{abstract}
Advances in generative models have made synthetic images increasingly difficult to recognise by their appearance alone. Detecting generated images reliably entails keeping pace with evolving generators, which can require frequent detector updates. In this regard, training-free methods offer a promising alternative, but often depend on large pretrained networks. We argue that detection can instead rely directly on the image's noise residual, without requiring a neural encoder. To this end, we propose \methodname (\methodlong), a hypothesis test that checks whether an image's noise residual is consistent with that of camera photographs. The test statistic combines two sources of evidence to make a decision. The former, Scale Evidence, is how the variance of the noise residual is distributed across the levels of a quadtree. The latter, Phase Evidence, measures periodic patterns in the residual. We also show that the same quadtree used for the statistic defines a Gaussian model that supports exact queries. These queries let us inspect noise structure across scales and regions and compare it with a reference built from camera photographs. Among training-free detectors, \methodname has the best detection performance over thirteen benchmarks. It is also the fastest method at inference, $8\times$ faster than the next fastest training-free detector.
\end{abstract}


\section{Introduction}
\label{sec:intro}

\begin{figure*}[t]
  \centering
\def\tzCamTile{0.25}\def\tzCamLRT{0.71}\def\tzCamP{0.36}\def\tzCamC{{90,3,51,46,86,209}}\def\tzCamR{{-0.25,0.09,0.65,1.13,2.35,4.32}}
\def\tzCamPh{{0.410,-0.104,-0.152,-0.154,0.054,-0.031,-0.045,0.022,0.034,-0.116,-0.091,0.173}}\def\tzCamPs{0.38}\def\tzCamPp{0.9}
\def\tzGenTile{0.79}\def\tzGenLRT{0.015}\def\tzGenP{0.028}\def\tzGenC{{751,16,69,196,165,798}}\def\tzGenR{{-0.79,0.20,0.74,1.95,2.87,5.61}}
\def\tzGenPh{{-0.018,-0.022,0.037,0.004,-0.022,-0.025,0.047,-0.000,-0.019,-0.017,0.037,-0.001}}\def\tzGenPs{0.075}\def\tzGenPp{0.11}
\def\tzGenName{Midjourney v5}\def\tzCmax{798}\def\tzNref{540}\def\tzNcam{555}\def\tzNgen{6{,}000}\def\tzFlagged{24}\def\tzRmax{5.61}
\def\tzCamS{{0.11,0.00,0.00,0.00,1.32,0.63}}\def\tzGenS{{3.70,0.36,0.60,2.65,1.42,1.77}}\def\tzSmax{3.70}
  \resizebox{\linewidth}{!}{%
  \begin{tikzpicture}[font=\footnotesize, >={Stealth[length=3.5pt,width=3pt]},
      pan/.style={inner sep=0pt, outer sep=0pt},
      flow/.style={->, line width=0.6pt, draw=nfpdark},
      link/.style={line width=0.35pt, draw=nfpdark!55},
      lat/.style={circle, draw=nfpblue, line width=0.7pt, fill=nfpblue!10, inner sep=0pt, minimum size=5.8mm, font=\footnotesize},
      ghost/.style={circle, draw=nfpblue!45, line width=0.4pt, fill=nfpblue!5, inner sep=0pt, minimum size=1.9mm},
      head/.style={font=\fontsize{11.6}{13}\selectfont\bfseries, text=nfpink, anchor=south, align=center, inner sep=1pt},
      sub/.style={font=\footnotesize, text=nfpmuted, align=center},
      num/.style={circle, fill=nfpdark, text=white, font=\small\bfseries, inner sep=1.2pt}]
    \def\tzRows{cam/1.5/camgreen/\tzCamR/\tzCamS/\tzCamTile/\tzCamLRT/\tzCamP/\tzCamPh/\tzCamPs/\tzCamPp/{Case A:\\[-1pt]camera photograph}, gen/-1.5/genred/\tzGenR/\tzGenS/\tzGenTile/\tzGenLRT/\tzGenP/\tzGenPh/\tzGenPs/\tzGenPp/{Case B:\\[-1pt]generated}}\def\yHead{2.9}
    \def\xWh{19.9}\def\wWh{0.7}   

    \foreach \row/\y/\col/\rarr/\carr/\tile/\lrt/\pv/\pharr/\psc/\pph/\ttl in \tzRows {
      \begin{scope}[on background layer]
        \fill[\col!5, rounded corners=3pt] (-1.0,\y-1.52) rectangle (21.55,\y+1.3);
        \draw[\col!60, line width=0.5pt, rounded corners=3pt] (-1.0,\y-1.52) rectangle (21.55,\y+1.3);
      \end{scope}
      \node[rotate=90, font=\small\bfseries, text=\col!85!black, align=center] at (-0.5,\y-0.1) {\ttl};
      \node[pan, draw=\col, line width=0.9pt] (img\row) at (0.9,\y) {\includegraphics[width=1.8cm]{figures/teaser/\row-img.pdf}};
      \begin{scope}[shift={(img\row.south west)}]
        \draw[white, line width=0.25pt, opacity=0.6, step=0.225] (0,0) grid (1.8,1.8);
      \end{scope}
      \draw[white, line width=0.8pt] (0.9,\y-0.225) rectangle (1.125,\y);
      \draw[\col, line width=0.4pt] (0.9,\y-0.225) rectangle (1.125,\y);
      \node[pan, draw=\col, line width=0.6pt] (zoom\row) at (2.65,\y) {\includegraphics[width=1.1cm]{figures/teaser/\row-zoom.pdf}};
      \begin{scope}[shift={(zoom\row.south west)}]
        \draw[white, line width=0.2pt, opacity=0.55, step=0.1375] (0,0) grid (1.1,1.1);
      \end{scope}
      \draw[\col, line width=0.4pt] (1.125,\y) -- (zoom\row.north west) (1.125,\y-0.225) -- (zoom\row.south west);
      \node[sub, anchor=north] at (2.65,\y-0.6) {gray scale};
      \node[pan, draw=\col, line width=0.9pt] (u\row) at (4.4,\y){\includegraphics[width=1.8cm]{figures/teaser/\row-u.pdf}};
      \node[sub, anchor=north] at (4.35,\y-1) {noise residuals};
      \begin{scope}[shift={(u\row.south west)}]
        \draw[nfpink, line width=0.7pt] (0.9,0) -- (0.9,1.8) (0,0.9) -- (1.8,0.9);
        \draw[nfpink, line width=0.45pt] (0.45,0.9) -- (0.45,1.8) (0,1.35) -- (0.9,1.35);
        \draw[nfpink, line width=0.3pt] (0.225,1.35) -- (0.225,1.8) (0,1.575) -- (0.45,1.575);
      \end{scope}
      \draw[white, line width=0.9pt] (zoom\row.north east) -- (u\row.center) (zoom\row.south east) -- ($(u\row.center)+(0,-0.225)$);
      \draw[\col, line width=0.4pt] (zoom\row.north east) -- (u\row.center) (zoom\row.south east) -- ($(u\row.center)+(0,-0.225)$);
      \draw[white, line width=0.9pt] ($(u\row.center)+(0,-0.225)$) rectangle ++(0.225,0.225);
      \draw[\col, line width=0.5pt] ($(u\row.center)+(0,-0.225)$) rectangle ++(0.225,0.225);
      \foreach \l/\s in {0/8, 1/16, 2/32, 3/64, 4/128, 5/256} {
        \pgfmathsetmacro{\x}{6.15+0.98*\l}
        \node[pan, draw=nfpdark!70, line width=0.4pt] (lv\row\l) at (\x,\y) {\includegraphics[width=0.9cm]{figures/teaser/\row-L\l.pdf}};
        \pgfmathsetmacro{\c}{\rarr[\l]}
        \pgfmathsetmacro{\w}{max(0.9*abs(\c)/\tzRmax,0.012)}
        \fill[\col] (\x-0.45,\y+0.53-0.045) rectangle ++(\w,0.09);
        \node[font=\footnotesize, anchor=mid] at (\x,\y+0.73) {${\pgfmathprintnumber[fixed,fixed zerofill,precision=2]{\c}}$};
        \node[lat] (lat\row\l) at (\x,\y-0.95) {\s};
        \draw[link] (lat\row\l.north) -- (lv\row\l.south);
      }
      \foreach \l/\n in {0/1, 1/2, 2/3, 3/4, 4/5} {
        \draw[nfpblue, line width=0.6pt] (lat\row\n) -- (lat\row\l);
        \node[ghost] (ga) at ($(lat\row\l)+(0.33,0.27)$) {};
        \node[ghost] (gb) at ($(lat\row\l)+(0.33,-0.27)$) {};
        \draw[nfpblue!45, line width=0.4pt] (lat\row\n) -- (ga) (lat\row\n) -- (gb);
      }
      \draw[flow] (u\row.east) -- (lv\row0.west);
      \draw[white, line width=0.9pt] ($(lv\row3.center)+(0,-0.1125)$) rectangle ++(0.1125,0.1125);
      \draw[\col, line width=0.5pt] ($(lv\row3.center)+(0,-0.1125)$) rectangle ++(0.1125,0.1125);
      \pgfmathsetmacro{\phy}{\y+0.4}
      \foreach \ch/\chl in {0/R,1/G,2/B} {
        \foreach \a in {0,1} {\foreach \b in {0,1} {
          \pgfmathtruncatemacro{\idx}{4*\ch+2*\a+\b}
          \pgfmathsetmacro{\v}{\pharr[\idx]}
          \pgfmathsetmacro{\op}{min(1,abs(\v)/0.3)}
          \pgfmathsetmacro{\px}{12.32+0.66*\ch+0.28*\b}
          \pgfmathsetmacro{\py}{\phy+0.14-0.28*\a}
          \fill[nfpgrid] (\px-0.135,\py-0.135) rectangle ++(0.27,0.27);
          \ifdim \v pt>0pt \fill[phpos, opacity=\op] (\px-0.135,\py-0.135) rectangle ++(0.27,0.27);
          \else \fill[phneg, opacity=\op] (\px-0.135,\py-0.135) rectangle ++(0.27,0.27); \fi
        }}
        \node[font=\footnotesize, text=nfpmuted] at (12.32+0.66*\ch+0.14,\phy-0.47) {\chl};
      }
      \draw[nfpdark!70, line width=0.4pt, rounded corners=1pt] (12.03,\phy-0.33) rectangle (14.03,\phy+0.33);
      \draw[flow, rounded corners=2pt] (1.65,\y+0.9) -- (1.65,\y+1.05) -- (13.03,\y+1.05) -- (13.03,\phy+0.33);
      \node[sub, fill=\col!5, inner sep=1pt] at (8.6,\y+1.05) {$r_c$, $c\in\{\mathrm R,\mathrm G,\mathrm B\}$, read per pixel phase};
      \node[draw=\col, line width=0.8pt, rounded corners=1.5pt, fill=white, inner sep=2.5pt, align=center, text width=3.55cm, font=\small] (ver\row) at (16.68,\phy+0.08)
        {$p_{SE}{=}\psc$,\ \ $p_{PE}{=}\pph$\\ $s{=}\lrt$};
      \draw[flow] (14.03,\phy+0.12) -- node[above, font=\footnotesize, inner sep=1pt] {$PE$} (ver\row.west |- 14.03,\phy+0.12);
      \draw[flow, rounded corners=2pt] (lv\row5.east) -- (11.75,\y) -- (11.75,\y-0.6) -- (14.25,\y-0.6) -- (14.25,\phy-0.17) -- (ver\row.west |- 14.25,\phy-0.17);
      \node[sub, fill=\col!5, inner sep=1pt] at (13.0,\y-0.6) {$SE$};
      \node[pan, draw=nfpdark!40, line width=0.3pt, fill=white] (hist\row) at (15.2,\y-0.72) {\includegraphics[height=1.05cm]{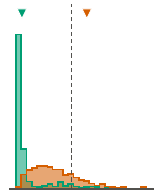}};
      \draw[flow] (ver\row.south -| hist\row.north) -- (hist\row.north);
      \node[font=\footnotesize, text=nfpmuted, anchor=north, inner sep=1pt] at (hist\row.south) {score $s$};
      \node[font=\footnotesize, text=nfpmuted, rotate=90, anchor=south, inner sep=1pt] at (hist\row.west) {images};
      \fill[camgreen] (15.85,\y-0.39) rectangle ++(0.16,0.14); \node[font=\footnotesize, anchor=west, inner sep=0pt] at (16.1,\y-0.32) {camera photographs};
      \fill[genred] (15.85,\y-0.69) rectangle ++(0.16,0.14); \node[font=\footnotesize, anchor=west, inner sep=0pt] at (16.1,\y-0.62) {generated};
      \draw[nfpdark, line width=0.5pt, dash pattern=on 1.2pt off 0.8pt] (15.93,\y-1.01) -- ++(0,0.18); \node[font=\footnotesize, anchor=west, inner sep=0pt] at (16.1,\y-0.92) {$\alpha{=}0.05$};
      \node[font=\footnotesize\bfseries, text=\col!85!black, anchor=west, inner sep=0pt] at (15.85,\y-1.25)
        {\ifdim \pv pt>0.05pt $p{=}\pv>\alpha$: camera\else $p{=}\pv\le\alpha$: generated\fi};
        \node[pan, draw=nfpdark!70, line width=0.4pt] (exp\row) at (20.3,\y) {\includegraphics[width=1.9cm]{figures/teaser/\row-cond.pdf}};
        \node[sub, anchor=north, inner sep=1pt] at (20.3,\y-0.92) {explanation\\[-2pt]map};
      \draw[flow] (ver\row.east) -- (exp\row.west |- ver\row.east);
    }
    \node[head] at (0.75,\yHead+0.12)  {Image};
    \node[head] at (6.85,\yHead+0.12) {\tikz[baseline=(n.base)]\node[num] (n) {1};\ Scale Evidence};
    \node[head] at (13.03,\yHead+0.12) {\tikz[baseline=(n.base)]\node[num] (n) {2};\ Phase Evidence};
    \node[head] at (16.55,\yHead+0.12) {\tikz[baseline=(n.base)]\node[num] (n) {3};\ Decision};
    \node[head] at (20.0,\yHead+0.12) {\tikz[baseline=(n.base)]\node[num] (n) {4};\ Explanation};
  \end{tikzpicture}}
    \caption{\textbf{\methodname workflow.}
    \protect We show an example of a camera photograph (A) and an image generated by \tzGenName{} (B).
    \protect\stepbadge{1} We compute Scale Evidence ($SE$) reading the image through a quadtree. At each level, it compares the measured noise residuals with the residuals expected if they were independent (the colored bars on top of each level).
    \protect\stepbadge{2} We compute Phase Evidence ($PE$) by reading the image's phase pattern of the noise residual in each colour channel (amber: stronger, indigo: weaker).
    \protect\stepbadge{3} We compute the $p$-value $p_s$ combining the two measure $SE$ and $PE$. The image is reported as generated when the $p_s$ is at most $\alpha=0.05$.
    \protect\stepbadge{4} We show that the quadtree is a Gaussian model that can explain which part of the image is more likely to be generated.}
  \label{fig:teaser}
\end{figure*}

Generated images can closely resemble photographs, making their origin difficult to determine from appearance alone.
Supervised detectors address this problem by learning to recognise subtle traces of synthesis from labelled examples of real and generated images~\cite{wang2020cnndet,ojha2023univfd}.
The resulting models often perform well on the generators known at training time, but can lose accuracy when new ones leave different traces.
Keeping pace with new generators can therefore be costly, as it may require collecting new training data and retraining the detector~\cite{corvi2023detection,guillaro2025bfree,park2025commfor}.

To overcome the dependence on known generators, one may resort to \emph{training-free} approaches, i.e., methods that \emph{never see a generated image} before they are deployed.
These generally exploit features from pretrained encoders~\cite{ricker2024aeroblade,he2024rigid,choi2025warpad}, or test whether an image is unusually predictable~\cite{cozzolino2024zed} or atypical under a statistical model of photographs~\cite{nguyen2025fsd,zisman2026realstats}.
Their main advantage is that they do not need retraining when new generators appear. However, most still rely on large pretrained networks whose decisions are difficult to interpret.
Downscaling and JPEG compression can also affect detection by changing the evidence extracted from the image~\cite{zhou2026fragile,grommelt2025fakeorjpeg,corvi2023detection}.

Here, we address this gap by proposing \methodname (\methodlong), a training-free detector that does not require any pretrained network, but rather uses the spatial structure in the noise residual to make a decision by computing two metrics.
The first, Scale Evidence, measures the noise residual's organisation across scales with a statistic computed on a quadtree. Specifically, it estimates the variance at each level of the quadtree and compares the resulting profile with that of camera photographs.
The second, Phase Evidence, measures repeating patterns in the residual between neighbouring pixels. These patterns are different between the case of colour reconstruction in cameras (which leaves diagonal patterns~\cite{gallagher2008demosaicing}) and that of generator upsampling (which can produce patterns along rows or columns~\cite{tan2024npr}). We measure these periodic patterns separately in each colour channel, and combine them into a single score~\cite{popescu2005resampling,kirchner2008resampling} (Phase Evidence).
We turn the detection into a ranking problem where the two sources of evidence are combined into a single score. We use this score to rank a test image with respect to a calibration set, obtaining the corresponding $p$-value. 
Eventually, we detect an image as generated when $p\le\alpha$, which controls the False-Positive Rate at level $\alpha$ in finite samples.

To explain the decision made by our model, we prove (\Cref{thm:gauss}) that the same quadtree also defines a Gaussian model, whose maximum-likelihood parameters are the per-level variances of the scale statistic.
We use this model to inspect the noise structure at different scales and locations without changing the detection score.
Through exact queries, we can identify spatial dependencies and assess whether these patterns are consistent with those found in camera photographs.
To summarize, our main contributions are:

\begin{enumerate}
  \item We introduce \methodname, a detector based on a hypothesis test that decides whether an image is generated from its noise residual alone. It uses no pretrained network and never sees a generated image, so it does not depend on any specific generator (\cref{sec:method}).

  \item We prove that the quadtree of the Scale Evidence defines a Gaussian model, whose maximum-likelihood parameters are the variances used for detection (\Cref{thm:gauss}). Its log-likelihood ratio decomposes exactly over scales and regions (\Cref{prop:map}). All queries are computed in closed form, with no gradients or sampling (\cref{sec:explainability}).

  \item We evaluate \methodname with five training-free and three supervised detectors on thirteen benchmarks. Among training-free detectors, it has the highest detection performance (\cref{sec:res} - RQ1). We then assess the method's explainability (\cref{sec:res} - RQ2), and, finally, we characterize its lightweight computational cost, which also allows for fast execution (\cref{sec:res} - RQ3).
\end{enumerate}


\section{Related Work}
\label{sec:related}

\noindpar{Supervised detectors.}
Supervised detectors learn to distinguish real from generated images using labelled examples of both~\cite{wang2020cnndet,frank2020leveraging,corvi2023detection}.
Recent work aims to generalise to unseen generators by using features extracted by pretrained vision models~\cite{ojha2023univfd,cozzolino2024raising,liu2024fatformer,tan2025c2pclip}.
Some approaches look for upsampling artefacts~\cite{tan2024npr} or spectral structure~\cite{karageorgiou2025spai}, while others combine multiple experts to capture semantic and low-level evidence~\cite{yan2025aide}. Training data offer another way to improve generalisation, through less biased real and synthetic pairs~\cite{guillaro2025bfree} and examples from a wider range of generators~\cite{park2025commfor}.
All these methods require generated examples.

\noindpar{Training-free detectors.}
Training-free methods require no training of the detector, and derive their evidence from existing models or reference photographs.
AEROBLADE~\cite{ricker2024aeroblade} uses reconstruction errors from latent-diffusion autoencoders, while zero-shot manifold methods probe the geometry represented by a diffusion model~\cite{brokman2025manifold}.
With image encoders, the evidence comes from responses to perturbations, as in the DINOv2 embeddings~\cite{oquab2024dinov2} used by RIGID~\cite{he2024rigid} and WaRPAD~\cite{choi2025warpad}.
Photographs provide another reference: ZED~\cite{cozzolino2024zed} measures predictability under a learned coder, while FSD~\cite{nguyen2025fsd} models the distribution of residual descriptors.
RealStats~\cite{zisman2026realstats} gives detection interpretation through empirical $p$-values.
Detection without pretrained networks has also been explored using a spectral template of real images~\cite{sato2026frequency} (see~\cref{supp:related-work} for more details).


\section{Preliminaries}
\label{sec:prelim}
We formulate the detection of generated images as an out-of-distribution (OOD) problem. To do that, we model the noise of a set of camera photographs $\mathcal D$ and declare as generated any image whose noise is inconsistent with this model. More formally, let $\bm x_{test}\in\{0,\dots,255\}^{H\times W\times3}$ be an RGB image and $\mathcal P_0$ the unknown distribution of camera photographs.
We cast detection as a hypothesis test where $H_0$ is the null hypothesis: 
\begin{equation}
  \begin{cases}
    H_0\colon\ \bm x_{test}\sim\mathcal P_0 & \text{(real image)}\\[2pt]
    H_1\colon\ \bm x_{test}\not\sim\mathcal P_0 & \text{(generated image)}.
  \end{cases}
\end{equation}
Our detector is based on a test statistic, $s(\bm x_{test})\in\mathbb R$, computed based on \emph{Scale Evidence} ($SE$) and \emph{Phase Evidence} ($PE$). Larger values of $s$ mean that $\bm x_{test}$ is less typical of $\mathcal P_0$. We reject $H_0$, and report $\bm x_{test}$ as generated, when the $p$-value of $s$ is at most $\alpha$ (\cref{sec:calibration}). 
All the quantities of the test are estimated from camera photographs only. In particular, we consider a dataset $\mathcal D$ of camera photographs sampled from $\mathcal P_0$, which we split into three disjoint subsets.
The first is a reference set $\mathcal D_{\mathrm{ref}}$, used to estimate the photographic statistics underlying $s$.
The second is a calibration set $\mathcal D_{\mathrm{cal}}$, whose camera photographs are ranked against a test image to obtain the $p$-value of $s$.
The third is an evaluation set $\mathcal D_{\mathrm{eval}}$, reserved for independent evaluation, i.e., for measuring the False-Positive Rate (see~\cref{supp:splits}).

\begin{figure}
    \centering
\definecolor{nfpleaf}{HTML}{F2A33A}
\resizebox{\columnwidth}{!}{%
\begin{tikzpicture}[font=\scriptsize, >={Stealth[length=3pt,width=2.6pt]},
    plus colour/.store in=\qtplus, plus colour=nfpdark, plus size/.store in=\qtps, plus size=1mm,
    sum/.style={circle, draw=nfpblue, line width=0.6pt, fill=nfpblue!10, inner sep=0pt, minimum size=3.8mm,
      path picture={\draw[\qtplus, line width=0.6pt]
        ([xshift=-\qtps]path picture bounding box.center) -- ([xshift=\qtps]path picture bounding box.center)
        ([yshift=-\qtps]path picture bounding box.center) -- ([yshift=\qtps]path picture bounding box.center);}},
    ghost/.style={sum, draw=nfpblue!40, line width=0.4pt, fill=nfpblue!4, minimum size=2.8mm,
      plus colour=nfpblue!45, plus size=0.7mm},
    leaf/.style={rectangle, draw=nfpdark, line width=0.45pt, fill=nfpdark!30, inner sep=0pt, minimum size=2.5mm},
    hleaf/.style={leaf, fill=nfpleaf},
    head/.style={font=\scriptsize\bfseries, text=nfpink, anchor=base, align=center},
    edge/.style={draw=nfpdark, line width=0.45pt},
    gedge/.style={draw=nfpblue!40, line width=0.35pt},
    skip/.style={draw=nfpdark, line width=0.6pt, dash pattern=on 0.6pt off 1.4pt},
    link/.style={->, draw=#1, line width=0.4pt, dash pattern=on 1.5pt off 1pt},
    val/.style={font=\tiny, text=nfpink, anchor=east, inner sep=1pt},    
    lev/.style={font=\scriptsize, text=nfpmuted, anchor=west, inner sep=0pt}] 
  \colorlet{lvA}{nfpblue!14}
  \colorlet{lvB}{nfpblue!38}
  \colorlet{lvC}{nfpblue!75}
  \def\yH{-0.1}\def\yR{-0.5}\def\yA{-1.1}\def\yB{-1.7}\def\yD{-2.65}\def\yE{-3.25}
  \def\xLev{7.9}
  \node[head] at (1.05,\yH) {residual field $\uu_0$};
  \node[head] at (6.0,\yH) {Quadtree-based Gaussian model};
  \node[head, anchor=base west] at (\xLev+0.6,\yH) {Level};
  \begin{scope}[shift={(0,-2.5)}]
    \def\s{2.1}
    \draw[nfpgrid, line width=0.2pt, step=\s/16] (0,0) grid (\s,\s);
    \fill[lvA] (\s/2,\s/2) rectangle (\s,\s);
    \fill[lvB] (3*\s/4,\s/2) rectangle (\s,3*\s/4);
    \fill[nfpdark!30] (7*\s/8,\s/2) rectangle (\s,5*\s/8);
    \fill[nfpleaf] (7*\s/8,\s/2) rectangle (15*\s/16,9*\s/16);
    \draw[white, line width=0.2pt] (15*\s/16,\s/2) -- (15*\s/16,5*\s/8) (7*\s/8,9*\s/16) -- (\s,9*\s/16);
    \draw[nfpdark, line width=0.7pt] (0,0) rectangle (\s,\s);
    \draw[nfpblue, line width=0.7pt] (\s/2,0) -- (\s/2,\s) (0,\s/2) -- (\s,\s/2);
    \draw[nfpblue!80, line width=0.5pt] (3*\s/4,\s/2) -- (3*\s/4,\s) (\s/2,3*\s/4) -- (\s,3*\s/4);
    \draw[lvC, line width=0.7pt] (7*\s/8,\s/2) rectangle (\s,5*\s/8);
    \coordinate (Pr) at (\s,0.97*\s);
    \coordinate (Pa) at (\s,0.86*\s);
    \coordinate (Pb) at (\s,0.69*\s);
    \coordinate (Pc) at (\s,0.585*\s);
    \coordinate (Pe) at (29*\s/32,\s/2);
  \end{scope}
  \begin{scope}[xshift=0.6cm]
  \node[sum, fill=white, draw=nfpdark] (r) at (5.4,\yR) {};
  \node[sum, fill=lvA] (aA) at (3.3,\yA) {};
  \node[sum, fill=lvB] (aB) at (3.3,\yB) {};
  \node[sum, fill=lvC, plus colour=white] (aD) at (2.85,\yD) {};
  \node[hleaf] (u1) at (2.25,\yE) {};
  \foreach \i/\x in {2/2.65,3/3.05,4/3.45} {\node[leaf] (u\i) at (\x,\yE) {};}
  \foreach \x in {4.7,6.1,7.5} {\node[ghost] (g) at (\x,\yA) {}; \draw[gedge] (g) -- (r);}
  \foreach \x in {4.05,4.8,5.55} {\node[ghost] (g) at (\x,\yB) {}; \draw[gedge] (g) -- (aA);}
  \foreach \x in {3.6,4.35,5.1} {\node[ghost] (g) at (\x,\yD) {}; \draw[gedge, dash pattern=on 0.6pt off 1.4pt] (g) -- (aB);}
  \draw[edge] (aA) -- (r) (aB) -- (aA);
  \draw[skip] (aD) -- (aB);
  \foreach \i in {1,...,4} {\draw[edge] (u\i) -- (aD);}
  \node[val] (vr) at ([xshift=-0.5pt]r.west)  {$u_{L}$};
  \node[val] (vA) at ([xshift=-0.5pt]aA.west) {$u_{t,L\!-\!1}$};
  \node[val] (vB) at ([xshift=-0.5pt]aB.west) {$u_{t,L\!-\!2}$};
  \node[val] (vD) at ([xshift=-0.5pt]aD.west) {$u_{t,1}$};
  \node[font=\tiny, text=nfpink, anchor=north, inner sep=2pt] at (2.85,\yE-0.13) {inputs $u_{t,0}$};
  \node[lev] at (\xLev,\yR) {$\ell=L$};
  \node[lev] at (\xLev,\yA) {$\ell=L\!-\!1$};
  \node[lev] at (\xLev,\yB) {$\ell=L\!-\!2$};
  \node[lev, anchor=center] at (\xLev+0.3,{(\yB+\yD)/2}) {$\vdots$};
  \node[lev] at (\xLev,\yD) {$\ell=1$};
  \node[lev] at (\xLev,\yE) {$\ell=0$};
  \end{scope}
  \draw[link=nfpdark] (Pr) -- (vr.west);
  \draw[link=nfpblue!60] (Pa) -- (vA.west);
  \draw[link=nfpblue!80] (Pb) -- (vB.west);
  \draw[link=nfpblue] (Pc) -- (vD.west);
  \draw[link=nfpleaf!80!black] (Pe) -- (u1.north);
\end{tikzpicture}}%
\caption{\textbf{Quadtree used to compute Scale Evidence.}
An image is recursively divided into four equal regions, down to blocks of $8\times8$ pixels.
Regions of the same size form a level $\ell$, with $\ell=0$ for the smallest blocks and $\ell=L$ for the whole image.
The corresponding quadtree stores the standardised residual $u_{t,0}$ of each block at its leaves.
Moving up from the leaves to the root, each parent  ($\uu_{t,\ell}$) takes the mean ($\oplus$) of its four children.}
\label{fig:quadtree}
\end{figure}
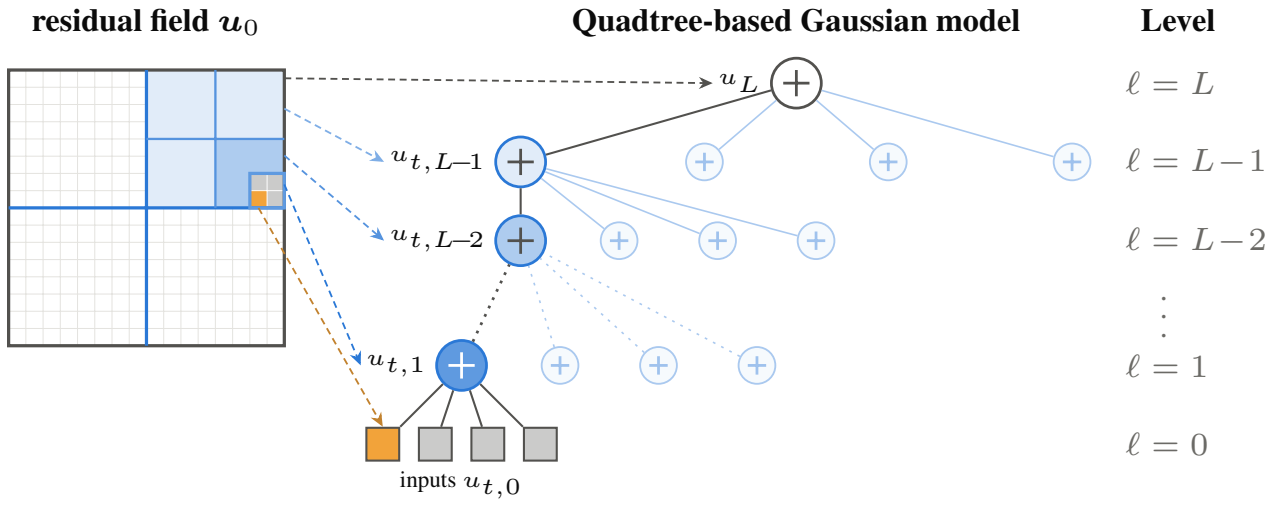


\section{How \methodname Makes a Decision}
\label{sec:method}

In this section, we describe how \methodname tests whether a new image is a camera photograph or not.
The process follows the workflow shown in \cref{fig:teaser}. First, \methodname reads the image through square tiles of $T\times T$ pixels (\cref{supp:tiles} handles images of different sizes). From these tiles, it measures two pieces of evidence in the noise residual, namely Scale Evidence $SE$ (\cref{sec:scale}) and Phase Evidence $PE$ (\cref{sec:phase}). Then, we compare $SE$ and $PE$ of the test image with those of the camera photographs in $\mathcal D_{\mathrm{ref}}$ and combine them into the test statistic $s$, which is calibrated on the photographs in $\mathcal D_{\mathrm{cal}}$. Eventually, the method reports the image as generated when the resulting $p$-value is at most $\alpha$ (\cref{sec:calibration}).

\subsection{Scale Evidence}
\label{sec:scale}

\emph{Scale Evidence} ($SE$) measures how the noise residual of an image behaves at different spatial scales~\step{1}.
In an ideal camera model, noise residuals are independent across regions.
In generated images, neighbouring regions can instead share part of their noise at several spatial scales~\cite{corvi2023detection,tan2024npr}.
We use a quadtree to organise regions at different spatial scales~\cite{samet1984quadtree}.
The root covers the whole image, and each internal node has four children corresponding to its four equal quadrants.
We repeat this subdivision until reaching blocks of $8\times8$ pixels, which form the leaves.
Nodes covering regions of the same size form a \emph{level} $\ell$.
We set $\ell=0$ at the leaves, and each step up the tree doubles the side length of the regions. The computation of the tree can be seen in~\cref{fig:quadtree} and is detailed in~\cref{supp:quadtree}.

$SE$ compares the noise residual's variance profile across quadtree levels with that observed in camera photographs from $\mathcal D_{\mathrm{ref}}$.
For a test image $\bm x_{\mathrm{test}}$, we first estimate the noise level $e_{t,0}$ of each block $t$ at $\ell=0$~\cite{immerkaer1996fast}.
As the noise level depends on texture~\cite{liu2013single} and brightness~\cite{foi2008practical,liu2008noise}, we fit a least-squares regression across the blocks of each tile (more details in ~\cref{supp:field}).
The predicted noise level for block $t$ is $\hat e_{t,0}$.
We define its standardised residual as
\begin{equation}
  u_{t,0} = \frac{e_{t,0} - \hat e_{t,0}}{\sigma_r},
\end{equation}
where $\sigma_r$ is the standard deviation of $e_{t,0}-\hat e_{t,0}$ across all blocks at $\ell=0$ within the same tile.
We assign each residual $u_{t,0}$ to the leaf representing block $t$.
We then compute the value of each parent as the mean of the values of its four children.
We repeat this from the leaves to the root, denoting each level's values by $\uu_\ell$ (\cref{fig:quadtree}).
To measure spatial variation, we compare each node's value with the value stored at its parent.
We indicate as $\mathrm{parent}(t),\ell+1$ the node at level $\ell+1$ that has $t$ as a child.
For $\ell=0,\ldots,L-1$, we summarise this variation as
\begin{equation}
  \SSq_\ell =
  4^\ell \sum_t
  \bigl(u_{t,\ell}-u_{\mathrm{parent}(t),\ell+1}\bigr)^2,
  \label{eq:ssl}
\end{equation}
where the sum runs over all nodes at $\ell$, and the root at $L$ represents the whole image (see \cref{supp:ssl} for more details). To compare scales with different numbers of nodes, we compute the mean squares~\cite{gelman2005analysis},
\begin{equation}
  q_\ell = \frac{\SSq_\ell}{\df_\ell},
\end{equation}
where $\df_\ell=3\cdot4^{L-1-\ell}$ is the number of degrees of freedom.
We enforce the values $q_\ell$ to be in increasing order through the Pool Adjacent Violators Algorithm (PAVA)~\cite{deleeuw2009isotone, PRYSELEY20111071}. We then obtain $\lambda_\ell$ as 
\begin{equation}
  (\lambda_0,\ldots,\lambda_{L-1})
  =
  \operatorname{PAVA}
  \bigl((q_\ell,\df_\ell)_{\ell=0}^{L-1}\bigr).
  \label{eq:lambda}
\end{equation}
that satisfy $\lambda_0\le\cdots\le\lambda_{L-1}$.
PAVA pools adjacent estimates that violate the order and replaces them with their weighted mean (w.r.t. their $\df_\ell$, \cref{supp:pava}).
This gives each image a profile of $L$ variance estimates, one per scale.
If the values of $\uu_0$ are independent, ideally as in a camera photograph, every level should have the same variance~\cite{gelman2005analysis}.
In contrast, in a generated image, the values of $\uu_0$ are correlated~\cite{corvi2023detection}, and $\lambda_\ell$ tends to change across levels.
To understand this deviation, we estimate a single variance $\lambda_{\mathrm{iid}}$ for the entire image. In particular, we compute the ratio between the total sum of squares and the total degrees of freedom across scales.
At each scale, we then compare $\lambda_\ell$ with $\lambda_{\mathrm{iid}}$ through the log ratio $\rho_\ell$:
\begin{equation}
    \lambda_{iid}=\frac{\sum_{\ell=0}^{L-1} SS_\ell}{\sum_{\ell=0}^{L-1}  \df_\ell}, \qquad \rho_\ell = \log \frac{\lambda_\ell}{\lambda_{iid}}.
    \label{eq:lambda_iid}
\end{equation} 
The logarithm sets $\rho_\ell = 0$ when $\lambda_\ell = \lambda_{iid}$, negative when $\lambda_\ell < \lambda_{iid}$, and positive when $\lambda_\ell > \lambda_{iid}$ (\cref{supp:lambda} shows how $\lambda_\ell$ and $\lambda_{iid}$ changes across levels).
For each level $\ell$, we compute the log ratios $\rho_\ell(\bm x)$ of all photographs in $\mathcal D_{\mathrm{ref}}$.
We denote their mean and standard deviation by $\mu_\ell^{\mathrm{ref}}$ and $\sigma_\ell^{\mathrm{ref}}$, respectively.
These reference statistics are used to standardise the log ratio of a test image,
\begin{equation}
  \tilde{\rho}_\ell(\bm x_{\mathrm{test}})
  =
  \frac{\rho_\ell(\bm x_{\mathrm{test}})-\mu_\ell^{\mathrm{ref}}}
       {\sigma_\ell^{\mathrm{ref}}}.
\end{equation}
At each level, $\tilde{\rho}_\ell$ measures how far the log ratio is from the photographic mean.
It is zero when they match, positive when the test value is higher, and negative when it is lower.

In the ideal camera model, block residuals vary independently, so their fluctuations tend to cancel when averaged.
Synthesis can instead introduce spatial dependence between neighbouring blocks.
Their residual values can then be closer to the mean stored at their parent, reducing the variance estimate at level $0$.
When neighbouring blocks have similar residual values, their average stays close to those values. These averages can still differ between regions at higher levels of the quadtree.
$SE$ looks for both effects relative to camera photographs (\cref{supp:gen-vs-anomaly}).
We then define:
\begin{equation}
  SE(\bm x_{\mathrm{test}})
  =
  \max(0,-\tilde{\rho}_0)^2
  +
  \sum_{\ell=1}^{L-1}\max(0,\tilde{\rho}_\ell)^2.
  \label{eq:scale}
\end{equation}
The first term measures how far the finest scale falls below the photographic reference.
We negate $\tilde{\rho}_0$ so that $\max(0,\cdot)$ retains these negative deviations.
The second term measures how far the higher scales rise above the reference, so it retains positive deviations.
In both cases, $\max(0,\cdot)$ sets deviations in the opposite direction to zero before squaring.
Without this step, squaring would make both directions increase $SE$, even though only one matches the pattern we seek at each scale.
$SE$ compares noise variance across all levels.
This is a limitation for low-dimensional images because their resulting quadtree is not deep enough to collect sufficient evidence (ablation studies are reported in~\cref{supp:abla-se}). We therefore introduce $PE$, which operates on individual pixels and does not depend on scale.

\subsection{Phase Evidence}
\label{sec:phase}

\emph{Phase Evidence} operates at the level of single pixels~\step{2}. As shown in ~\cite{popescu2005cfa,gallagher2008demosaicing}, both cameras and generators leave periodic patterns with a period of two pixels, but of different kinds. Specifically, in a camera, the colour filter array makes the residual variance alternate in a diagonal pattern across the three color channels~\cite{ho2010interchannel}. Whereas, in a generator, the upsampling layers instead make the residual alternate along rows and columns. Downscaling a photograph, however, removes both patterns~\cite{tan2024npr,odena2016deconvolution,durall2020watch}. To find these patterns, we follow~\cite{gallagher2008demosaicing}, and we subdivide the image $\bm x_{test}$ into $2\times2$\,px tiles.
For each colour channel $c\in\{R,G,B\}$, we measure how the noise varies across the four positions of the $2\times2$ cell.
It can vary in only three ways: (i) between the two rows of the cell, (ii) between its two columns, or (iii) between its two diagonals, with strengths $P^{\mathrm{row}}_c$, $P^{\mathrm{col}}_c$ and $P^{\mathrm{diag}}_c$~\cite{mallat1989theory}.
\Cref{supp:phase} details how these strengths are computed.
We measure how consistently each pattern appears in R, G, and B using a coherence score,
\begin{equation}
  \operatorname{coh}(P) = \tfrac{1}{3}\bigl(P_R P_G + P_R P_B + P_G P_B\bigr).
\end{equation}
$PE$ combines the coherence of all three patterns:
\begin{equation}
  PE(\bm x_{test})=\operatorname{coh}(P^{\mathrm{row}})\!+\!\operatorname{coh}(P^{\mathrm{col}})\!-\!\tfrac14\operatorname{coh}(P^{\mathrm{diag}}).
  \label{eq:phase}
\end{equation}
It thus tends to be positive for a generated image and negative for a camera photograph (an empirical evaluation is reported in \cref{supp:phase_empirical}).
\smallskip

We now have two complementary pieces of evidence.
$SE$ measures how the noise residual is organised across scales, while $PE$ captures periodic patterns between neighbouring pixels. To obtain a valid $p$-value, we use the two measures to rank the camera photographs in $\mathcal D_{\mathrm{ref}}$, and then we combine them into a single test statistic $s$. As we show below, we calibrate $s$ on a separate set, $\mathcal D_{\mathrm{cal}}$.

\subsection{Calibration}
\label{sec:calibration}
$SE$ and $PE$ measure two different pieces of evidence, but neither tells by itself whether it supports the null hypothesis.
For each of the two measures $v$, we compute the conformal $p$-value~\cite{bates2023testing}
\begin{equation}
  p_v(\bm x_{\mathrm{test}})
  =
  \frac{1+\lvert\{i:\ v(\bm x_i)\ge v(\bm x_{\mathrm{test}})\}\rvert}{m+1},
  \label{eq:conformal}
\end{equation}
where $\bm x_1,\ldots,\bm x_m$ are the photographs in $\mathcal D_{\mathrm{ref}}$.
A small $p_v$ means that few reference photographs have a value as large as that of the test image.
Substituting $v$ with $SE$ and $PE$ gives $p_{SE}$ and $p_{PE}$.
We then combine the two $p$-values with Stouffer's rule~\cite{pestana2011pvalues}. Each $p$-value is mapped to a normal score, and the two scores are summed with equal weights,
\begin{equation}
  s(\bm x_{\mathrm{test}})
  \!=\!
  \frac{\Phi^{\!-\!1}\bigl(1\!-\!p_{SE}(\bm x_{\mathrm{test}})\bigr)\!+\!\Phi^{\!-\!1}\bigl(1\!-\!p_{PE}(\bm x_{\mathrm{test}})\bigr)}{\sqrt 2}
  \label{eq:stouffer}
\end{equation}
where $\Phi$ is the cumulative distribution function of the standard normal distribution.
If $SE$ and $PE$ were independent, $s$ would follow a standard normal distribution on camera photographs.
Since they are not, $s$ cannot be turned into a $p$-value directly. We then use $s$, applying \cref{eq:conformal}, to rank $\bm x_{test}$ against the photographs in $\mathcal D_{\mathrm{cal}}$, and obtain the corresponding $p$-value $p_s$.
To make the final decision, we report an image as generated when $p_s(\bm x_{\mathrm{test}})\le\alpha$~\step{3}.
Under exchangeability of calibration and test photographs, this rule controls the False-Positive Rate at level $\alpha$ in finite samples~\cite{bates2023testing}.

So far, we have described how \methodname makes a decision. The next section explains why, by examining the noise patterns behind the decision across scales and regions.

\section{How \methodname Allows Exact Queries}
\label{sec:explainability}

To explain a decision, we want to ask at \emph{which scales} an image departs from a photograph, \emph{where} in the image the evidence is, and \emph{what} a camera would have produced there \step{4}. The terms of $SE$ answer the first question (see~\cref{supp:exp_se}), while the other two need a probability distribution over the residuals.
We show that the quadtree of~\cref{fig:quadtree} already defines one~(\cref{sub:gauss}), and that we can query it exactly. 
It should be noted that this distribution takes no part in the decision and is queried only afterwards, to locate in the image the noise structure that $SE$ measures.
Among the many queries that such a model supports, the next sections present three, namely decomposition, conditional, and MAP (Maximum A Posteriori).

\subsection{The quadtree as a Gaussian model}
\label{sub:gauss}
In \cref{sec:scale}, we compute values from the leaves to the root, with each parent averaging its four children (\cref{fig:quadtree}).
Following the same tree structure, we now define a Gaussian model from the root to the leaves.
Each node below the root contributes an independent Gaussian noise term to all leaf blocks within its region.
Each leaf residual is therefore obtained as a common mean, plus the sum of the noise terms along its path from the root.
For a tile $t$ at level $0$:
\begin{equation}
  u_{t,0}=\mu+\sum_{\ell=0}^{L-1}\varepsilon_{t,\ell},\qquad \varepsilon_{t,\ell}\sim\mathcal N(0,\tau_\ell),
  \label{eq:tree}
\end{equation}
where $\mu$ is the common mean and $\varepsilon_{t,\ell}$ is the noise term of leaf $t$ at level $\ell$, with variance $\tau_\ell$.
All leaves within that node share the same noise term.

\begin{restatable}[Gaussian quadtree]{theorem}{thmgauss}
\label{thm:gauss}
Let $\lambda_\ell=\sum_{j=0}^{\ell}4^{j}\tau_j$. Under~\cref{eq:tree}, the following hold:
\begin{enumerate}[label=(\roman*),leftmargin=*,nosep]
  \item $\uu_0$ is Gaussian;
  \item its density is computed from the averages of the quadtree alone,
  \begin{equation}
  \begin{aligned}
    \log p(\uu_0)={}&-\frac12\sum_{\ell=0}^{L-1}\Big(\df_\ell\log\lambda_\ell+\frac{\SSq_\ell}{\lambda_\ell}\Big)\\
    &+\log p(u_{L})+\mathrm{const},
  \end{aligned}
    \label{eq:treell}
  \end{equation}
  where $u_{L}\sim\mathcal N(\mu,\frac{\lambda_{L-1}}{4^{L}})$ is the mean of the image;
  \item The likelihood conditional on $u_L$ is maximised under $\lambda_0\le\cdots\le\lambda_{L-1}$ by PAVA as in \cref{eq:lambda}.
\end{enumerate}
\end{restatable}

\begin{proof}
    We provide the proof in~\cref{supp:proof}.
\end{proof}
The theorem says that the quantities of $SE$ are the maximum-likelihood parameters of the Gaussian model. 
It also shows that the density $p(\uu_0)$ depends on the image only through the sums of squares $\SSq_\ell$ and the mean $u_L$. These quantities are computed in a single bottom-up pass over the quadtree, whose cost is linear in the number of blocks (\cref{supp:pc}). Since the model is Gaussian, its marginals and conditionals are also Gaussian. Therefore, we can answer queries on the model in closed form~\cite{BassevilleBCGNW92,BoumanS94}.
The next subsections present three of the possible queries.

\subsection{Decomposition: where is the evidence?}
\label{sub:dec}
The terms of $SE$ (\cref{eq:scale}) tell at which levels an image departs from a photograph, but not where. 
To find where, we condition the Gaussian model
(\cref{eq:treell}) on the observed root mean $u_L$ and
compare two choices of the variances
(\cref{thm:gauss}\,(iii)).
Conditioning keeps the overall residual mean fixed, so
the comparison concerns the spatial variation around it.
We call $p_\lambda$ the model with the per-level variances
$\lambda_\ell$ fitted to the image (\cref{eq:lambda}),
and $p_{iid}$ the model with the same variance
$\lambda_{iid}$ at all levels (\cref{eq:lambda_iid}).
We compare their conditional likelihoods through the
log-likelihood ratio,
\begin{equation}
  \Lambda=2\big[
  \log p_{\lambda}(\uu_0\mid u_L)
  -\log p_{iid}(\uu_0\mid u_L)
\big],
  \label{eq:lrt}
\end{equation}
which is zero when the two fits coincide and grows with the amount of shared noise that neighbouring tiles at level $\ell$ share.
The ratio $\Lambda$ is a single number for the whole image, so it does not tell where the evidence comes from.
To locate it, we split $\Lambda$ top-down along the quadtree.
First, we split it among the levels, since each level $\ell$ enters~\cref{eq:treell} through its own sum of squares $\SSq_\ell$ (\cref{eq:ssl}).
Then, we split each level among its tiles, since $\SSq_\ell$ is a sum over the tiles of that level. This gives a contribution $c_{t,\ell}$ for each tile $t$ of each level $\ell$.
Finally, each tile divides its contribution equally among the tiles at level $0$ that it contains.
The total received by tile $t$ at level $0$ is $a_t$, and the values $a_t$ form an evidence map $\bf a$ at the resolution of $\uu_0$.
Each tile at level $0$ receives a share from every tile that contains it, one per level, so $a_t$ collects the evidence of all scales at that location.
We now show that the map $\bf a$ sums exactly to $\Lambda$.

\begin{restatable}[Exact decomposition]{proposition}{propmap}
\label{prop:map}
The contributions of the tiles and the evidence map both sum exactly to $\Lambda$,
\begin{equation}
  \Lambda
  =
  \sum_{\ell=0}^{L-1}\sum_t c_{t,\ell}
  =
  \sum_t a_t.
  \label{eq:mapsum}
\end{equation}
\end{restatable}

\begin{proof}
    We provide the proof in~\cref{supp:proofmap}.
\end{proof}

\Cref{prop:map} means that the map $\bf a$ redistributes $\Lambda$ over the image without losing or duplicating any evidence. Summing the values of $\bf a$ over any region gives exactly the share of $\Lambda$ that comes from that region. The map is therefore faithful to the score it explains. Its value is large where neighbouring regions share more noise than independent noise allows.
This is what links the map to $SE$: summed over the levels, $\Lambda=-\sum_{\ell}\df_\ell\,\rho_\ell$ (\cref{supp:proofmap}), so $\Lambda$ is built on the same log ratios $\rho_\ell$ as $SE$. $SE$ tells at which scales the image departs from the photographs, and the map of those scales shows where in the image that variation lies.
This decomposition uses the image alone, since both $p_\lambda$ and $p_{iid}$ are fitted to it. It locates the structure measured by $SE$ but does not judge it, since a camera photograph also has $\Lambda>0$. Whether a region is typical of a camera is assessed by the next two queries, which use camera photographs as reference.

\subsection{Conditional: is a region consistent?}
\label{sub:cond}
The same residuals can be normal in a noisy image and unusual in a clean one, so we assess each region using the noise observed outside it.
We consider a window $R$ covering $8\times8$ leaf blocks, corresponding to $64\times64$ pixels.
We use a Gaussian model whose variance parameters are estimated from reference photographs using the quadtree statistics in \cref{sec:scale}.
Following the quadtree structure, this model lets us evaluate the observed residuals $\uu_R$ given $\uu_{\bar R}$.
Here, $\uu_{\bar R}$ contains the residuals of all leaf blocks outside $R$ within the same tile.
We report the result as the surprise per block~\cite{mackay2003information},
\begin{equation}
  \kappa(R)=-\frac{1}{\lvert R\rvert}\log p(\uu_R\mid\uu_{\bar R}),
  \label{eq:cond}
\end{equation}
where $\lvert R\rvert$ is the number of leaf blocks in the window and $p$ is the density defined by the Gaussian model.
A low $\kappa(R)$ means that the observed residuals are consistent with what the model predicts from the other blocks.
A high value means that they are unusual given this context.
We show in \cref{supp:cond} how to compute $\kappa(R)$ exactly.

\subsection{MAP: what would a camera have left there?}
\label{sub:map}
The conditional says how surprising a window is, not what was expected in its place. To find out, we hide the window and ask the camera model $p_{\mathrm{ref}}$ which residuals are most probable there, given the residuals of the rest of the image,
\begin{equation}
  \hat\uu_R=\arg\max_{\uu_R}\,p(\uu_R\mid\uu_{\bar R}).
  \label{eq:mapq}
\end{equation}
\cref{eq:mapq} is the conditional mean, and the quadtree computes it exactly with one bottom-up and one top-down pass (this is detailed in ~\cref{supp:map}). We then measure the share of the observed window that this prediction explains, and we call it $\eta(R)$,
\begin{equation}
  \eta(R)=1-\frac{\lVert\uu_R-\hat\uu_R\rVert^2}{\lVert\uu_R\rVert^2}.
  \label{eq:mapshare}
\end{equation}
The value of $\eta(R)$ is $1$ when the prediction is perfect and $0$ when the rest of the image predicts nothing. 
If there are generated regions, $\eta(R)$ is higher. This is because generated regions share noise with their neighbours.
\smallskip

Like decomposition and conditional, MAP is an exact query. The three queries are computed with the Gaussian model and need no gradients, sampling, or perturbations of the input. They help interpret the spatial structure measured by $SE$, showing where it occurs and how it compares with photographic noise.
For $PE$, we examine the three terms in \cref{eq:phase} separately.
The row and column terms measure evidence of upsampling, while the diagonal term measures evidence of camera colour reconstruction (\cref{supp:explain}).


\section{Experiments}
\label{sec:experiments}

The experiments address three research questions:
\begin{enumerate}[leftmargin=*,label=\textbf{RQ\arabic*}]
  \item How well does \methodname distinguish generated images from photographs compared with other detectors?
  \item What do the queries of \methodname show about an image?
  \item How much time, memory, and compute does one decision made by \methodname need?
\end{enumerate}

\subsection{Experimental Setup}
\label{sec:setup}

\noindpar{Datasets.}
The set $\mathcal D$ of camera photographs (\cref{sec:prelim}) contains RAISE~\cite{dangnguyen2015raise} (two subsets), HDR+~\cite{hasinoff2016hdrplus}, and MIT-Adobe FiveK~\cite{bychkovsky2011fivek}. We split it by source into three disjoint sets, $\mathcal D_{\mathrm{ref}}$ with $60\%$ of the photographs, and $\mathcal D_{\mathrm{cal}}$ and $\mathcal D_{\mathrm{eval}}$ with $20\%$ each. 
More details about $\mathcal{D}$ splits are in~\cref{supp:splits}.

\noindpar{Baselines.} We compare \methodname with five training-free detectors and three supervised ones (see~\cref{supp:baselines}).
The training-free baselines are: AEROBLADE~\cite{ricker2024aeroblade}, RIGID~\cite{he2024rigid}, FSD~\cite{nguyen2025fsd}, RealStats~\cite{zisman2026realstats}, and WaRPAD~\cite{choi2025warpad}, which we reimplemented.
The supervised ones are: SPAI~\cite{karageorgiou2025spai}, B-Free~\cite{guillaro2025bfree}, and Community Forensics~\cite{park2025commfor}.
All methods use the authors' code and weights, unless otherwise stated.

\noindpar{Evaluation and Metrics.}
\begin{table}[t]
  \centering
  \caption{Benchmarks used in the evaluation.}
  \label{tab:benchmarks}
  \footnotesize
  \setlength{\tabcolsep}{4pt}
  \begin{tabular}{@{}lp{0.36\columnwidth}l@{}}
    \toprule
    Group & Description & Benchmarks \\
    \midrule
    \multirow[t]{6}{*}{\emph{Lab}}
      & \multirow[t]{6}{=}{Fully generated images, saved directly from the generator}
      & AEROBLADE~\cite{ricker2024aeroblade} \\
    & & Playground v2.5 \\
    & & Core~\cite{bammey2024synthbuster} \\
    & & Community Forensics~\cite{park2025commfor} \\
    & & DMimage~\cite{corvi2023detection} \\
    & & \ofs~\cite{livernoche2025openfake} \\
    \midrule
    \multirow[t]{3}{*}{\emph{In the wild}}
      & \multirow[t]{3}{=}{Real and generated images collected from social media}
      & WildRF~\cite{cavia2024ladeda} \\
    & & OpenFake Reddit~\cite{livernoche2025openfake} \\
    & & SocialRF~\cite{li2025aigibench} \\
    \midrule
    \multirow[t]{3}{*}{\emph{Local edits}}
      & \multirow[t]{3}{=}{Camera photographs with one regenerated region}
      & B-Free~\cite{guillaro2025bfree} \\
    & & TGIF~\cite{mareen2026tgif2} \\
    & & TGIF2-FLUX~\cite{mareen2026tgif2} \\
    \midrule
    \emph{Downscaled}
      & Downscaled camera photographs against generated images kept as output
      & GenImage~\cite{zhu2023genimage} \\
    \bottomrule
  \end{tabular}
\end{table}
We evaluate \methodname and each baseline on thirteen benchmarks, which fall into four groups (\cref{tab:benchmarks}), and we use different metrics for each research question.
For detection (RQ1), we first report the False-Positive Rate (FPR), the share of camera photographs reported as generated, and the True-Positive Rate (TPR), the share of generated images that are detected. Both are computed at $\alpha=0.05$, so they answer the question of how well the detector works when it makes a decision. We then report AUC (Area under the Curve) and AP (Average Precision). 
These two metrics do not depend on a specific threshold (in our case $\alpha$), but are evaluated on all possible threshold values. This allows us to have another dimension of comparison between \methodname and the baselines. 
For explainability (RQ2), we show the output of each query on a camera photograph, a generated image, and a photograph with a pasted generated region.
For efficiency (RQ3), we report GFLOPs, peak memory (GB), and inference/detection time (ms).  See~\cref{supp:protocol} for details on the evaluation protocol.


\subsection{Experimental Results}
\label{sec:res}

\noindpar{RQ1: At level $\alpha=0.05$, \methodname detects $41\%$ of the generated images, the most among training-free detectors.}
\cref{tab:tprfpr} reports the decisions of every detector at $\alpha=0.05$. On average over the thirteen benchmarks, \methodname reports $4.9\%$ of the camera photographs and detects $41.0\%$ of the generated images. This is the highest detection rate among the training-free detectors, ahead of AEROBLADE ($29.1\%$) and WaRPAD ($17.4\%$). The other three training-free detectors detect fewer true generated images than those that are wrongly detected as generated. \methodname has the best or second-best detection rate of its group on all thirteen benchmarks, and it matches the supervised SPAI ($40.8\%$) with fewer false alarms. B-Free and Community Forensics detect more ($76.5\%$ and $80.0\%$), but they exceed the level of the test ($11.6\%$ and $8.4\%$).
These results are in agreement with the AUC and AP metrics shown in \cref{tab:main}. Among the training-free detectors, \methodname has the best mean AUC ($83.6$ against $69.1$) and the best mean AP ($75.5$ against $59.4$). It is the best on all six \emph{Lab} benchmarks, and on OpenFake-core it is above every supervised detector. A discussion by benchmark is in~\cref{supp:detection}.
\smallskip

\begin{table*}[t]
  \centering
  \caption{\textbf{Generated images detected (TPR $\uparrow$) and photographs falsely reported (FPR $\downarrow$) at $\bm{\alpha=0.05}$.}
  Values in \%. Training-free detectors in black, with the best in \best{bold} and the second best \second{underlined}. Supervised detectors on a grey background, with the best in \textbf{bold}.}
  \label{tab:tprfpr}
  \scriptsize
  \setlength{\tabcolsep}{1.8pt}
  \def\ab#1{#1\textsuperscript{\(\blacktriangle\)}}
  \def\hd#1{\makecell[b]{#1}}
  \begin{adjustbox}{max width=\linewidth}%
\begin{tabular}{l*{13}{cc}|cc}
\toprule
 & \multicolumn{12}{c}{\emph{Lab}} & \multicolumn{6}{c}{\emph{In the wild}} & \multicolumn{6}{c}{\emph{Local edits}} & \multicolumn{2}{c|}{\emph{Downscaled}} & \\
\cmidrule(lr){2-13}\cmidrule(lr){14-19}\cmidrule(lr){20-25}\cmidrule(lr){26-27}
 & \multicolumn{2}{c}{\hd{AEROBLADE\\(7)}}
 & \multicolumn{2}{c}{\hd{Playground\\v2.5}}
 & \multicolumn{2}{c}{\hd{Core\\(12)}}
 & \multicolumn{2}{c}{\hd{Comm.\\Forensics}}
 & \multicolumn{2}{c}{\hd{DMimage}}
 & \multicolumn{2}{c}{\hd{OpenFake\\core (20)}}
 & \multicolumn{2}{c}{\hd{WildRF}}
 & \multicolumn{2}{c}{\hd{OpenFake\\Reddit}}
 & \multicolumn{2}{c}{\hd{SocialRF}}
 & \multicolumn{2}{c}{\hd{B-Free}}
 & \multicolumn{2}{c}{\hd{TGIF}}
 & \multicolumn{2}{c}{\hd{TGIF2\\FLUX}}
 & \multicolumn{2}{c|}{\hd{GenImage}}
 & \multicolumn{2}{c}{\hd{\textbf{Mean}\\\textbf{(13)}}} \\
\cmidrule(lr){2-3}\cmidrule(lr){4-5}\cmidrule(lr){6-7}\cmidrule(lr){8-9}\cmidrule(lr){10-11}\cmidrule(lr){12-13}\cmidrule(lr){14-15}
\cmidrule(lr){16-17}\cmidrule(lr){18-19}\cmidrule(lr){20-21}\cmidrule(lr){22-23}\cmidrule(lr){24-25}\cmidrule(lr){26-27}\cmidrule(lr){28-29}
Method
 & TPR & FPR & TPR & FPR & TPR & FPR & TPR & FPR
 & TPR & FPR & TPR & FPR & TPR & FPR & TPR & FPR
 & TPR & FPR & TPR & FPR & TPR & FPR & TPR & FPR
 & TPR & FPR & TPR & FPR \\
\midrule
\rowcolor{nfpblue!6}\methodname (ours)
  & \second{79.1} & \best{0.2} & \best{83.4} & \best{0.2} & \second{22.9} & 6.7
  & \best{55.5} & 5.2 & \best{32.7} & 6.7 & \best{79.8} & 5.3
  & \best{46.8} & 9.6 & \best{17.5} & \second{1.1} & \second{15.3} & \second{2.8}
  & \best{22.3} & 2.0 & \second{14.3} & 7.8 & \second{6.6} & 6.7
  & \best{57.3} & 9.4 & \best{41.0} & \second{4.9} \\
\midrule
AEROBLADE~\cite{ricker2024aeroblade}
  & \best{98.4} & 8.2 & 12.2 & 8.2 & \best{48.9} & 6.5
  & \second{47.8} & 4.8 & 1.6 & 6.5 & 14.6 & \second{4.6}
  & 19.1 & 5.4 & \second{16.4} & 14.8 & \best{21.9} & 10.9
  & \second{12.9} & 5.2 & \best{25.1} & 2.8 & \best{8.6} & 6.5
  & \second{50.4} & 1.5 & \second{29.1} & 6.6 \\
RIGID~\cite{he2024rigid}
  & 1.2 & 6.7 & 0.2 & 6.7 & 1.9 & \second{4.5}
  & 3.1 & 5.6 & 6.2 & \second{4.5} & 1.2 & \best{2.7}
  & 3.8 & 5.4 & 5.3 & 14.5 & 10.8 & 6.8
  & 1.9 & 2.6 & 1.1 & 0.8 & 0.2 & \second{4.5}
  & 8.1 & \best{0.1} & 3.5 & 5.0 \\
WaRPAD~\cite{choi2025warpad}
  & 19.6 & 6.1 & \second{18.6} & 6.1 & 17.9 & \best{4.0}
  & 13.6 & \best{1.5} & \second{27.5} & \best{4.0} & \second{29.9} & 17.0
  & \second{30.5} & \best{3.3} & 8.7 & 6.5 & 10.5 & \best{2.3}
  & 3.3 & 2.2 & 5.4 & \best{0.0} & 1.7 & \best{4.0}
  & 38.6 & 1.9 & 17.4 & \best{4.5} \\
FSD\textsuperscript~\cite{nguyen2025fsd}
  & 7.9 & 11.1 & 0.0 & 11.1 & 3.8 & \second{4.5}
  & 4.6 & 20.0 & 23.1 & \second{4.5} & 10.4 & 9.0
  & 3.7 & \second{3.9} & 6.0 & \best{0.0} & 7.0 & 11.0
  & 0.0 & \second{1.5} & 2.1 & 1.5 & 1.0 & \second{4.5}
  & 7.0 & \second{1.0} & 5.9 & 6.4 \\
RealStats~\cite{zisman2026realstats}
  & 1.3 & \second{5.6} & 0.4 & \second{5.6} & 2.5 & 5.0
  & 3.4 & \second{4.2} & 3.6 & 5.0 & 2.0 & 9.1
  & 2.0 & 7.3 & 6.1 & 15.9 & 10.5 & 17.0
  & 1.1 & \best{0.8} & 0.5 & \second{0.4} & 1.8 & 5.0
  & 5.7 & \best{0.1} & 3.2 & 6.2 \\
\midrule
\rowcolor{black!6}SPAI~\cite{karageorgiou2025spai}
  & 60.4 & 12.1 & 47.8 & 12.1 & 58.6 & 7.0
  & 46.4 & 15.7 & 38.2 & 7.0 & 22.5 & \textbf{2.7}
  & 43.0 & \textbf{3.7} & 21.9 & \textbf{6.9} & 39.3 & \textbf{8.2}
  & 45.3 & \textbf{3.2} & 34.3 & 2.4 & 9.3 & 7.0
  & 63.1 & 1.9 & 40.8 & \textbf{6.9} \\
\rowcolor{black!6}B-Free~\cite{guillaro2025bfree}
  & 99.6 & \textbf{6.3} & 99.8 & \textbf{6.3} & 95.2 & \textbf{4.7}
  & 84.0 & \textbf{5.4} & 43.5 & \textbf{4.7} & 65.2 & 24.7
  & 91.8 & 15.4 & \textbf{58.2} & 30.9 & \textbf{92.4} & 35.9
  & \textbf{94.4} & 7.4 & \textbf{76.1} & 2.4 & \textbf{22.5} & \textbf{4.7}
  & 71.5 & 2.1 & 76.5 & 11.6 \\
\rowcolor{black!6}Community Forensics~\cite{park2025commfor}
  & \textbf{99.9} & 14.5 & \textbf{100.0} & 14.5 & \textbf{97.8} & 5.6
  & \textbf{89.6} & 6.8 & \textbf{99.2} & 5.6 & \textbf{72.8} & 17.7
  & \textbf{96.8} & 11.0 & 49.2 & 12.1 & 84.3 & 9.7
  & 93.4 & 5.0 & 52.0 & \textbf{0.0} & 9.1 & 5.6
  & \textbf{95.5} & \textbf{1.4} & \textbf{80.0} & 8.4 \\
\bottomrule
\end{tabular}%
\end{adjustbox}
\end{table*}

\begin{table*}[t]
  \centering
  \caption{\textbf{AUC ($\uparrow$) and AP ($\uparrow$) of each method.} These metrics do not depend on any detection threshold (in our case $\alpha$), but only on how often the detector considers a generated image more likely to be generated than a camera photograph. Values in \%. Marks are as in \cref{tab:tprfpr}.}
  \label{tab:main}
  \scriptsize
  \setlength{\tabcolsep}{1.8pt}
  \def\ab#1{#1$^{\blacktriangle}$}
  \def\hd#1{\makecell[b]{#1}}
  \begin{adjustbox}{max width=\linewidth}%
\begin{tabular}{l*{13}{cc}|cc}
\toprule
 & \multicolumn{12}{c}{\emph{Lab}} & \multicolumn{6}{c}{\emph{In the wild}} & \multicolumn{6}{c}{\emph{Local edits}} & \multicolumn{2}{c|}{\emph{Downscaled}} & \\
\cmidrule(lr){2-13}\cmidrule(lr){14-19}\cmidrule(lr){20-25}\cmidrule(lr){26-27}
 & \multicolumn{2}{c}{\hd{AEROBLADE\\(7)}} & \multicolumn{2}{c}{\hd{Playground\\v2.5}} & \multicolumn{2}{c}{\hd{Core\\(12)}} & \multicolumn{2}{c}{\hd{Comm.\\Forensics}} & \multicolumn{2}{c}{\hd{DMimage
 }} & \multicolumn{2}{c}{\hd{OpenFake\\core (20)}} & \multicolumn{2}{c}{\hd{WildRF}} & \multicolumn{2}{c}{\hd{OpenFake\\Reddit}} & \multicolumn{2}{c}{\hd{SocialRF}} & \multicolumn{2}{c}{\hd{B-Free}} & \multicolumn{2}{c}{\hd{TGIF}} & \multicolumn{2}{c}{\hd{TGIF2\\FLUX
 }} & \multicolumn{2}{c|}{\hd{GenImage}} & \multicolumn{2}{c}{\hd{\textbf{Mean}\\\textbf{(13)}}} \\
\cmidrule(lr){2-3}\cmidrule(lr){4-5}\cmidrule(lr){6-7}\cmidrule(lr){8-9}\cmidrule(lr){10-11}\cmidrule(lr){12-13}\cmidrule(lr){14-15}\cmidrule(lr){16-17}\cmidrule(lr){18-19}\cmidrule(lr){20-21}\cmidrule(lr){22-23}\cmidrule(lr){24-25}\cmidrule(lr){26-27}\cmidrule(lr){28-29}
Method & AUC & AP & AUC & AP & AUC & AP & AUC & AP & AUC & AP & AUC & AP & AUC & AP & AUC & AP & AUC & AP & AUC & AP & AUC & AP & AUC & AP & AUC & AP & AUC & AP \\
\midrule
\rowcolor{nfpblue!6}\methodname (ours) & \best{99.8} & \best{99.9} & \best{99.9} & \best{99.8} & \best{87.3} & \best{77.2} & \best{91.8} & \best{73.2} & \best{89.4} & \best{69.0} & \best{92.8} & \best{80.2} & \second{79.6} & \second{82.0} & \best{81.8} & \best{81.7} & \best{68.6} & \best{69.5} & \best{73.9} & \best{73.0} & 59.0 & 58.4 & \best{79.9} & \best{66.5} & \second{82.7} & 51.7 & \best{83.6} & \best{75.5} \\
\midrule
AEROBLADE~\cite{ricker2024aeroblade} & \second{96.7} & \second{94.1} & 67.2 & 57.7 & \second{79.0} & \second{74.2} & \second{80.9} & \second{54.5} & 50.0 & 32.3 & \second{70.0} & \second{22.6} & 69.8 & 71.7 & \second{60.4} & 54.6 & 61.3 & 62.1 & \second{63.7} & \second{61.8} & \second{65.6} & \second{63.8} & 50.7 & 48.5 & 82.6 & \best{62.7} & \second{69.1} & 58.5 \\
RIGID~\cite{he2024rigid} & 47.1 & 56.8 & 44.4 & 41.6 & 43.1 & 42.4 & 56.0 & 22.3 & 55.8 & 39.7 & 44.2 & 10.5 & 52.5 & 54.2 & 42.7 & 43.2 & 54.3 & 54.2 & 41.8 & 44.7 & 59.2 & 59.0 & 22.0 & 32.5 & \best{85.7} & \second{54.7} & 49.9 & 42.8 \\
WaRPAD~\cite{choi2025warpad} & 70.2 & 76.3 & \second{67.6} & \second{65.1} & 72.2 & 68.4 & 74.8 & 45.4 & \second{75.9} & \second{63.3} & 62.2 & 19.1 & \best{80.6} & \best{83.7} & 55.7 & \second{54.8} & \second{63.0} & \second{64.1} & 53.5 & 53.0 & \best{73.6} & \best{72.7} & \second{59.4} & \second{52.8} & 79.4 & 53.7 & 68.3 & \second{59.4} \\
FSD~\cite{nguyen2025fsd} & 42.2 & 44.8 & 17.8 & 34.4 & 38.1 & 34.0 & 24.7 & 8.9 & 68.4 & 50.2 & 41.9 & 46.4 & 46.2 & 36.3 & 54.8 & 59.0 & 44.3 & 47.9 & 36.2 & 18.9 & 45.8 & 24.7 & 29.7 & 20.3 & 47.0 & 55.4 & 41.3 & 37.0 \\
RealStats~\cite{zisman2026realstats} & 42.4 & 54.6 & 47.8 & 43.4 & 47.2 & 44.6 & 56.9 & 24.0 & 52.4 & 36.5 & 20.3 & 6.9 & 35.8 & 44.2 & 35.7 & 40.3 & 43.8 & 45.3 & 48.8 & 48.4 & 57.2 & 55.5 & 26.8 & 34.9 & 66.8 & 39.4 & 44.8 & 39.9 \\
\midrule
\rowcolor{black!6}SPAI~\cite{karageorgiou2025spai} & 80.5 & 84.8 & 78.5 & 74.9 & 85.0 & 83.6 & 71.1 & 39.1 & 76.4 & 63.5 & 69.4 & 31.6 & 83.4 & 85.7 & 68.2 & 67.6 & 76.3 & 76.8 & 87.7 & 87.4 & 78.0 & 78.3 & 49.5 & 49.0 & 94.4 & 75.3 & 76.8 & 69.0 \\
\rowcolor{black!6}B-Free~\cite{guillaro2025bfree} & \textbf{99.9} & \textbf{99.9} & \textbf{100.0} & \textbf{100.0} & 98.9 & 98.9 & 94.1 & 88.7 & 83.1 & 65.9 & 77.0 & 50.6 & 96.4 & 97.4 & 68.1 & 73.5 & 91.5 & 92.2 & \textbf{98.2} & 98.5 & \textbf{89.9} & \textbf{92.3} & \textbf{53.8} & \textbf{60.3} & 95.8 & 84.0 & 88.2 & 84.8 \\
\rowcolor{black!6}Community Forensics~\cite{park2025commfor} & 99.8 & \textbf{99.9} & 99.9 & 99.9 & \textbf{99.4} & \textbf{99.3} & \textbf{97.0} & \textbf{91.8} & \textbf{99.7} & \textbf{99.4} & \textbf{84.7} & \textbf{60.1} & \textbf{98.4} & \textbf{98.7} & \textbf{76.6} & \textbf{79.9} & \textbf{95.0} & \textbf{95.4} & \textbf{98.2} & \textbf{98.6} & 83.2 & 84.6 & 52.9 & 51.2 & \textbf{99.7} & \textbf{98.4} & \textbf{91.1} & \textbf{89.0} \\
\bottomrule
\end{tabular}%
\end{adjustbox}
\end{table*}

\begin{figure}[t]
  \centering
  \includegraphics[width=\linewidth]{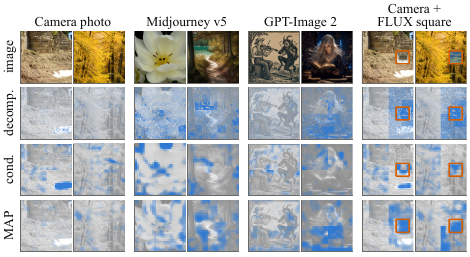}
  \caption{\textbf{What each query shows} on camera photographs, Midjourney v5 and GPT-Image2 images, and photo with a pasted $256$\,px FLUX.1 square (orange outline). Rows show the image and the outputs of the decomposition, the conditional, and the MAP queries. Blue marks stronger evidence.}
  \label{fig:explainqueries}
\end{figure}

\noindpar{RQ2: The queries show where the noise of an image is shared and which regions do not fit the rest.}
\cref{fig:explainqueries} shows the three queries on camera photographs, generated images, and photographs with a pasted generated square. The decomposition is weak on camera photographs, spreads over the whole image on generated ones, and concentrates on the pasted square in the composites. The conditional is shown relative to the median of each image, so it does not separate a generated image from a photograph. It marks instead the regions whose noise does not continue that of their surroundings, such as the pasted square. The MAP predicts little of a camera photograph, whose noise is almost independent between tiles, and more of a generated region, whose noise is shared with its neighbours. More examples, and more evidence about the explanation of the detection are reported in~\cref{supp:explain}.
\smallskip

\noindpar{RQ3: One decision of \methodname costs $0.14$ GFLOPs and $25$\,ms, the least among training-free detectors.}
\cref{tab:speed} reports the cost of one decision. \methodname needs $0.14$ GFLOPs, more than $2000$ times fewer than RIGID, the cheapest training-free competitor. From the file to the decision, it takes $25.3$\,ms on a GPU and about $60$\,ms on a CPU, and most of this time is spent decoding the image, since the method itself runs in $3.3$\,ms and $39.4$\,ms. RIGID is about $8\times$ slower on both devices. Only the supervised Community Forensics is as fast. \methodname uses $2.3$\,GB of peak memory, close to RIGID and WaRPAD and less than the other detectors. The cost is low because \methodname runs no pretrained network and computes its parameters in closed form, which also keeps it practical on CPU (see in~\cref{supp:cost}).

\begin{table}[t]
  \centering
  \caption{\textbf{Cost per image.} GFLOPs, Peak Mem. (GB), and Inference/Detection times (ms) are measured on an RTX 4080 GPU and an i7-13700K CPU, averaged over 64 images. Inf.: time from decoded image to decision. Det.: from the file to decision. Pretr.: uses a pretrained network. Marks are as in \cref{tab:tprfpr}.}
  \label{tab:speed}
  \footnotesize
  \setlength{\tabcolsep}{3pt}
  \begin{adjustbox}{max width=\columnwidth}
\begin{tabular}{lcrrrrrr}
\toprule
 & & & & \multicolumn{2}{c}{\emph{GPU}} & \multicolumn{2}{c}{\emph{CPU}} \\
\cmidrule(lr){5-6}\cmidrule(lr){7-8}
Method & Pretr. & GFLOPs\,$\downarrow$ & Peak Mem.\,$\downarrow$ & Inf.\,$\downarrow$ & Det.\,$\downarrow$ & Inf.\,$\downarrow$ & Det.\,$\downarrow$ \\
\midrule
\rowcolor{nfpblue!6}\methodname (ours) & no & \best{0.139} & 2.3 & \best{3.3} & \best{25.3} & \best{39.4} & \best{59.9} \\
\midrule
AEROBLADE~\cite{ricker2024aeroblade} & yes & 11206 & 10.5 & 334 & 352 & 14765 & 14784 \\
RIGID~\cite{he2024rigid} & yes & \second{324} & \best{1.7} & \second{26.3} & \second{45.3} & \second{337} & \second{356} \\
WaRPAD~\cite{choi2025warpad} & yes & 5185 & \second{2.1} & 165 & 190 & 5206 & 5225 \\
FSD~\cite{nguyen2025fsd} & yes & 2538 & 10.5 & 3512 & 3540 & 6732 & 6630 \\
RealStats~\cite{zisman2026realstats} & yes & 648 & 3.1 & 81.0 & 100 & 731 & 762 \\
\midrule
\rowcolor{black!6}SPAI~\cite{karageorgiou2025spai} & yes & 525 & 10.2 & 30.7 & 49.6 & 556 & 578 \\
\rowcolor{black!6}B-Free~\cite{guillaro2025bfree} & yes & 1418 & 8.2 & 131 & 149 & 2280 & 2299 \\
\rowcolor{black!6}Comm.\ Forensics~\cite{park2025commfor} & yes & \textbf{31.0} & \textbf{0.6} & \textbf{4.7} & \textbf{23.8} & \textbf{37.8} & \textbf{57.4} \\
\bottomrule
\end{tabular}%
\end{adjustbox}
\end{table}


\section{Conclusion and Limitations}
\label{sec:conclusion}

In this work, we presented \methodname, a training-free detector of generated images. 
It treats detection as a hypothesis test on the noise residual of an image, and it is based on two different metrics. The Scale Evidence measures how the residual variance is distributed across the levels of a quadtree. Whereas the Phase Evidence separates the diagonal pattern of a colour mosaic from the row and column patterns of a generator. The two pieces of evidence are combined into a single score used to rank the test image against camera photographs from a calibration set. This allows us to control the False-Positive Rate at level $\alpha$ in finite samples.

We also proved that the same quadtree defines a Gaussian model. Its maximum-likelihood parameters are the variances of the scale evidence, so explaining a decision requires no extra fitting. The model supports exact queries, and we investigate three of the many it allows. (i) Decomposition shows where the evidence lies in the image. (ii) Conditional tests whether a region is consistent with its surroundings. (iii) MAP predicts what a camera would have left in a region. None of these queries needs gradients, sampling, or perturbations of the input.

The experiments confirm each of these properties. Among training-free detectors, \methodname is the most accurate. It leads on every lab benchmark and remains first or second in its group on all other benchmarks. On the most recent generators, it outperforms even the supervised detectors. It is the fastest as well, and it runs in real time even without a GPU. Finally, its explanations match what each image contains. They stay weak on camera photographs and spread over generated images. 

\noindpar{Limitations and Future Work.} \methodname relies on camera traces that processing can remove. For example, low-dimensional images do not have the needed fine-scale noise read by the scale evidence, while strong JPEG compression removes the pixel pattern read by the phase evidence. Supervised detectors are more robust in these cases, as they see such processing during training. In addition, the computation of the $p-$value of $s$ is based on a calibration set that does not necessarily have the same distribution as the images encountered at test time. In this case (which can happen when the test photographs come from different cameras or processing pipelines), exchangeability is not guaranteed. Therefore, the actual FPR can differ from the nominal one. Future work will evaluate different statistical tests and probabilistic models. Another possibility is to look for camera traces that survive downscaling and compression.

\section*{LLM Usage Statement}
Claude (Anthropic) and ChatGPT (OpenAI) were used in this work as follows. For the code, they were used to assist with
debugging. For the manuscript, they were used to assist with
drafting portions of the text and to correct grammar and revise the writing for clarity, organization, and readability throughout the paper. All LLM-assisted code and text were reviewed and verified by the authors.
The authors take full responsibility for the final manuscript, including its originality, technical claims, reported results, and references.
{
    \small
    \bibliographystyle{ieeenat_fullname}
    \bibliography{main}
}



\clearpage
\setcounter{page}{1}
\maketitlesupplementary
\appendix
\renewcommand{\thesection}{\arabic{section}}
\crefalias{section}{appendix}\crefalias{subsection}{subappendix}\crefalias{subsubsection}{subsubappendix}
\etocdepthtag.toc{supp}
\begingroup
\etocsettagdepth{main}{none}
\etocsettagdepth{supp}{subsection}
\etocsettocstyle{\section*{Contents of the Supplementary Material}}{}
\tableofcontents
\endgroup

\section{Theoretical Foundations}
\label{supp:theory}

This section gives the details and the proofs of the main text. We first describe how the residual field is computed (\cref{supp:field}), how the quadtree is built on it (\cref{supp:quadtree}), and how the sums of squares $\SSq_\ell$ are obtained (\cref{supp:ssl}). We then detail the Phase Evidence (\cref{supp:phase}). Next, we show that the density of \cref{thm:gauss} is computed by one bottom-up pass over the quadtree (\cref{supp:pc}), and we prove \cref{thm:gauss} (\cref{supp:proof}). Finally, we derive the three queries: decomposition (\cref{supp:proofmap}), conditional (\cref{supp:cond}), and MAP (\cref{supp:map}).

\subsection{Noise residuals computation}
\label{supp:field}

We detail how $\uu_0$ of~\cref{sec:scale} is computed.
Let $g$ be the grey version of a $T{\times}T$ tile (mean of the RGB channels). For each block $t$ at level $\ell=0$, of $8{\times}8$\,px, we compute the noise level, the texture, and the brightness:
\begin{equation}
\begin{aligned}
  e_{t,0} &= \log\!\big(\mathrm{std}_{t}(\Delta g)+\delta\big),\\
  w_{t,0} &= \log\!\big(\mathrm{mean}_{t}\lVert\nabla(g\ast k_3)\rVert+\delta\big),\\
  b_{t,0} &= \mathrm{mean}_{t}(g)/255,
\end{aligned}
\label{eq:block_stats}
\end{equation}
where $\Delta$ is the discrete Laplacian, $\nabla$ the image gradient, $k_3$ a $3{\times}3$ box filter, and $\delta=10^{-2}$. $\mathrm{std}_{t}$ and $\mathrm{mean}_{t}$ are taken over the pixels of block $t$.
The noise level $e_{t,0}$ follows~\cite{immerkaer1996fast}. First, the Laplacian removes the smooth content of the image, so what is left in a block is mostly noise. 
Then, the texture $w_{t,0}$ is calculated following~\cite{liu2013single}, where it is the mean gradient magnitude of the block, computed after the box filter so that it responds to image structure rather than to the noise itself. 
The brightness $b_{t,0}$ is the mean grey value of the block, scaled to $[0,1]$.
The noise level of a block depends on its texture and
brightness~\cite{foi2008practical,liu2008noise}, and this dependence changes from image to image. We therefore remove it \emph{within each tile}, by least squares:
\begin{equation}
\begin{aligned}
  &\hat{\bm\beta}=\argmin_{\bm\beta}\sum_{t}\big(e_{t,0}-\bm\beta^{\top}\phi(w_{t,0},b_{t,0})\big)^2,\\
  &\phi(w,b)=[\,w,\ w^2,\ b,\ b^2,\ wb,\ 1\,].
\end{aligned}
\label{eq:regress}
\end{equation}
The quadratic terms and the product $wb$ let the fit follow a dependence that is not linear.
The predicted noise level of block $t$ is $\hat e_{t,0}=\hat{\bm\beta}^{\top}\phi(w_{t,0},b_{t,0})$.
We keep the residuals, standardised to unit variance over the tile:
\begin{equation}
  u_{t,0}=\frac{e_{t,0}-\hat e_{t,0}}{\sigma_r},
\end{equation}
where $\sigma_r$ is the standard deviation of $e_{t,0}-\hat e_{t,0}$ across all blocks at $\ell=0$ within the same tile.
Arranged on the grid of the blocks, the values $u_{t,0}$ form the field $\uu_0\in\mathbb{R}^{(T/8)\times(T/8)}$.
A positive $u_{t,0}$ means that block $t$ is noisier than the tile predicts for its texture and brightness; a negative one means that it is cleaner.
The field thus shows where, and how, the noise departs from the tile's own trend.
Since $\phi$ contains the constant $1$, the least-squares residuals $e_{t,0}-\hat e_{t,0}$ sum to zero over the blocks of the tile. Hence $\uu_0$ has zero mean, and the root of the quadtree stores $u_L=0$ (\cref{supp:quadtree}).

\subsection{How to construct the quadtree}
\label{supp:quadtree}

\begin{figure}
    \centering
\definecolor{nfpleaf}{HTML}{F2A33A}%
\resizebox{\columnwidth}{!}{%
\begin{tikzpicture}[font=\scriptsize, >={Stealth[length=3pt,width=2.6pt]},
    head/.style={font=\scriptsize\bfseries, text=nfpink, anchor=base west},
    gl/.style={font=\scriptsize, text=nfpink, anchor=base},
    cv/.style={font=\tiny, text=nfpink, inner sep=0pt},
    note/.style={font=\tiny, text=nfpink, anchor=north, align=center, inner sep=1pt},
    thin/.style={draw=white, line width=0.5pt},
    quad/.style={draw=nfpblue, line width=0.7pt},
    frame/.style={draw=nfpdark, line width=0.7pt},
    op/.style={->, draw=nfpmuted, line width=0.5pt},
    opl/.style={font=\tiny, text=nfpmuted, anchor=south, inner sep=1.5pt}]
  \def\c{0.42}
  \def\g{1.68}
  \def\xA{0}\def\xB{2.9}\def\xC{5.8}
  \def\yT{0}\def\yB{-2.75}
  \node[head] at (\xA,\yT+0.62) {Values: every parent is the mean of its four children};
  \node[gl] at (\xA+\g/2,\yT+0.12) {$\uu_0$ \ (level $0$)};
  \node[gl] at (\xB+\g/2,\yT+0.12) {$\uu_1$ \ (level $1$)};
  \node[gl] at (\xC+\g/2,\yT+0.12) {$u_L$ \ (root, $L=2$)};
  \fill[nfpdark!14] (\xA,\yT) rectangle (\xA+\g,\yT-\g);
  \foreach \r/\vals in {0/{2,4,1,1},1/{3,7,0,2},2/{6,4,4,1},3/{5,5,2,1}} {
    \foreach \v [count=\k from 0] in \vals {
      \node[cv] at ({\xA+(\k+0.5)*\c},{\yT-(\r+0.5)*\c}) {$\v$};
    }
  }
  \foreach \k in {1,3} {\draw[thin] (\xA+\k*\c,\yT) -- (\xA+\k*\c,\yT-\g) (\xA,\yT-\k*\c) -- (\xA+\g,\yT-\k*\c);}
  \draw[quad] (\xA+2*\c,\yT) -- (\xA+2*\c,\yT-\g) (\xA,\yT-2*\c) -- (\xA+\g,\yT-2*\c);
  \draw[frame] (\xA,\yT) rectangle (\xA+\g,\yT-\g);
  \draw[draw=nfpleaf!85!black, line width=0.8pt] (\xA+0.03,\yT-0.03) rectangle (\xA+2*\c-0.03,\yT-2*\c+0.03);
  \fill[nfpblue!30] (\xB,\yT) rectangle (\xB+\g,\yT-\g);
  \foreach \r/\vals in {0/{4,1},1/{5,2}} {
    \foreach \v [count=\k from 0] in \vals {
      \node[cv, font=\scriptsize] at ({\xB+(\k+0.5)*2*\c},{\yT-(\r+0.5)*2*\c}) {$\v$};
    }
  }
  \draw[quad] (\xB+2*\c,\yT) -- (\xB+2*\c,\yT-\g) (\xB,\yT-2*\c) -- (\xB+\g,\yT-2*\c);
  \draw[frame] (\xB,\yT) rectangle (\xB+\g,\yT-\g);
  \draw[draw=nfpleaf!85!black, line width=0.8pt] (\xB+0.03,\yT-0.03) rectangle (\xB+2*\c-0.03,\yT-2*\c+0.03);
  \fill[white] (\xC,\yT) rectangle (\xC+\g,\yT-\g);
  \node[cv, font=\small] at (\xC+\g/2,\yT-\g/2) {$3$};
  \draw[frame] (\xC,\yT) rectangle (\xC+\g,\yT-\g);
  \draw[op] (\xA+\g+0.1,\yT-\g/2) -- (\xB-0.1,\yT-\g/2) node[opl, midway] {mean of $4$};
  \draw[op] (\xB+\g+0.1,\yT-\g/2) -- (\xC-0.1,\yT-\g/2) node[opl, midway] {mean of $4$};

  \node[head] at (\xA,\yB+0.62) {Differences from the parent, at the resolution of the minimum-size tiles};
  \node[gl] at (\xA+\g/2,\yB+0.12) {$u_{t,0}-u_{\mathrm{parent}(t),1}$};
  \node[gl] at (\xB+\g/2,\yB+0.12) {$u_{t,1}-u_{\mathrm{parent}(t),2}$};
  \fill[nfpleaf!15] (\xA,\yB) rectangle (\xA+\g,\yB-\g);
  \foreach \r/\vals in {0/{-2,0,0,0},1/{-1,3,-1,1},2/{1,-1,2,-1},3/{0,0,0,-1}} {
    \foreach \v [count=\k from 0] in \vals {
      \node[cv] at ({\xA+(\k+0.5)*\c},{\yB-(\r+0.5)*\c}) {$\v$};
    }
  }
  \foreach \k in {1,3} {\draw[thin] (\xA+\k*\c,\yB) -- (\xA+\k*\c,\yB-\g) (\xA,\yB-\k*\c) -- (\xA+\g,\yB-\k*\c);}
  \draw[quad] (\xA+2*\c,\yB) -- (\xA+2*\c,\yB-\g) (\xA,\yB-2*\c) -- (\xA+\g,\yB-2*\c);
  \draw[frame] (\xA,\yB) rectangle (\xA+\g,\yB-\g);
  \fill[nfpleaf!15] (\xB,\yB) rectangle (\xB+\g,\yB-\g);
  \foreach \r/\vals in {0/{1,1,-2,-2},1/{1,1,-2,-2},2/{2,2,-1,-1},3/{2,2,-1,-1}} {
    \foreach \v [count=\k from 0] in \vals {
      \node[cv, text=nfpink!70] at ({\xB+(\k+0.5)*\c},{\yB-(\r+0.5)*\c}) {$\v$};
    }
  }
  \foreach \k in {1,3} {\draw[draw=white, line width=0.4pt, dash pattern=on 1pt off 1pt]
    (\xB+\k*\c,\yB) -- (\xB+\k*\c,\yB-\g) (\xB,\yB-\k*\c) -- (\xB+\g,\yB-\k*\c);}
  \draw[draw=white, line width=0.9pt] (\xB+2*\c,\yB) -- (\xB+2*\c,\yB-\g) (\xB,\yB-2*\c) -- (\xB+\g,\yB-2*\c);
  \draw[frame] (\xB,\yB) rectangle (\xB+\g,\yB-\g);
  \node[note] at (\xA+\g/2,\yB-\g-0.08)
    {$\SSq_0=24$,\quad $\df_0=12$};
  \node[note] at (\xB+\g/2,\yB-\g-0.08)
    {$\SSq_1=4\cdot10=40$,\quad $\df_1=3$};
  \node[font=\tiny, text=nfpink, anchor=north west, align=left, text width=2.3cm, inner sep=0pt]
    at (\xC,\yB-0.02)
    {\textbf{Factor $4^{\ell}$.} A tile of level $\ell$ covers $4^{\ell}$ minimum-size tiles, so its difference is counted $4^{\ell}$ times.\\[3pt]
     \textbf{Three free values.} The differences of the four children of a parent sum to $0$: each blue quadrant at level $0$, the whole grid at level $1$.};
\end{tikzpicture}}%
\caption{\textbf{Construction of the quadtree on a $4{\times}4$ field ($L=2$).}
Top: every parent stores the mean of its four children (\cref{eq:qtmean}), from the minimum-size tiles $\uu_0$ to the root $u_L$; the values are illustrative, since for the residuals of \cref{supp:field} the root stores $u_L=0$. The tile outlined in orange is the example of \cref{fig:bottomup}a.
Bottom: the difference of every tile from its parent, drawn at the resolution of the minimum-size tiles. The sum of their squares is $\SSq_\ell$ (\cref{eq:ssl}), and the differences of the four children of each parent (each blue quadrant at level $0$, the whole grid at level $1$) sum to zero, so only three are free.}
\label{fig:qtgrid}
\end{figure}
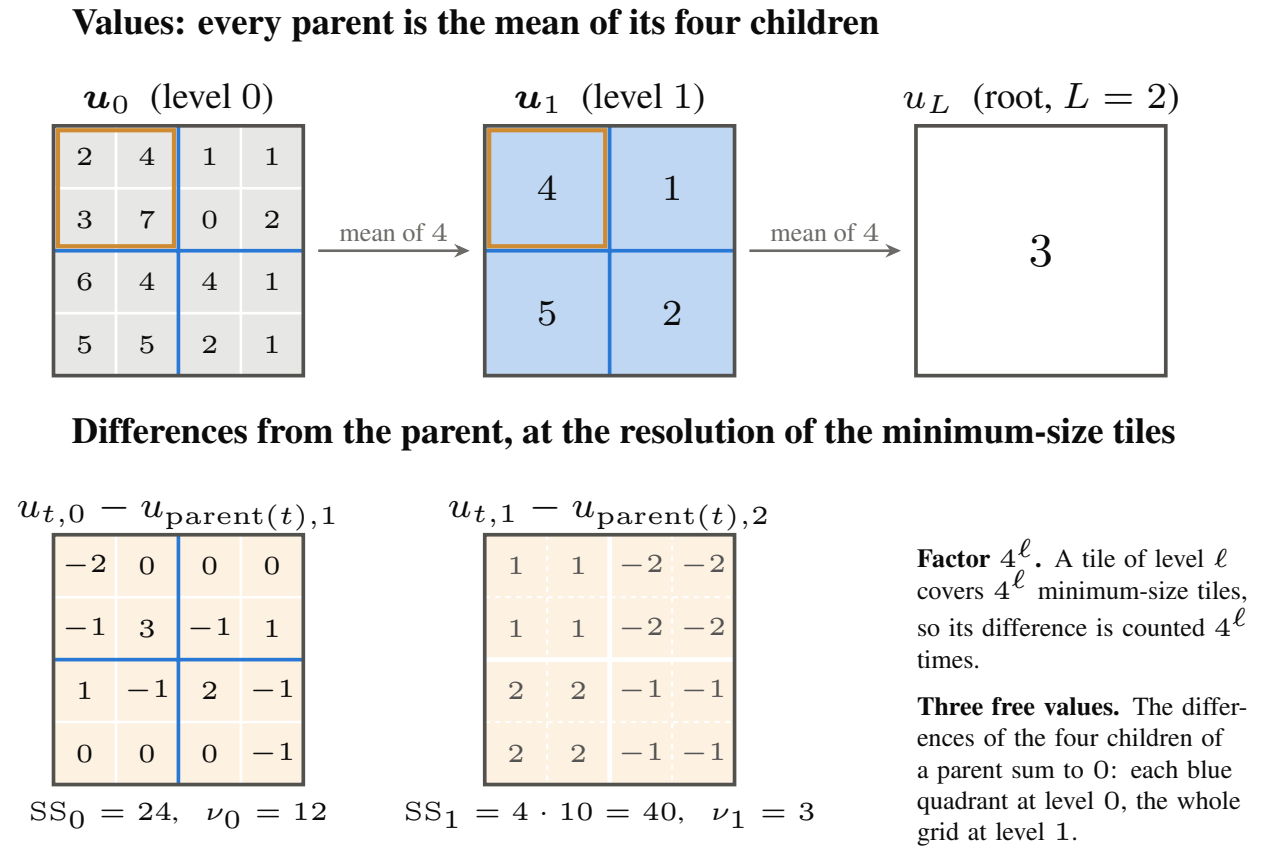

We detail how the quadtree of \cref{sec:scale} is built on the residual field $\uu_0$ of \cref{supp:field} (\cref{fig:quadtree} and \cref{fig:qtgrid}, top). We take $T/8=2^{L}$, so that the $T{\times}T$\,px tile of the image splits exactly into $2^{L}\times2^{L}$ minimum-size tiles of $8{\times}8$\,px. The root of the quadtree is the whole $T{\times}T$\,px tile. Every tile larger than the minimum size, the root included, is the parent of four children, the four equal quadrants of its region, and the minimum-size tiles are the leaves. Hence, the quadtree has $L+1$ levels: level $\ell$ contains $4^{L-\ell}$ tiles of $8\cdot2^{\ell}$\,px per side, from the $N=4^{L}$ minimum-size tiles at $\ell=0$ to the root $r$ at $\ell=L$. We call \emph{tile of level $\ell$} the region of a node of level $\ell$: the tiles of level $0$ are the minimum-size tiles, and the tile of level $L$ is the $T{\times}T$\,px tile itself.

For a tile $t$ of level $\ell$, we write $\mathrm{ch}(t)$ for its four children, of level $\ell-1$, and $\mathrm{parent}(t)$ for its parent, of level $\ell+1$. For a minimum-size tile $t$, we write $\mathrm{anc}_\ell(t)$ for its ancestor at level $\ell$, that is, the tile of level $\ell$ that contains it, so that $\mathrm{anc}_0(t)=t$, $\mathrm{anc}_1(t)=\mathrm{parent}(t)$ and $\mathrm{anc}_L(t)=r$. When two minimum-size tiles appear in the same expression, we write them $t$ and $t'$.

The leaves store the residuals $u_{t,0}$ of \cref{supp:field}, and every parent stores the mean of its four children,
\begin{equation}
  u_{t,\ell+1}=\frac14\sum_{c\in\mathrm{ch}(t)}u_{c,\ell},\qquad \ell=0,\dots,L-1,
  \label{eq:qtmean}
\end{equation}
computed from the leaves to the root. Since the four children have the same size, $u_{t,\ell}$ is also the mean of the $4^{\ell}$ residuals of the minimum-size tiles inside $t$, and the root stores the mean of the whole field, which we write $u_L\equiv u_{r,L}$. For the residuals of \cref{supp:field}, $u_L=0$; \cref{fig:qtgrid} uses illustrative values with $u_L\neq0$. The values of level $\ell$ form the field $\uu_\ell$, with $2^{L-\ell}\times2^{L-\ell}$ entries. In the proofs that follow, we identify $\uu_0$ with its vectorisation in $\mathbb{R}^{N}$. Each tile is visited once, and the quadtree has $\sum_{\ell=0}^{L}4^{L-\ell}<\frac43N$ tiles, so building it takes time linear in $N$.

\subsection{\texorpdfstring{How the sums of squares $\SSq_\ell$ are computed}{How the sums of squares SS-l are computed}}
\label{supp:ssl}

Once the quadtree is built (\cref{supp:quadtree}), \cref{eq:ssl} compares every tile of level $\ell<L$ with its parent. The sums $\SSq_\ell$ can be accumulated during the same bottom-up computation: when a parent $t$ of level $\ell+1$ has computed its mean $u_{t,\ell+1}$, it adds $4^{\ell}\sum_{c\in\mathrm{ch}(t)}\big(u_{c,\ell}-u_{t,\ell+1}\big)^2$ to $\SSq_\ell$. After this, further evaluation is needed, and the cost stays linear in $N$. In the example of \cref{fig:qtgrid}, this gives $\SSq_0=24$ and $\SSq_1=4\cdot10=40$.

The factor $4^{\ell}$ is the number of minimum-size tiles inside a tile of level $\ell$. If the difference of a tile from its parent is written once for each of its tiles at $\ell=0$ (\cref{fig:qtgrid}, bottom), \cref{eq:ssl} becomes a sum over the $N$ minimum-size tiles,
\begin{equation}
  \SSq_\ell=\sum_{t\,\in\,\text{level }0}\big(u_{\mathrm{anc}_\ell(t),\ell}-u_{\mathrm{anc}_{\ell+1}(t),\ell+1}\big)^2,
  \label{eq:ssblocks}
\end{equation}
so every level is measured on the same $N$ tiles at $\ell=0$, whatever the size of its tiles.

The factor also puts all the levels on the same scale. If the minimum-size tiles have independent residuals with variance $\tau_0$, as in the ideal camera model of \cref{sec:scale}, a tile of level $\ell$ has variance $\tau_0/4^{\ell}$, and the four children of a parent of level $\ell+1$ the expected sum of squared deviations is $3\tau_0/4^{\ell}$ in expectation. The factor $4^{\ell}$ makes this contribution $3\tau_0$ at every level, so the $4^{L-1-\ell}$ parents of level $\ell+1$ give $\mathbb E[\SSq_\ell]=3\cdot4^{L-1-\ell}\,\tau_0$.

This number of parents is also where $\df_\ell$ comes from. By \cref{eq:qtmean}, the four differences between the children of a parent and the parent itself sum to zero, so only three of them are free, and level $\ell$ has $\df_\ell=3\cdot4^{L-1-\ell}$ free differences ($\df_0=12$ and $\df_1=3$ in \cref{fig:qtgrid}). Hence $\mathbb E[\SSq_\ell]=\df_\ell\,\tau_0$, and the mean squares $q_\ell=\SSq_\ell/\df_\ell$ of \cref{sec:scale} estimate the same $\tau_0$ at every level, as for camera noise, the profile is flat.

More generally, under the model of \cref{eq:tree}, $\SSq_\ell=\lVert D_\ell\,\uu_0\rVert^2$ and $\mathbb E[\SSq_\ell]=\operatorname{tr}(D_\ell\Sigma)=\df_\ell\,\lambda_\ell$, where the projection $D_\ell$ and the covariance $\Sigma$ of $\uu_0$ are defined in the proof of \cref{thm:gauss} (\cref{supp:proof}, Steps 1, 3 and 4). The mean square $q_\ell$ therefore estimates $\lambda_\ell$, which grows with $\ell$ only when neighbouring minimum-size tiles share noise.

\subsection{Phase evidence background}
\label{supp:phase}
This section details how \emph{Phase Evidence} ($PE$) of~\cref{sec:phase} is computed.
We first define the residual and the phase of a pixel.
We then derive the row, column, and diagonal patterns of the $2{\times}2$ cell, and we show how they are combined across the colour channels.
Finally, we discuss which process leaves which pattern.

\begin{figure}[!ht]
    \centering
\definecolor{nfpleaf}{HTML}{F2A33A}%
\resizebox{\columnwidth}{!}{%
\begin{tikzpicture}[font=\footnotesize, >={Stealth[length=3pt,width=2.6pt]},
    head/.style={font=\small\bfseries, text=nfpink, anchor=base west},
    gl/.style={font=\footnotesize, text=nfpink, anchor=base},
    cv/.style={font=\footnotesize, text=nfpink, inner sep=0pt},
    note/.style={font=\scriptsize, text=nfpink, anchor=north, align=center, inner sep=1pt},
    thin/.style={draw=white, line width=0.5pt},
    quad/.style={draw=nfpblue, line width=0.7pt},
    frame/.style={draw=nfpdark, line width=0.7pt},
    op/.style={->, draw=nfpmuted, line width=0.5pt},
    opl/.style={font=\scriptsize, text=nfpmuted, anchor=south, inner sep=1.5pt}]
  \def\c{0.42}
  \def\g{1.68}
  \def\xA{0}\def\xB{4.75}
  \def\xM{3.0}
  \def\yT{0}\def\yB{-3.85}
  \def\dmap#1#2#3{%
    \foreach \r/\k/\v/\col in {#3} {
      \fill[\col] ({#1+\k*\c},{#2-\r*\c}) rectangle ++(\c,-\c);
      \node[cv] at ({#1+(\k+0.5)*\c},{#2-(\r+0.5)*\c}) {$\v$};
    }
    \draw[thin] ({#1+\c},{#2}) -- ({#1+\c},{#2-2*\c}) ({#1},{#2-\c}) -- ({#1+2*\c},{#2-\c});
    \draw[frame] ({#1},{#2}) rectangle ({#1+2*\c},{#2-2*\c});
    \node[gl] at ({#1+\c},{#2+0.14}) {$d_c$};}
  \def\leaves#1#2#3{\draw[op] ({#1+\g+0.1},{#2-\g/2}) -- ({#1+\xM-0.1},{#2-\g/2}) node[opl, midway] {#3};}

  \node[head] at (\xA,\yT+0.7) {(i) Colour filter array};
  \node[gl] at (\xA+\g/2,\yT+0.12) {mosaic};
  \foreach \r/\vals in {0/{R/red!22,G/green!28,R/red!22,G/green!28},1/{G/green!28,B/blue!20,G/green!28,B/blue!20},
                        2/{R/red!22,G/green!28,R/red!22,G/green!28},3/{G/green!28,B/blue!20,G/green!28,B/blue!20}} {
    \foreach \v/\col [count=\k from 0] in \vals {
      \fill[\col] ({\xA+\k*\c},{\yT-\r*\c}) rectangle ++(\c,-\c);
      \node[cv] at ({\xA+(\k+0.5)*\c},{\yT-(\r+0.5)*\c}) {\v};
    }
  }
  \foreach \k in {1,3} {\draw[thin] (\xA+\k*\c,\yT) -- (\xA+\k*\c,\yT-\g) (\xA,\yT-\k*\c) -- (\xA+\g,\yT-\k*\c);}
  \draw[quad] (\xA+2*\c,\yT) -- (\xA+2*\c,\yT-\g) (\xA,\yT-2*\c) -- (\xA+\g,\yT-2*\c);
  \draw[frame] (\xA,\yT) rectangle (\xA+\g,\yT-\g);
  \leaves{\xA}{\yT}{demosaic}
  \dmap{\xA+\xM}{\yT-\c}{0/0/-/phneg!30, 0/1/+/phpos!40, 1/0/+/phpos!40, 1/1/-/phneg!30}
  \node[note] at (\xA+\g/2,\yT-\g-0.08) {one colour measured\\per pixel, the other\\two interpolated};
  \node[note] at (\xA+\xM+\c,\yT-3*\c-0.08) {diagonal pattern\\$-$ in $PE$};

  \node[head] at (\xB,\yT+0.7) {(ii) Learned upsampler};
  \node[gl] at (\xB+\g/2,\yT+0.12) {output};
  \foreach \r/\vals in {0/{nfpdark!46,nfpdark!24,nfpdark!46,nfpdark!24},1/{nfpdark!8,nfpdark!34,nfpdark!8,nfpdark!34},
                        2/{nfpdark!46,nfpdark!24,nfpdark!46,nfpdark!24},3/{nfpdark!8,nfpdark!34,nfpdark!8,nfpdark!34}} {
    \foreach \col [count=\k from 0] in \vals {
      \fill[\col] ({\xB+\k*\c},{\yT-\r*\c}) rectangle ++(\c,-\c);
    }
  }
  \foreach \k in {1,3} {\draw[thin] (\xB+\k*\c,\yT) -- (\xB+\k*\c,\yT-\g) (\xB,\yT-\k*\c) -- (\xB+\g,\yT-\k*\c);}
  \draw[quad] (\xB+2*\c,\yT) -- (\xB+2*\c,\yT-\g) (\xB,\yT-2*\c) -- (\xB+\g,\yT-2*\c);
  \draw[frame] (\xB,\yT) rectangle (\xB+\g,\yT-\g);
  \leaves{\xB}{\yT}{$4$ weights}
  \dmap{\xB+\xM}{\yT-\c}{0/0/+/phpos!40, 0/1/+/phpos!40, 1/0/-/phneg!30, 1/1/-/phneg!30}
  \node[note] at (\xB+\g/2,\yT-\g-0.08) {each phase is made\\with its own weights};
  \node[note] at (\xB+\xM+\c,\yT-3*\c-0.08) {row (shown) or\\column pattern\\$+$ in $PE$};

  \node[head] at (\xA,\yB+0.7) {(iii) Downscaling};
  \node[gl] at (\xA+\g/2,\yB+0.12) {input};
  \fill[nfpdark!14] (\xA,\yB) rectangle (\xA+\g,\yB-\g);
  \foreach \k in {1,2,3} {\draw[thin] (\xA+\k*\c,\yB) -- (\xA+\k*\c,\yB-\g) (\xA,\yB-\k*\c) -- (\xA+\g,\yB-\k*\c);}
  \draw[frame] (\xA,\yB) rectangle (\xA+\g,\yB-\g);
  \draw[draw=nfpleaf!85!black, line width=0.8pt] (\xA+0.03,\yB-0.03) rectangle (\xA+3*\c-0.03,\yB-3*\c+0.03);
  \draw[draw=nfpleaf!85!black, line width=0.8pt, dash pattern=on 1.5pt off 1pt] (\xA+\c+0.03,\yB-\c-0.03) rectangle (\xA+\g-0.03,\yB-\g+0.03);
  \leaves{\xA}{\yB}{$1$ filter}
  \dmap{\xA+\xM}{\yB-\c}{0/0/0/nfpdark!14, 0/1/0/nfpdark!14, 1/0/0/nfpdark!14, 1/1/0/nfpdark!14}
  \node[note] at (\xA+\g/2,\yB-\g-0.08) {every output pixel\\is made with the\\same filter};
  \node[note] at (\xA+\xM+\c,\yB-3*\c-0.08) {no pattern\\$d_c=0$};

  \node[head] at (\xB,\yB+0.7) {(iv) Symmetric upscaling};
  \node[gl] at (\xB+\g/2,\yB+0.12) {output};
  \fill[nfpblue!30] (\xB,\yB) rectangle (\xB+\g,\yB-\g);
  \foreach \k in {1,3} {\draw[thin] (\xB+\k*\c,\yB) -- (\xB+\k*\c,\yB-\g) (\xB,\yB-\k*\c) -- (\xB+\g,\yB-\k*\c);}
  \draw[quad] (\xB+2*\c,\yB) -- (\xB+2*\c,\yB-\g) (\xB,\yB-2*\c) -- (\xB+\g,\yB-2*\c);
  \draw[frame] (\xB,\yB) rectangle (\xB+\g,\yB-\g);
  \draw[draw=nfpdark, line width=0.5pt, dash pattern=on 1.5pt off 1pt]
    (\xB+\c,\yB+0.06) -- (\xB+\c,\yB-2*\c-0.06) (\xB-0.06,\yB-\c) -- (\xB+2*\c+0.06,\yB-\c);
  \leaves{\xB}{\yB}{mirror}
  \dmap{\xB+\xM}{\yB-\c}{0/0/0/nfpdark!14, 0/1/0/nfpdark!14, 1/0/0/nfpdark!14, 1/1/0/nfpdark!14}
  \node[note] at (\xB+\g/2,\yB-\g-0.08) {the four phases\\of a cell are\\mirror images};
  \node[note] at (\xB+\xM+\c,\yB-3*\c-0.08) {no pattern\\$d_c=0$};
\end{tikzpicture}}%
\caption{\textbf{Which process leaves which pattern.}
Each panel shows a process (left) and the values of $d_c$ that it leaves at the four phases of the $2{\times}2$ cell (right).
The sign $+$ means a stronger residual, the sign $-$ a weaker one, and $0$ no difference between the phases.
Blue lines separate the $2{\times}2$ cells.
(i) A colour filter array leaves a diagonal pattern, which enters $PE$ with a negative sign (\cref{eq:phase}).
(ii) A learned upsampler computes the pixels of each of the four phases with a different set of weights (shown as four greys), and thus leaves a row or a column pattern, which enters $PE$ with a positive sign.
(iii) Downscaling makes every output pixel with the same filter (orange outlines), so $d_c=0$.
(iv) Symmetric upscaling makes the four phases of a cell mirror images of each other (dashed axes), so again $d_c=0$.}
\label{fig:phase_processes}
\end{figure}
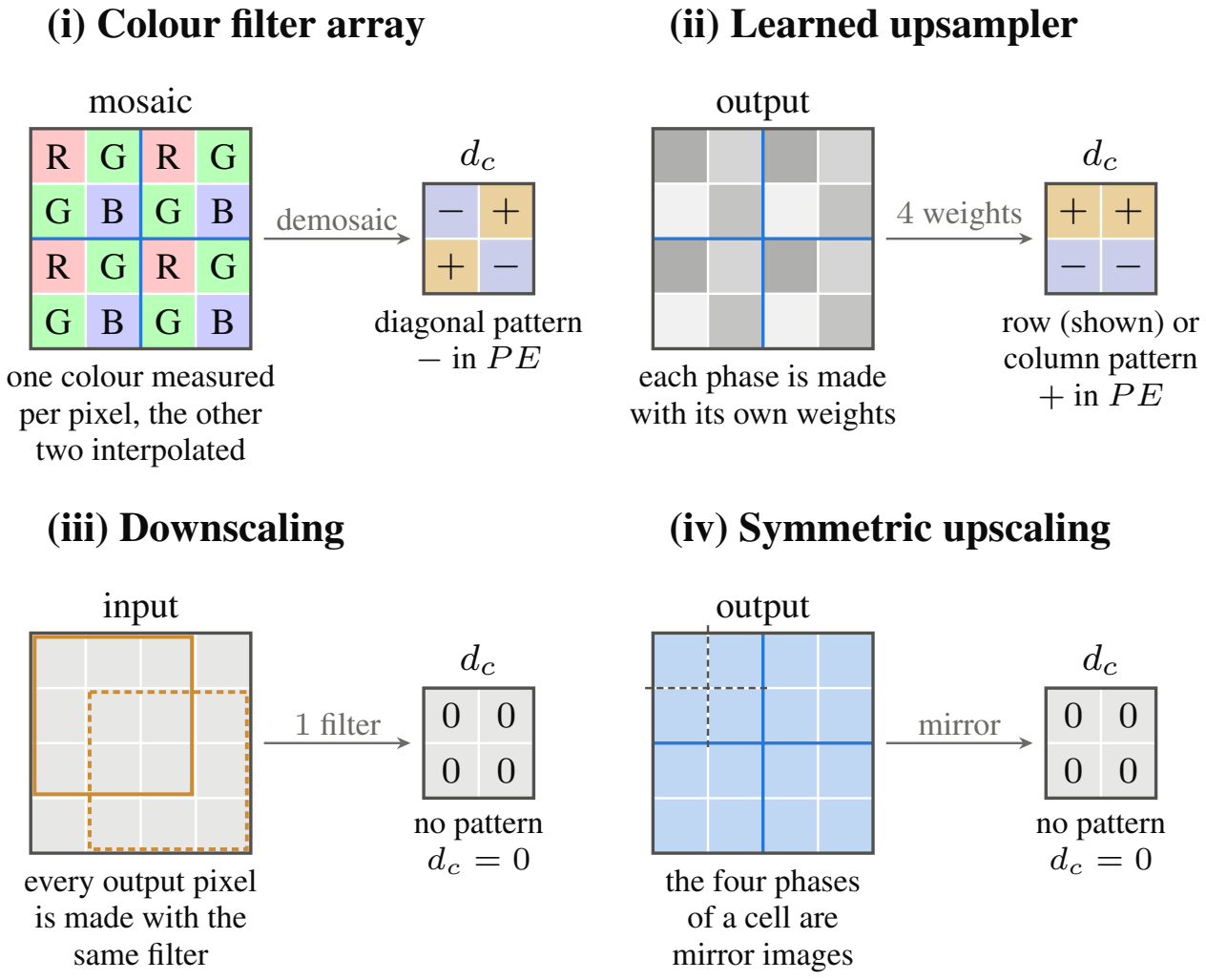

\noindpar{Residual and phase.}
Let $\bm x^{c}$ be the colour channel $c\in\{R,G,B\}$ of the image.
Its residual $r_c=-\tfrac14\Delta\bm x^{c}$ is the part of a pixel that its four neighbours do not predict.
It is the same Laplacian residual used to estimate the noise level~\cite{immerkaer1996fast}.
Following~\cite{gallagher2008demosaicing}, the \emph{phase} of pixel $(i,j)$ is its position $(i\bmod2,\ j\bmod2)$ in its $2{\times}2$ cell.
Let $\bar r_c(h,k)^2$ be the mean of $r_c^2$ over the pixels of phase $(h,k)$.
We define $d_c(h,k)$ as $\log\bar r_c(h,k)^2$ minus its mean over the four phases, so that the four values of $d_c$ sum to zero.

\noindpar{The three patterns.}
Four centred values split exactly into a row, a column and a diagonal pattern, as the three detail components of a one-level Haar decomposition~\cite{mallat1989theory}.
Their strengths are those used in \cref{sec:phase},
\begin{equation}
\begin{aligned}
  P^{\mathrm{row}}_c  &= \tfrac12\big[d_c(0,0)+d_c(0,1)-d_c(1,0)-d_c(1,1)\big],\\
  P^{\mathrm{col}}_c  &= \tfrac12\big[d_c(0,0)-d_c(0,1)+d_c(1,0)-d_c(1,1)\big],\\
  P^{\mathrm{diag}}_c &= \tfrac12\big[d_c(0,0)-d_c(0,1)-d_c(1,0)+d_c(1,1)\big].
\end{aligned}
\label{eq:patterns}
\end{equation}
The vectors $\tfrac12(1,1,-1,-1)$, $\tfrac12(1,-1,1,-1)$ and $\tfrac12(1,-1,-1,1)$ are an orthonormal basis of the centred vectors of $\mathbb R^4$.
Therefore, \cref{eq:patterns} is an exact and unique split of $d_c$.
It also follows that $E=\sum_c\lVert d_c\rVert^2$ equals the total energy of the three patterns.

\noindpar{Coherence between channels.}
A pattern left by how the pixels were made acts on the three channels at once~\cite{ho2010interchannel}.
The content of the image can also produce a row, column, or diagonal pattern in one channel by chance.
However, it rarely produces the same pattern with the same sign in all three channels.
The score $\operatorname{coh}$ keeps only the part of a pattern that the channels share.
It can be written as $\operatorname{coh}(P)=\big((\sum_cP_c)^2-\sum_cP_c^2\big)/6$.
This form shows that $-\tfrac16E\le PE\le\tfrac13E$ for the $PE$ of \cref{eq:phase}.
Moving the phase origin by one pixel along the rows changes the sign of $P^{\mathrm{row}}_c$ and $P^{\mathrm{diag}}_c$ in every channel.
Moving it along the columns changes the sign of $P^{\mathrm{col}}_c$ and $P^{\mathrm{diag}}_c$.
A sign shared by all channels cancels in each $\operatorname{coh}$, so $PE$ does not depend on where the phase origin is put.

\noindpar{Which process leaves which pattern.}
We consider four cases, which are shown in \cref{fig:phase_processes}.
(i)~A \emph{colour filter array} samples green on the diagonal, and red and blue on opposite corners of the cell.
Interpolated and measured pixels thus alternate with period two~\cite{popescu2005cfa,gallagher2008demosaicing}.
Demosaicing and colour processing then mix the channels, so a diagonal pattern is shared by all three.
This pattern enters $PE$ with a negative sign.
(ii)~A \emph{learned upsampler} (transposed or sub-pixel convolution) makes the four positions with different weights, in all channels at once~\cite{odena2016deconvolution,durall2020watch,tan2024npr}.
This typically leaves a row or a column pattern, which enters $PE$ with a positive sign.
Which pattern it leaves depends on its weights, and a stride-$2$ transposed convolution can leave a diagonal.
(iii)~\emph{Downscaling} makes every output pixel by applying the same filter over many input pixels.
For a stationary input, the residual variance is then the same at every output position, and $d_c=0$ at any factor~\cite{popescu2005resampling,kirchner2008resampling}.
(iv)~\emph{Symmetric upscaling} (nearest, bilinear, bicubic) makes the four output positions of a cell mirror images of each other.
These positions have equal residual variance, so again $d_c=0$.

\subsection{Proof of the Gaussian quadtree theorem}
\label{supp:proof}
\thmgauss*

\begin{proof}
\emph{Step 1 (the averaging matrices are nested projections).}
We use $N$, the minimum-size tiles $t,t'$ and their ancestors $\mathrm{anc}_\ell(t)$ as in \cref{supp:quadtree}, and we write $\mathbf 1\in\mathbb R^{N}$ for the vector of ones. For $\ell=0,\dots,L$, let $A_\ell\in\mathbb R^{N\times N}$ be the matrix that replaces each entry by the average of the tile of level $\ell$ that contains it:
\begin{equation}
\begin{aligned}
  (A_\ell)_{tt'}&=\frac{1}{4^{\ell}}\,\big[\mathrm{anc}_\ell(t)=\mathrm{anc}_\ell(t')\big],\\
  (A_\ell\,\uu_0)_{t}&=u_{\mathrm{anc}_\ell(t),\ell},
\end{aligned}
  \label{eq:avgmat}
\end{equation}
where $[\cdot]$ is $1$ if the condition holds and $0$ otherwise. In particular $A_0=I$ and $A_L=\frac1N\mathbf 1\mathbf 1^{\top}$.
Each $A_\ell$ is symmetric. Averaging twice over the same tile changes nothing, so $A_\ell^2=A_\ell$. If $\ell\le k$, a tile of level $k$ is a union of tiles of level $\ell$, so averaging over the small tiles and then over the large one, or in the opposite order, gives the average over the large one:
\begin{equation}
  A_\ell A_k=A_k A_\ell=A_{\max(\ell,k)} .
  \label{eq:nested}
\end{equation}
Define $D_\ell=A_\ell-A_{\ell+1}$ for $\ell=0,\dots,L-1$. By \cref{eq:nested},
\begin{equation}
\begin{aligned}
  D_\ell^2&=A_\ell-2A_{\ell+1}+A_{\ell+1}=D_\ell,\\
  D_\ell D_k&=A_k-A_{k+1}-A_k+A_{k+1}=0\quad(\ell<k),\\
  D_\ell A_L&=A_L-A_L=0 .
\end{aligned}
\end{equation}
Hence $D_0,\dots,D_{L-1},A_L$ are orthogonal projections onto mutually orthogonal subspaces.
In the sum $\sum_{\ell=0}^{L-1}D_\ell+A_L$, each $A_{\ell+1}$ appears once with a minus sign, and once with a plus sign, so all the terms cancel except the first,
\begin{equation}
  \sum_{\ell=0}^{L-1}D_\ell+A_L=A_0=I ,
\end{equation}
and these subspaces therefore span $\mathbb R^{N}$.
The rank of a projection is its trace, and $\operatorname{tr}A_\ell=N/4^{\ell}=4^{L-\ell}$, so that
\begin{equation}
  \operatorname{rank}D_\ell=4^{L-\ell}-4^{L-\ell-1}=3\cdot4^{L-1-\ell}=\df_\ell,
\end{equation}
and $\operatorname{rank}A_L=1$.

\emph{Step 2 (proof of (i)).}
By \cref{eq:tree}, $\uu_0$ is $\mu\mathbf 1$ plus a linear function of the independent Gaussian noise terms, so it is Gaussian with mean $\mu\mathbf 1$. Two minimum-size tiles $t$ and $t'$ share the noise term of level $\ell$ exactly when they lie in the same tile of level $\ell$, that is, when $\mathrm{anc}_\ell(t)=\mathrm{anc}_\ell(t')$, and different noise terms are independent. Therefore
\begin{equation}
  \operatorname{Cov}(u_{t,0},u_{t',0})=\sum_{\ell=0}^{L-1}\tau_\ell\,\big[\mathrm{anc}_\ell(t)=\mathrm{anc}_\ell(t')\big],
\end{equation}
and by \cref{eq:avgmat} the covariance matrix of $\uu_0$ is
\begin{equation}
  \Sigma=\sum_{\ell=0}^{L-1}4^{\ell}\tau_\ell\,A_\ell .
  \label{eq:cov}
\end{equation}

\emph{Step 3 (spectral form of $\Sigma$).}
Since $A_\ell=\sum_{k=\ell}^{L-1}D_{k}+A_L$, replacing in \cref{eq:cov} and exchanging the two sums gives
\begin{equation}
\begin{aligned}
  \Sigma&=\sum_{k=0}^{L-1}\Big(\sum_{\ell=0}^{k}4^{\ell}\tau_\ell\Big)D_{k}+\Big(\sum_{\ell=0}^{L-1}4^{\ell}\tau_\ell\Big)A_L\\
  &=\sum_{k=0}^{L-1}\lambda_{k}\,D_{k}+\lambda_{L-1}\,A_L .
\end{aligned}
  \label{eq:spectral}
\end{equation}
By Step 1, this is an eigendecomposition: $\Sigma$ has the eigenvalue $\lambda_\ell$ with multiplicity $\df_\ell$, for $\ell=0,\dots,L-1$, and the eigenvalue $\lambda_{L-1}$ once more, with eigenvector $\mathbf 1$. All eigenvalues are positive because $\lambda_\ell\ge\tau_0>0$ by the assumptions of the theorem. Hence
\begin{equation}
\begin{aligned}
  \det\Sigma&=\lambda_{L-1}\prod_{\ell=0}^{L-1}\lambda_\ell^{\df_\ell},\\
  \Sigma^{-1}&=\sum_{\ell=0}^{L-1}\frac{1}{\lambda_\ell}\,D_\ell+\frac{1}{\lambda_{L-1}}\,A_L .
\end{aligned}
  \label{eq:detinv}
\end{equation}

\emph{Step 4 (the quadratic form).}
Let $\bm y=\uu_0-\mu\mathbf 1$. Since $D_\ell\mathbf 1=\mathbf 0$ and the $D_\ell$ are projections,
\begin{equation}
  \bm{y}^{\top}\Sigma^{-1}\bm{y}
  = \sum_{\ell=0}^{L-1}
    \frac{\lVert D_\ell\,\uu_0\rVert^2}{\lambda_\ell}
  + \frac{\lVert A_L\,\bm{y}\rVert^2}{\lambda_{L-1}} .
\end{equation}
By \cref{eq:avgmat}, $(D_\ell\,\uu_0)_{t}=u_{\mathrm{anc}_\ell(t),\ell}-u_{\mathrm{anc}_{\ell+1}(t),\ell+1}$, so by \cref{eq:ssblocks}
\begin{equation}
  \lVert D_\ell\,\uu_0\rVert^2=\sum_{t\,\in\,\text{level }0}\big(u_{\mathrm{anc}_\ell(t),\ell}-u_{\mathrm{anc}_{\ell+1}(t),\ell+1}\big)^2=\SSq_\ell .
\end{equation}
Every entry of $A_L\bm y$ equals $u_L-\mu$, so $\lVert A_L\bm y\rVert^2=4^{L}(u_L-\mu)^2$.

\emph{Step 5 (proof of (ii)).}
The Gaussian log-density is $\log p(\uu_0)=-\frac N2\log2\pi-\frac12\log\det\Sigma-\frac12\bm y^{\top}\Sigma^{-1}\bm y$. With \cref{eq:detinv} and Step 4,
\begin{equation}
\begin{aligned}
  \log p(\uu_0)={}&-\frac12\sum_{\ell=0}^{L-1}\Big(\df_\ell\log\lambda_\ell+\frac{\SSq_\ell}{\lambda_\ell}\Big)\\
  &-\frac12\log\lambda_{L-1}-\frac{4^{L}(u_L-\mu)^2}{2\lambda_{L-1}}-\frac N2\log2\pi .
\end{aligned}
  \label{eq:fulldensity}
\end{equation}
The mean of the residuals is $u_L=\frac1N\mathbf 1^{\top}\uu_0$. It is Gaussian with mean $\mu$ and variance $\frac{1}{N^2}\mathbf 1^{\top}\Sigma\,\mathbf 1=\lambda_{L-1}/4^{L}$, because $\Sigma\mathbf 1=\lambda_{L-1}\mathbf 1$. Its log-density is
\begin{equation}
  \log p(u_L)=-\frac12\log\lambda_{L-1}-\frac{4^{L}(u_L-\mu)^2}{2\lambda_{L-1}}+\frac12\log\frac{4^{L}}{2\pi},
\end{equation}
which is the second line of \cref{eq:fulldensity} up to a constant. This gives \cref{eq:treell}. The density depends on the residuals only through $\SSq_0,\dots,\SSq_{L-1}$ and $u_L$, which are computed from the averages of the quadtree.

\emph{Step 6 (the density given the mean of the residuals).}
Take an orthonormal basis of $\mathbb R^{N}$ whose first vector is $\mathbf 1/\sqrt N$. The first coordinate of $\uu_0$ is $\sqrt N\,u_L$, and the other $N-1$ coordinates describe the residuals once their mean is removed. By \cref{eq:spectral}, $\Sigma$ has no term that mixes the direction $\mathbf 1$ with the others, so the first coordinate is independent of the rest, and $p(\uu_0)$ is the product of their densities. The density of $\uu_0$ given $u_L$ is therefore $p(\uu_0)/p(u_L)$ up to a constant, and by \cref{eq:treell}
\begin{equation}
  \log p(\uu_0\mid u_L)=-\frac12\sum_{\ell=0}^{L-1}\Big(\df_\ell\log\lambda_\ell+\frac{\SSq_\ell}{\lambda_\ell}\Big)+\mathrm{const}.
  \label{eq:condmean}
\end{equation}
It does not depend on $\mu$. Since $u_L=0$ for the residuals of \cref{supp:field}, this conditional density is the one that the fits of \cref{eq:lambda} and \cref{eq:lambda_iid} maximise.

\emph{Step 7 (proof of (iii)).}
Each $\lambda_\ell$ appears in one term of \cref{eq:condmean} only, so the terms are maximised separately. The derivative is
\begin{equation}
  \frac{\partial\log p(\uu_0\mid u_L)}{\partial\lambda_\ell}
  =-\frac12\Big(\frac{\df_\ell}{\lambda_\ell}-\frac{\SSq_\ell}{\lambda_\ell^{2}}\Big)
  =\frac{\SSq_\ell-\df_\ell\,\lambda_\ell}{2\lambda_\ell^{2}} .
  \label{eq:mle}
\end{equation}
It is zero at $\lambda_\ell=\SSq_\ell/\df_\ell$, positive for smaller values and negative for larger ones, so this is the unique maximum over $\lambda_\ell>0$. The parameters of the model are the noise variances $\tau_\ell\ge0$, and from $\lambda_\ell=\sum_{j\le\ell}4^{j}\tau_j$ we get $\tau_0=\lambda_0$ and $\tau_\ell=(\lambda_\ell-\lambda_{\ell-1})/4^{\ell}$. These are non-negative exactly when the $\lambda_\ell$ do not decrease with $\ell$. In that case, the values $\SSq_\ell/\df_\ell$ correspond to valid noise variances and maximise the conditional density of the model.

When they decrease somewhere, the maximum under $\lambda_0\le\cdots\le\lambda_{L-1}$ is given by PAVA. With the mean squares $q_\ell=\SSq_\ell/\df_\ell$ of \cref{sec:scale}, each term of \cref{eq:condmean} is, up to a constant, $-\frac{\df_\ell}{2}d_{\mathrm{IS}}(q_\ell,\lambda_\ell)$, where
\begin{equation}
  d_{\mathrm{IS}}(q,\lambda)=\frac{q}{\lambda}-\log\frac{q}{\lambda}-1
\end{equation}
is the Itakura--Saito divergence, that is, the Bregman divergence of the convex function $-\log x$. Maximising \cref{eq:condmean} under the order is therefore an isotonic regression of the $q_\ell$ with weights $\df_\ell$ under a Bregman divergence. For every Bregman divergence, its solution is the least-squares isotonic regression with the same weights~\cite{robertson1988order}, which PAVA computes exactly~\cite{deleeuw2009isotone}. This gives \cref{eq:lambda}.
\end{proof}

\textbf{The fit under independence.} If only the minimum-size tiles have noise, $\tau_\ell=0$ for $\ell\ge1$ and $\lambda_\ell=\tau_0$ at every level. Then \cref{eq:condmean} becomes
\begin{equation}
  -\frac12\Big(\log\tau_0\sum_{\ell=0}^{L-1}\df_\ell+\frac{1}{\tau_0}\sum_{\ell=0}^{L-1}\SSq_\ell\Big)+\mathrm{const},
\end{equation}
which has the form of one term of \cref{eq:condmean}. By the same computation as in \cref{eq:mle}, its unique maximum is $\tau_0=\sum_\ell\SSq_\ell/\sum_\ell\df_\ell=\lambda_{iid}$, as in \cref{eq:lambda_iid}.

\paragraph{The model as an approximation.}
We showed how \Cref{eq:tree} is a model of the residuals, not an exact description of them.
The residuals of \cref{supp:field} satisfy linear constraints by construction; therefore, they are least-squares residuals, so they are orthogonal to each of the six features of $\phi$ in \cref{eq:regress}, and in particular they sum to zero over the tile, which gives $u_L=0$.
They are also standardised by $\sigma_r$, which fixes their norm. 
Then, the Gaussian of \cref{thm:gauss} has a full-rank
covariance and does not encode these constraints.
Conditioning on $u_L$ (Step~6) accounts for the first one, as reflected by the degrees of freedom $\sum_\ell\df_\ell=N-1$, whereas the other five are not modelled, although their effect is small when $N\gg6$.
The conditional and MAP queries (\cref{supp:cond,supp:map}) condition on $\uu_{\bar R}$ only, so they do not use the fact that, given $u_L=0$, the sum of $\uu_R$ is already determined, $\mathbf 1^{\top}\uu_R=-\mathbf 1^{\top}\uu_{\bar R}$.
None of this affects the decision, as $SE$, the score $s$, and its calibration on $\mathcal D_{\mathrm{cal}}$ do not use the model, and the control of the False-Positive Rate rests on exchangeability alone. 
The model serves only to interpret the decision, and its queries are exact for the model, not for the true distribution of the residuals.

\subsection{Bottom-up evaluation of the density}
\label{supp:pc}

\begin{figure*}
    \centering
\definecolor{nfpleaf}{HTML}{F2A33A}
\resizebox{\textwidth}{!}{%
\begin{tikzpicture}[font=\scriptsize, >={Stealth[length=3pt,width=2.6pt]},
    plus colour/.store in=\qtplus, plus colour=nfpdark, plus size/.store in=\qtps, plus size=1mm,
    sum/.style={circle, draw=nfpblue, line width=0.6pt, fill=nfpblue!10, inner sep=0pt, minimum size=3.8mm,
      path picture={\draw[\qtplus, line width=0.6pt]
        ([xshift=-\qtps]path picture bounding box.center) -- ([xshift=\qtps]path picture bounding box.center)
        ([yshift=-\qtps]path picture bounding box.center) -- ([yshift=\qtps]path picture bounding box.center);}},
    ghost/.style={sum, draw=nfpblue!40, line width=0.4pt, fill=nfpblue!4, minimum size=2.8mm,
      plus colour=nfpblue!45, plus size=0.7mm},
    leaf/.style={rectangle, draw=nfpdark, line width=0.45pt, fill=nfpdark!30, inner sep=0pt, minimum size=2.5mm},
    head/.style={font=\scriptsize\bfseries, text=nfpink, anchor=base west, align=left},
    edge/.style={draw=nfpdark, line width=0.45pt},
    gedge/.style={draw=nfpblue!40, line width=0.35pt},
    link/.style={->, draw=#1, line width=0.4pt, dash pattern=on 1.5pt off 1pt},
    val/.style={font=\tiny, text=nfpink, anchor=east, inner sep=1pt},
    num/.style={font=\tiny, text=nfpink, anchor=base, inner sep=1pt},
    dev/.style={font=\tiny, text=nfpleaf!80!black, anchor=base, inner sep=1pt},
    gtag/.style={rectangle, rounded corners=1pt, draw=nfpleaf!80!black, line width=0.4pt, fill=nfpleaf!30,
      font=\tiny, text=nfpink, inner sep=1pt, minimum height=2.6mm},
    gbox/.style={rectangle, rounded corners=1.5pt, draw=nfpleaf!80!black, line width=0.45pt, fill=nfpleaf!15,
      font=\tiny, text=nfpink, inner sep=2.5pt, align=center},
    lev/.style={font=\scriptsize, text=nfpmuted, anchor=west, inner sep=0pt},
    op/.style={font=\tiny, text=nfpmuted, anchor=west, inner sep=1pt}]
  \colorlet{lvA}{nfpblue!14}
  \colorlet{lvB}{nfpblue!38}
  \colorlet{lvC}{nfpblue!75}
  \def\xVarA{5.0}
  \def\xVar{7.1}

  \def\yP{-0.55}\def\yT{-1.35}\def\yC{-2.35}
  \node[head] at (0,0) {(a) One step at a tile $t$};
  \node[head, anchor=base west] at (\xVarA,0) {Variance};
  \node[ghost] (p) at (2.6,\yP) {};
  \node[sum, fill=lvA] (t) at (2.6,\yT) {};
  \draw[edge] (t) -- (p);
  \foreach \i/\x/\v/\d in {1/1.55/2/-2,2/2.25/4/0,3/2.95/3/-1,4/3.65/7/+3} {
    \node[sum, fill=lvB] (c\i) at (\x,\yC) {};
    \draw[edge] (c\i) -- (t);
    \node[num] at (\x,\yC-0.38) {$\v$};
    \node[dev] at (\x,\yC-0.62) {$\d$};
  }
  \node[val] at ([xshift=-0.5pt]p.west) {parent value $z'$};
  \node[val] at ([xshift=-0.5pt]t.west) {mean $u_{t,\ell+1}=4$};
  \node[val] at ([xshift=-0.5pt]c1.west) {children $u_{c,\ell}$};
  \node[font=\tiny, text=nfpleaf!80!black, anchor=base east, inner sep=1pt] at (1.25,\yC-0.62) {deviations from the mean};
  \node[gbox, anchor=north] (gt) at (2.6,\yC-0.9)
    {spread term $g_t$:\ \ $d_t=(-2)^2+0^2+(-1)^2+3^2=14$};
  \draw[link=nfpleaf!80!black] (2.6,\yC-0.68) -- (gt.north);
  \node[lev] (vC) at (\xVarA,\yC) {$\lambda_\ell/4^{\ell}$};
  \node[lev] (vT) at (\xVarA,\yT) {$\lambda_\ell/4^{\ell+1}$};
  \node[lev] (vP) at (\xVarA,\yP) {$\lambda_{\ell+1}/4^{\ell+1}$};
  \draw[->, draw=nfpmuted, line width=0.4pt] ([xshift=2pt]vC.north west) -- ([xshift=2pt]vT.south west)
    node[op, midway, xshift=1pt] {$\div 4$\ \ (mean)};
  \draw[->, draw=nfpmuted, line width=0.4pt] ([xshift=2pt]vT.north west) -- ([xshift=2pt]vP.south west)
    node[op, midway, xshift=1pt] {$+\tau_{\ell+1}$\ \ (integrate out $t$)};

  \draw[nfpgrid, line width=0.4pt] (7.35,0.15) -- (7.35,-3.75);
  \begin{scope}[xshift=7.9cm]
  \def\yR{-0.55}\def\yA{-1.35}\def\yL{-2.35}
  \node[head] at (0,0) {(b) Full pass, leaves to root ($L=2$)};
  \node[head, anchor=base west] at (\xVar,0) {Level};
  \node[sum, fill=white, draw=nfpdark] (r) at (3.0,\yR) {};
  \node[gtag, anchor=west] at ([xshift=1.5pt]r.east) {$g_r$};
  \foreach \j/\x in {1/0.9,2/2.3,3/3.7,4/5.1} {
    \node[sum, fill=lvC, plus colour=white] (a\j) at (\x,\yA) {};
    \node[gtag, anchor=west] at ([xshift=1.5pt]a\j.east) {$g_t$};
    \draw[edge] (a\j) -- (r);
    \foreach \k in {1,...,4} {
      \node[leaf] (l\j\k) at ({\x+(\k-2.5)*0.3},\yL) {};
      \draw[edge] (l\j\k) -- (a\j);
    }
  }
  \node[val] at ([xshift=-0.5pt]r.west) {$u_L$};
  \node[font=\tiny, text=nfpink, anchor=north, inner sep=2pt] at (3.0,\yL-0.13) {inputs $u_{t,0}$};
  \node[font=\tiny, text=nfpink, anchor=west, inner sep=1pt] (nr) at (4.15,\yR+0.02)
    {$\mathcal N\big(u_L;\,\mu,\,\lambda_{L-1}/4^{L}\big)$};
  \draw[link=nfpdark] ([xshift=12pt]r.east) -- (nr.west);
  \node[gbox, anchor=north, draw=nfpdark, fill=white] at (3.0,\yL-0.55)
    {$p(\uu_0)=\Big(\textcolor{nfpleaf!80!black}{\prod_{t}g_t}\Big)\;\mathcal N\big(u_L;\,\mu,\,\lambda_{L-1}/4^{L}\big)$};
  \node[lev] at (\xVar,\yR) {$\ell=2=L$};
  \node[lev] at (\xVar,\yA) {$\ell=1$};
  \node[lev] at (\xVar,\yL) {$\ell=0$};
  \end{scope}
\end{tikzpicture}}%
    \caption{\textbf{Bottom-up evaluation of the density $p(\uu_0)$ on the quadtree.} (a)~One step at a tile $t$ of level $\ell+1$. Its four children carry the values $u_{c,\ell}$ (here $2,4,3,7$). Their mean $u_{t,\ell+1}=4$ is passed up, while their deviations from the mean are set aside in the spread term $g_t$ (\cref{eq:spread}), which does not depend on the hidden value of $t$. Taking the mean divides the variance by $4$, and integrating out the hidden value adds $\tau_{\ell+1}$ (right column). (b)~Repeating the step from the leaves to the root: every tile of level $\ell\ge1$ leaves one spread term, and the root leaves one Gaussian. Their product is $p(\uu_0)$ (\cref{eq:bottomup}).}
\label{fig:bottomup}
\end{figure*}
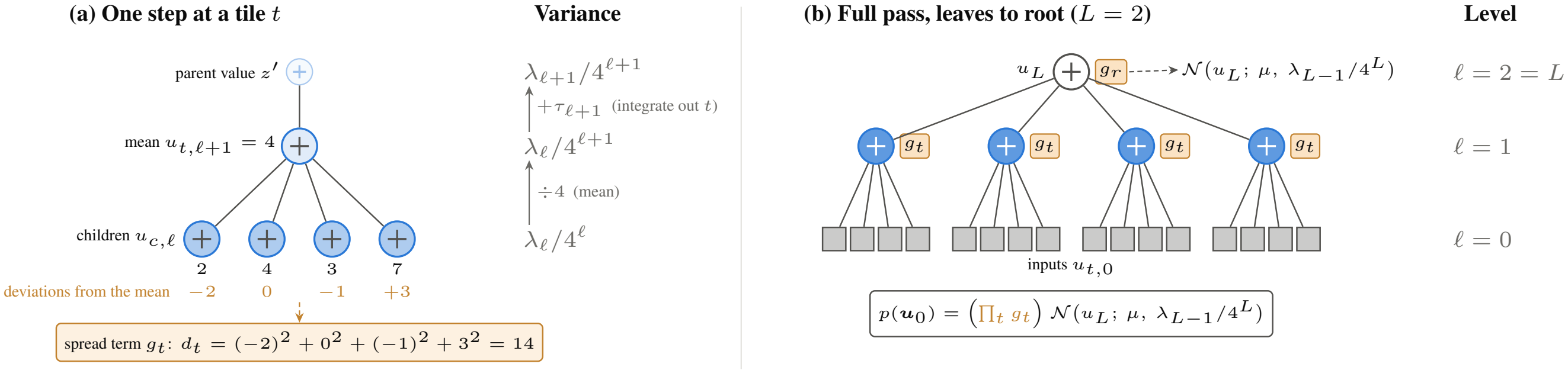

This section shows that the density of \cref{thm:gauss} is computed by one bottom-up pass over the quadtree, in which every parent averages its four children (\cref{fig:quadtree} and \cref{fig:bottomup}). \Cref{thm:gauss} already gives this density in closed form, and \cref{supp:proof} proves it, while here we only regroup its terms tile by tile. The MAP query of \cref{supp:map} uses the same pass, with weights. We first write \cref{eq:tree} one level at a time. Give every tile $t$ of level $\ell$ a value $z_{t,\ell}$: the root has $z_{r,L}=\mu$, and
\begin{align}
  z_{t,\ell}=z_{\mathrm{parent}(t),\ell+1}+\varepsilon_{t,\ell},\qquad \varepsilon_{t,\ell}\sim\mathcal N(0,\tau_\ell),\\ \ell=L-1,\dots,0,
  \label{eq:hidden}
\end{align}
with all the noise terms independent. Here the noise term of level $\ell$ is indexed by the tile of level $\ell$ that carries it, since in \cref{eq:tree} it is shared by all the minimum-size tiles inside that tile. Applying \cref{eq:hidden} from the root down to a minimum-size tile $t$ gives $z_{t,0}=\mu+\sum_{\ell}\varepsilon_{\mathrm{anc}_\ell(t),\ell}=u_{t,0}$, which is \cref{eq:tree}. The values of level $0$ are the observed residuals, and all the others are hidden.

For a tile $t$ of level $\ell+1$ with children $\mathrm{ch}(t)$, we call
\begin{equation}
\begin{aligned}
  g_t&=\tfrac12\Big(\frac{2\pi\lambda_\ell}{4^{\ell}}\Big)^{-3/2}\exp\!\Big(\!-\frac{4^{\ell}}{2\lambda_\ell}\,d_t\Big),\\
  d_t&=\sum_{c\in\mathrm{ch}(t)}\big(u_{c,\ell}-u_{t,\ell+1}\big)^2
\end{aligned}
  \label{eq:spread}
\end{equation}
its \emph{spread term}. It depends on the residuals only through how far the averages of the four children are from their own average.

\textbf{The density as a product over the tiles.} We write 
\begin{equation}
    \mathcal N(x;\,z,\,v)=(2\pi v)^{-1/2}\exp\!\big(-(x-z)^2/2v\big)
\end{equation}
 for the Gaussian density of $x$ with mean $z$ and variance $v$. Given the value $z'$ of its parent, the average $u_{t,\ell}$ of a tile $t$ of level $\ell\le L-1$ is $z'$ plus its own noise term $\varepsilon_{t,\ell}$ plus, for every level $j<\ell$, the average of the $4^{\ell-j}$ independent noise terms of level $j$ inside $t$, whose variance is $\tau_j/4^{\ell-j}$. Hence
\begin{equation}
  u_{t,\ell}\mid z'\sim\mathcal N\Big(z',\,\tau_\ell+\sum_{j<\ell}\frac{4^{j}\tau_j}{4^{\ell}}\Big)=\mathcal N\big(z',\,\lambda_\ell/4^{\ell}\big).
  \label{eq:collapse}
\end{equation}
\Cref{fig:bottomup}a shows the step from level $\ell$ to level $\ell+1$: the mean of the four children divides their variance by $4$, and the noise term of the parent adds $\tau_{\ell+1}$.

Grouping the terms of \cref{eq:treell} by parent gives the density as a product over the tiles. By \cref{eq:spread}, $\log g_t=-\frac32\log\lambda_\ell-\frac{4^{\ell}}{2\lambda_\ell}d_t+\mathrm{const}$ for a tile of level $\ell+1$. Level $\ell+1$ has $4^{L-1-\ell}$ tiles, so the first term adds up to $-\frac12\df_\ell\log\lambda_\ell$. Every tile of level $\ell$ is the child of exactly one tile of level $\ell+1$, so $4^{\ell}\sum_{t\,\in\,\text{level }\ell+1}d_t=\SSq_\ell$ by \cref{eq:ssl}. Hence
\begin{equation}
  \sum_{t\,\in\,\text{level }\ell+1}\!\!\log g_t=-\frac12\Big(\df_\ell\log\lambda_\ell+\frac{\SSq_\ell}{\lambda_\ell}\Big)+\mathrm{const},
\end{equation}
which is the term of level $\ell$ in \cref{eq:treell}. With $u_L\sim\mathcal N(\mu,\lambda_{L-1}/4^{L})$ (\cref{thm:gauss}\,(ii)),
\begin{equation}
  p(\uu_0)=\Big(\prod_{\ell=1}^{L}\ \prod_{t\,\in\,\text{level }\ell}g_t\Big)\;\mathcal N\big(u_L;\,\mu,\,\lambda_{L-1}/4^{L}\big).
  \label{eq:bottomup}
\end{equation}
The constants, which depend neither on $\uu_0$ nor on the variances, cancel exactly.
In particular, the factors $(2\pi)^{-3/2}$ of the $(N-1)/3$ spread terms and the factor $(2\pi)^{-1/2}$ of the root give the $(2\pi)^{-N/2}$ of a Gaussian in $\mathbb R^{N}$, and the factors $\frac12$ and $4^{3\ell/2}$ of the spread terms cancel with the $4^{L/2}$ of the root. Every tile of level $\ell\ge1$ leaves one spread term, and the root leaves one Gaussian (\cref{fig:bottomup}b).

As in \cref{supp:quadtree}, every tile is visited once, so the cost of the pass is linear in $N$. At each tile, the pass only needs the average of the four children and their spread $d_t$ (\cref{eq:spread}), while the variance changes as in \cref{eq:collapse}.

\subsection{Proof of the exact decomposition}
\label{supp:proofmap}
\propmap*

\begin{proof}
The fit $p_\lambda$ uses the variances $\lambda_\ell$ of \cref{thm:gauss}\,(iii), and the fit $p_{iid}$ the single variance $\lambda_{iid}$ of the fit under independence (\cref{supp:proof}). Both are densities conditional on the root mean $u_L$, as in \cref{eq:lrt}. By Step 6 of \cref{supp:proof}, the conditional density is \cref{eq:treell} without the term $\log p(u_L)$, that is, \cref{eq:condmean}. We evaluate it with the variances $\lambda_\ell$ for $p_\lambda$ and with $\lambda_{iid}$ at every level for $p_{iid}$:
\begin{equation}
\begin{aligned}
  \log p_{\lambda}(\uu_0\mid u_L)&=-\frac12\sum_{\ell=0}^{L-1}\Big(\df_\ell\log\lambda_\ell+\frac{\SSq_\ell}{\lambda_\ell}\Big)+\mathrm{const},\\
  \log p_{iid}(\uu_0\mid u_L)&=-\frac12\sum_{\ell=0}^{L-1}\Big(\df_\ell\log\lambda_{iid}+\frac{\SSq_\ell}{\lambda_{iid}}\Big)+\mathrm{const}.
\end{aligned}
\end{equation}
The constant does not depend on the variances, so it is the same in both and cancels in \cref{eq:lrt}. The root term $\log p(u_L)$ would instead not cancel, since its variance is $\lambda_{L-1}/4^{L}$ under $p_\lambda$ and $\lambda_{iid}/4^{L}$ under $p_{iid}$. This is why $\Lambda$ is defined on the conditional densities. Subtracting level by level, and multiplying by the factor $2$ of \cref{eq:lrt},
\begin{equation}
\begin{aligned}
  \Lambda&=\sum_{\ell=0}^{L-1}c_\ell,\\
  c_\ell&=\df_\ell\log\frac{\lambda_{iid}}{\lambda_\ell}+\SSq_\ell\Big(\frac{1}{\lambda_{iid}}-\frac{1}{\lambda_\ell}\Big).
\end{aligned}
  \label{eq:clevel}
\end{equation}

\emph{From levels to tiles.} For a tile $t$ of level $\ell$, let $s_{t,\ell}=4^{\ell}\bigl(u_{t,\ell}-u_{\mathrm{parent}(t),\ell+1}\bigr)^2$ be its term in \cref{eq:ssl}, so that $\SSq_\ell=\sum_{t\,\in\,\text{level }\ell} s_{t,\ell}$, with one term per tile of level $\ell$. We define the contribution of the tile as
\begin{equation}
  c_{t,\ell}=\frac34\log\frac{\lambda_{iid}}{\lambda_\ell}+s_{t,\ell}\Big(\frac{1}{\lambda_{iid}}-\frac{1}{\lambda_\ell}\Big).
  \label{eq:node}
\end{equation}
Level $\ell$ has $4^{L-\ell}$ tiles, so $\sum_{t\,\in\,\text{level }\ell}\frac34=\frac34\cdot4^{L-\ell}=3\cdot4^{L-1-\ell}=\df_\ell$. Summing \cref{eq:node} over the tiles of level $\ell$ therefore gives
\begin{equation}
  \sum_{t\,\in\,\text{level }\ell}c_{t,\ell}=\df_\ell\log\frac{\lambda_{iid}}{\lambda_\ell}+\SSq_\ell\Big(\frac{1}{\lambda_{iid}}-\frac{1}{\lambda_\ell}\Big)=c_\ell,
\end{equation}
and $\Lambda=\sum_\ell\sum_{t\,\in\,\text{level }\ell}c_{t,\ell}$, the first equality of \cref{eq:mapsum}.

\emph{From tiles to the map.} The evidence map $\bm a$ of \cref{eq:mapsum} has one entry for each minimum-size tile $t$, which collects the share of each of its ancestors $\mathrm{anc}_\ell(t)$ (\cref{supp:quadtree}):
\begin{equation}
  a_t=\sum_{\ell=0}^{L-1}\frac{c_{\mathrm{anc}_\ell(t)},\ell}{4^{\ell}}.
  \label{eq:map}
\end{equation}
In $\sum_{t\,\in\,\text{level }0}a_t$, a tile $t'$ of level $\ell$ appears once for each of the $4^{\ell}$ minimum-size tiles that it covers, each time with the share $c_{t',\ell}/4^{\ell}$. Hence
\begin{equation}
  \sum_{t\,\in\,\text{level }0}a_t=\sum_{\ell=0}^{L-1}\sum_{t'\,\in\,\text{level }\ell}4^{\ell}\,\frac{c_{t'},\ell}{4^{\ell}}=\sum_{\ell=0}^{L-1}\sum_{t'\,\in\,\text{level }\ell}c_{t',\ell}=\Lambda,
\end{equation}
which is the second equality.
\end{proof}

\textbf{Contribution of a level.} PAVA partitions the levels into groups $\mathcal B$ of adjacent levels that share one variance, the weighted mean $\lambda_{\mathcal B}=\sum_{\ell\in\mathcal B}\SSq_\ell/\df_{\mathcal B}$, with $\df_{\mathcal B}=\sum_{\ell\in\mathcal B}\df_\ell$ (\cref{supp:pava}). A level that is not pooled is a group of one, with $\lambda_\ell=\SSq_\ell/\df_\ell$. Hence $\sum_{\ell\in\mathcal B}\SSq_\ell/\lambda_\ell=\df_{\mathcal B}$ in every group, while by \cref{eq:lambda_iid} $\sum_\ell\SSq_\ell/\lambda_{iid}=\sum_\ell\df_\ell$. Summing \cref{eq:clevel} over all the levels, the quadratic terms cancel and
\begin{equation}
  \Lambda=\sum_{\ell=0}^{L-1}\df_\ell\log\frac{\lambda_{iid}}{\lambda_\ell}=-\sum_{\ell=0}^{L-1}\df_\ell\,\rho_\ell,
\end{equation}
a weighted sum of the same profile $\rho_\ell$ that $SE$ standardises in \cref{eq:scale}. Summing \cref{eq:clevel} over one group instead, with $\rho_{\mathcal B}=\log(\lambda_{\mathcal B}/\lambda_{iid})$, we have $\sum_{\ell\in\mathcal B}\SSq_\ell/\lambda_{iid}=\df_{\mathcal B}\,e^{\rho_{\mathcal B}}$ and $\log(\lambda_{iid}/\lambda_{\mathcal B})=-\rho_{\mathcal B}$, so
\begin{equation}
  c_{\mathcal B}=\sum_{\ell\in\mathcal B}c_\ell=\df_{\mathcal B}\,\big(e^{\rho_{\mathcal B}}-1-\rho_{\mathcal B}\big).
\end{equation}
As $e^{x}\ge1+x$, with equality only at $x=0$, $c_{\mathcal B}\ge0$ and it is zero only when $\rho_{\mathcal B}=0$: a group of levels contributes to $\Lambda$ exactly when its variance differs from $\lambda_{iid}$. Hence $\Lambda=\sum_{\mathcal B}c_{\mathcal B}\ge0$, with equality only when the profile is flat, $\lambda_\ell=\lambda_{iid}$ at every level. For a level that PAVA does not pool, this reads $c_\ell=\df_\ell(e^{\rho_\ell}-1-\rho_\ell)\ge0$. Inside a pooled group, a single $c_\ell$ can be negative. A single $c_{t,\ell}$ can also be negative; only their sum over all the tiles of all the levels of a group cannot. The only local quantity of $c_{t,\ell}$ is $s_{t,\ell}$, which measures how far a tile is from its parent, while the variances are the same for all the tiles of a level. The $L$ maps $c_{\mathrm{anc}_\ell(t)},\ell/4^{\ell}$, one per level, show the evidence of each scale separately.

\subsection{Conditional query}
\label{supp:cond}
\textbf{Reference model.} $p_{\mathrm{ref}}$ is the model of \cref{thm:gauss} with $\mu=0$ (since $u_L=0$ for every image, \cref{supp:field}) and one set of variances $\lambda^{\mathrm{ref}}_\ell$ for all the photographs of $\mathcal D_{\mathrm{ref}}$. We fit it as in \cref{thm:gauss}\,(iii). For images $n=1,\dots,m$ with sums of squares $\SSq^{(n)}_\ell$ and degrees of freedom $\df^{(n)}_\ell$, the images are independent, so their log-densities \cref{eq:condmean} add up to
\begin{equation}
  -\frac12\sum_{\ell}\Big(\log\lambda_\ell\sum_{n}\df^{(n)}_\ell+\frac{1}{\lambda_\ell}\sum_{n}\SSq^{(n)}_\ell\Big)+\mathrm{const}.
\end{equation}
Each term has the form of one term of \cref{eq:condmean}, so by \cref{eq:mle} it is maximised by the pooled mean square
\begin{equation}
  q^{\mathrm{ref}}_\ell=\frac{\sum_{n}\SSq^{(n)}_\ell}{\sum_{n}\df^{(n)}_\ell}.
  \label{eq:pooled}
\end{equation}
As in \cref{eq:lambda}, we then apply PAVA to these values, with weights $\sum_n\df^{(n)}_\ell$, so that they do not decrease with $\ell$, and obtain $\lambda^{\mathrm{ref}}_0\le\dots\le\lambda^{\mathrm{ref}}_{L-1}$.
The model is fitted once on $\mathcal D_{\mathrm{ref}}$ and is the same for every test image. It takes no part in $SE$, in the score $s$ or in the map $\bm a$.

\textbf{Precision matrix.} By \cref{thm:gauss}\,(i), $p_{\mathrm{ref}}$ is a Gaussian with zero mean and covariance $\Sigma$ (\cref{eq:spectral}, with $\lambda_\ell=\lambda^{\mathrm{ref}}_\ell$). Its precision matrix $Q=\Sigma^{-1}$ is given by \cref{eq:detinv}. Replacing $D_\ell=A_\ell-A_{\ell+1}$ and collecting the coefficient of each $A_\ell$,
\begin{equation}
\begin{aligned}
  Q&=\sum_{\ell=0}^{L-1}\frac{A_\ell-A_{\ell+1}}{\lambda^{\mathrm{ref}}_\ell}+\frac{A_L}{\lambda^{\mathrm{ref}}_{L-1}}\\
  &=\frac{A_0}{\lambda^{\mathrm{ref}}_0}+\sum_{\ell=1}^{L-1}\Big(\frac{1}{\lambda^{\mathrm{ref}}_\ell}-\frac{1}{\lambda^{\mathrm{ref}}_{\ell-1}}\Big)A_\ell ,
\end{aligned}
\end{equation}
where the two terms in $A_L$ cancel. Hence
\begin{equation}
\begin{aligned}
  Q&=\sum_{\ell=0}^{L-1}w_\ell\,A_\ell,\\
  w_0&=\frac{1}{\lambda^{\mathrm{ref}}_0},\qquad w_\ell=\frac{1}{\lambda^{\mathrm{ref}}_\ell}-\frac{1}{\lambda^{\mathrm{ref}}_{\ell-1}}\ \ (\ell\ge1).
\end{aligned}
  \label{eq:precA}
\end{equation}
By \cref{eq:avgmat}, the vector $\bm h=Q\,\uu_0$ and the entries of $Q$ are
\begin{equation}
\begin{aligned}
  h_{t}&=\sum_{\ell=0}^{L-1}w_\ell\,u_{\mathrm{anc}_\ell(t),\ell},\\
  Q_{tt'}&=\sum_{\ell=0}^{L-1}\frac{w_\ell}{4^{\ell}}\,\big[\mathrm{anc}_\ell(t)=\mathrm{anc}_\ell(t')\big],
\end{aligned}
  \label{eq:prec}
\end{equation}
for minimum-size tiles $t$ and $t'$. The vector $\bm h$ is a weighted sum of the averages that the quadtree computes bottom-up, and any entry of $Q$ costs $L$ comparisons. No matrix of size $N$ is built or inverted.

\textbf{The conditional.} Let $R$ be a window of minimum-size tiles, $\bar R$ the rest of the $T{\times}T$\,px tile, $\uu_R$ and $\uu_{\bar R}$ the residuals on them, and split $Q$ into the blocks $Q_{RR}$, $Q_{R\bar R}$, $Q_{\bar RR}$, $Q_{\bar R\bar R}$. The joint density is proportional to $\exp(-\frac12\uu_0^{\top}Q\,\uu_0)$. As a function of $\uu_R$, with $\uu_{\bar R}$ fixed,
\begin{equation}
  \uu_0^{\top}Q\,\uu_0=\uu_R^{\top}Q_{RR}\,\uu_R+2\,\uu_R^{\top}Q_{R\bar R}\,\uu_{\bar R}+\mathrm{const}.
\end{equation}
$Q_{RR}$ is positive definite, because it is a diagonal block of the positive definite matrix $Q$, so it can be inverted. With $\hat\uu_R=-Q_{RR}^{-1}Q_{R\bar R}\,\uu_{\bar R}$, completing the square gives
\begin{equation}
  \uu_0^{\top}Q\,\uu_0=(\uu_R-\hat\uu_R)^{\top}Q_{RR}\,(\uu_R-\hat\uu_R)+\mathrm{const},
\end{equation}
so the conditional is a Gaussian with mean $\hat\uu_R$ and precision $Q_{RR}$. The entries of $\bm h$ on the window are $\bm h_R=Q_{RR}\,\uu_R+Q_{R\bar R}\,\uu_{\bar R}$, hence $Q_{RR}^{-1}\bm h_R=\uu_R-\hat\uu_R$ and
\begin{equation}
\begin{aligned}
  \uu_R\mid\uu_{\bar R}&\sim\mathcal N\big(\hat\uu_R,\;Q_{RR}^{-1}\big),\\
  \hat\uu_R&=\uu_R-Q_{RR}^{-1}\,\bm h_R .
\end{aligned}
  \label{eq:condgauss}
\end{equation}
The log-density of a Gaussian with mean $\hat\uu_R$ and precision $Q_{RR}$ is $-\frac{\lvert R\rvert}{2}\log2\pi+\frac12\log\det Q_{RR}-\frac12(\uu_R-\hat\uu_R)^{\top}Q_{RR}(\uu_R-\hat\uu_R)$. At the observed $\uu_R$, where $\uu_R-\hat\uu_R=Q_{RR}^{-1}\bm h_R$, the last term is $-\frac12\bm h_R^{\top}Q_{RR}^{-1}\bm h_R$, and
\begin{equation}
\begin{aligned}
  \log p_{\mathrm{ref}}(\uu_R\mid\uu_{\bar R})={}&-\frac{\lvert R\rvert}{2}\log 2\pi+\frac12\log\det Q_{RR}\\
  &-\frac12\,\bm h_R^{\top}Q_{RR}^{-1}\,\bm h_R .
\end{aligned}
  \label{eq:condlog}
\end{equation}
$\kappa(R)$ is this value divided by $-\lvert R\rvert$ (\cref{eq:cond}). The only cost beyond the bottom-up pass is one Cholesky factorisation of $Q_{RR}$, of size $\lvert R\rvert$, which gives both $Q_{RR}^{-1}\bm h_R$ and $\log\det Q_{RR}$.

\textbf{Windows.} We use square windows of $8{\times}8$ minimum-size tiles ($64{\times}64$\,px, so $\lvert R\rvert=64$), moved in steps of $4$ minimum-size tiles ($32$\,px). Each minimum-size tile receives the average of $\kappa(R)$ over the windows that cover it, which gives a map with the size of $\uu_0$. The same windows are used for $\eta(R)$.

\subsection{MAP query}
\label{supp:map}

The conditional of \cref{eq:condgauss} is a Gaussian with positive definite precision, so its density has a unique maximum at its mean: the $\hat\uu_R$ of \cref{eq:mapq} is the conditional mean of \cref{eq:condgauss}. Besides solving the linear system of \cref{eq:condgauss}, it can be computed with two passes over the quadtree of the $T{\times}T$\,px tile, in which the minimum-size tiles inside the window are treated as hidden. We use the model $p_{\mathrm{ref}}$ in the form of \cref{eq:hidden}, with $\mu=0$ and noise variances $\tau_0=\lambda^{\mathrm{ref}}_0$ and $\tau_\ell=(\lambda^{\mathrm{ref}}_\ell-\lambda^{\mathrm{ref}}_{\ell-1})/4^{\ell}$, which are non-negative after PAVA. They are zero for the levels that PAVA pools with the level below, while $\tau_0=\lambda^{\mathrm{ref}}_0>0$.

\textbf{Bottom-up pass.} Every tile $t$ below the root sends to its parent a message $(\bar z_t,\pi_t)$, a mean and a precision, such that the probability of the observed values below the tile, as a function of the value $z'$ of the parent, is proportional to $\exp\!\big(-\frac{\pi_t}{2}(\bar z_t-z')^2\big)$. An observed minimum-size tile $t$ has density $\mathcal N(u_{t,0};\,z',\,\tau_0)$ by \cref{eq:hidden}, so it sends $\bar z_t=u_{t,0}$ and $\pi_t=1/\tau_0$. A hidden one gives no information, so it sends $\pi_t=0$.

Let $t$ be a tile of level $\ell\ge1$ with value $z$, and $(\bar z_c,\pi_c)$, $c\in\mathrm{ch}(t)$, the messages of its four children. Given $z$, the four parts of the tree below $t$ are independent, so the probability of the observed values below $t$ is the product of the four messages, proportional to $\exp\!\big(-\frac12\sum_{c}\pi_c(\bar z_c-z)^2\big)$. Let
\begin{equation}
  P_t=\sum_{c\in\mathrm{ch}(t)}\pi_c,\qquad \bar z_t=\frac{1}{P_t}\sum_{c\in\mathrm{ch}(t)}\pi_c\,\bar z_c .
  \label{eq:up}
\end{equation}
Writing $\bar z_c-z=(\bar z_c-\bar z_t)+(\bar z_t-z)$, the mixed term is $2(\bar z_t-z)\sum_c\pi_c(\bar z_c-\bar z_t)=0$, and
\begin{equation}
  \sum_{c\in\mathrm{ch}(t)}\pi_c(\bar z_c-z)^2=\sum_{c\in\mathrm{ch}(t)}\pi_c(\bar z_c-\bar z_t)^2+P_t\,(\bar z_t-z)^2 .
\end{equation}
The first term does not contain $z$, so the product is proportional to $\exp\!\big(-\frac{P_t}{2}(\bar z_t-z)^2\big)$, a Gaussian in $\bar z_t$ with mean $z$ and variance $1/P_t$. The value $z$ equals $z'$ plus noise of variance $\tau_\ell$, independent of the values below $t$, so $\bar z_t$ is $z'$ plus two independent Gaussian noises. The variance of their sum is the sum of the two variances, and integrating $z$ out gives
\begin{equation}
  \int\mathcal N(z;\,z',\,\tau_\ell)\,\mathcal N\big(\bar z_t;\,z,\,1/P_t\big)\,\mathrm dz=\mathcal N\big(\bar z_t;\,z',\,\tau_\ell+1/P_t\big),
  \label{eq:conv}
\end{equation}
with $\mathcal N(x;\,z,\,v)$ as in \cref{supp:pc}. The tile $t$ therefore sends to its parent the mean $\bar z_t$ of \cref{eq:up} and the precision
\begin{equation}
  \pi_t=\Big(\frac{1}{P_t}+\tau_\ell\Big)^{-1}=\frac{P_t}{1+\tau_\ell P_t}.
  \label{eq:upprec}
\end{equation}
If all the values below $t$ are hidden, $P_t=0$ and $t$ sends $\pi_t=0$. With no hidden value, all the precisions of a level are equal to $4^{\ell}/\lambda^{\mathrm{ref}}_\ell$, the inverse of the variance in \cref{eq:collapse}, and this pass computes the averages $u_{t,\ell}$ of \cref{eq:qtmean}. With hidden values, it computes a weighted average of the observed ones. The root sends no message: its value is the constant $\mu=0$.

\textbf{Top-down pass.} Let $t$ be a tile of level $\ell$ with $1\le\ell\le L-1$, with value $z$ and parent value $z'$. Given $z'$, the value $z$ is independent of the observed values outside $t$, so it depends only on $z'$ and on the observed values below $t$. Its density is proportional to
\begin{equation}
\begin{aligned}
  &\mathcal N(z;\,z',\,\tau_\ell)\,\exp\!\Big(\!-\frac{P_t}{2}(\bar z_t-z)^2\Big)\\
  &\quad\propto\exp\!\Big(\!-\frac{(z-z')^2}{2\tau_\ell}-\frac{P_t\,(z-\bar z_t)^2}{2}\Big).
\end{aligned}
\end{equation}
The exponent is a quadratic in $z$ with leading coefficient $-\frac12(1/\tau_\ell+P_t)$, and its derivative vanishes at $z=(z'/\tau_\ell+P_t\bar z_t)/(1/\tau_\ell+P_t)$. Hence $z$ is Gaussian with this mean: the average of $z'$ and $\bar z_t$ weighted by their precisions. The mean is linear in $z'$, so taking the expectation over $z'$ given all the observed values replaces $z'$ by its own mean. Writing $\hat z$ for the mean of a value given all the observed values,
\begin{equation}
  \hat z_{t,\ell}=\frac{\hat z_{\mathrm{parent}(t),\ell+1}/\tau_\ell+P_t\,\bar z_t}{1/\tau_\ell+P_t}.
  \label{eq:down}
\end{equation}
If $\tau_\ell=0$, the value of $t$ equals that of its parent, and \cref{eq:down} is read as its limit $\hat z_{t,\ell}=\hat z_{\mathrm{parent}(t),\ell+1}$. In the bottom-up pass, $\tau_\ell=0$ simply gives $\pi_t=P_t$. The recursion starts from the root, whose value is the constant $\mu=0$, and proceeds for $\ell=L-1,\dots,1$. If $P_t=0$ it gives $\hat z_{t,\ell}=\hat z_{\mathrm{parent}(t),\ell+1}$. A hidden minimum-size tile $t$ equals its parent plus noise of zero mean that is independent of all the observed values, so its mean is the estimate of its parent, $\hat u_{t,0}=\hat z_{\mathrm{parent}(t),1}$. Both passes visit every tile once.

\textbf{Share explained.} $\eta(R)$ (\cref{eq:mapshare}) compares the observed residuals of the window with $\hat\uu_R$, and is defined when $\uu_R\neq\bm 0$. It is at most $1$, and it is $0$ when the rest of the $T{\times}T$\,px tile predicts nothing of the window, $\hat\uu_R=\bm 0$. It is negative when $\hat\uu_R$ is farther from $\uu_R$ than $\bm 0$ is. Camera noise is close to the case $\eta(R)=0$, because its residuals are almost independent and their neighbours carry little information about the window. The residuals of a generated region vary more smoothly, so that part of them can be predicted from the surroundings.

\section{Additional Related Work}
\label{supp:related-work}

This section complements \cref{sec:related}.
We first discuss further detectors of generated images, then the camera and generator traces that \methodname reads, and finally the statistical and probabilistic tools on which the test and the queries are built.

\noindpar{Supervised detectors.}
Beyond the methods discussed in \cref{sec:related}, generator artefacts have been exposed through the gradient maps of a pretrained network~\cite{Tan0WGW23}, through the error between an image and its reconstruction by a diffusion model~\cite{wang2023dire}, and through the contrast between rich and poor texture patches~\cite{zhong2023patchcraft}.
For local edits, forensic networks localise the manipulated regions by fusing RGB and noise-sensitive features~\cite{guillaro2023trufor}.
Like the detectors of \cref{sec:related}, all these methods require generated or manipulated examples for training, and their decision is typically not calibrated to a target FPR.

\noindpar{Training-free detectors.}
Training-free detectors differ in the reference they use.
A first group relies on generative models, through reconstruction errors~\cite{ricker2024aeroblade}, the geometry of the learned manifold~\cite{brokman2025manifold}, or the speed at which the outputs of a diffusion model converge to the inverted image~\cite{LiangYLJDLXXH25}.
These detectors are most effective on images from the family of the reference generator, and they require running a large generative model at test time.
A second group relies on image encoders~\cite{he2024rigid,choi2025warpad}, where the sensitivity of the representation to structured frequency perturbations has recently been used to reduce the cost of the test~\cite{DBLP:journals/corr/abs-2603-21619}.
A third group uses photographs as reference~\cite{cozzolino2024zed,nguyen2025fsd,zisman2026realstats,sato2026frequency}.
\methodname belongs to this last group, since camera photographs are its only reference.
However, it reads statistics of the noise residual that are computed in closed form, instead of a learned coder or a pretrained encoder, and it turns them into a calibrated test.
This matters because training-free detectors can be fragile with respect to score direction, pre-processing, and compression~\cite{zhou2026fragile}.

\noindpar{Camera traces .}
\methodname builds on forensic work that models the traces left by the camera pipeline.
Single-image noise estimation provides the local measurements we use~\cite{immerkaer1996fast,liu2008noise,foi2008practical,liu2013single}.
Inconsistencies of the local noise level reveal spliced regions~\cite{mahdian2009noise,PanZL12,lyu2014noise}, co-occurrence statistics of noise residuals support blind splicing localisation~\cite{cozzolino2015splicebuster}, and the photo-response non-uniformity of the sensor identifies the camera and verifies integrity~\cite{LukasFG06,ChenFGL08}.
These methods compare regions within an image, or an image with a specific camera.
$SE$, instead, compares how the noise residual of the whole image is organised across scales with that of a set of camera photographs.
As for the colour filter array, demosaicing introduces periodic correlations between neighbouring pixels, whose presence or absence reveals forgeries~\cite{popescu2005cfa,gallagher2008demosaicing}.
These traces have been analysed across colour channels~\cite{ho2010interchannel}, used to estimate the configuration of the array~\cite{Kirchner10}, and localised at the level of single $2\times2$ cells~\cite{ferrara2012image}, while resampling leaves related periodic traces~\cite{popescu2005resampling,kirchner2008resampling}.
$PE$ follows this line, as it decomposes the residual of the $2\times2$ cell into row, column and diagonal patterns~\cite{mallat1989theory} and measures their coherence across the three colour channels, in order to separate demosaicing from generator upsampling.

\noindpar{Generator traces.}
Transposed convolutions and upsampling layers produce diagonal artefacts~\cite{odena2016deconvolution} and spectral discrepancies~\cite{durall2020watch}.
The latter are not necessarily intrinsic to generation, since they depend on the last upsampling layers and can be reduced by architectural choices~\cite{ChandrasegaranT21}.
Diffusion models also leave traces in the spectrum and in the autocorrelation of their noise residuals~\cite{corvi2023intriguing,corvi2023detection}, and upsampling correlates neighbouring pixels in ways that generalise across generators~\cite{tan2024npr}.
Local statistics of the residuals have been proposed for detection as well~\cite{wong2023local,yan2026noiseresidual}.
Most of these works feed the traces to a trained classifier, whereas \methodname measures them with fixed statistics and attributes them to spatial scales through the quadtree.

\noindpar{Multiscale and tractable probabilistic models.}
The Gaussian model of \cref{eq:tree} is a balanced nested random-effects model, in which each level of the hierarchy adds an independent variance component~\cite{searle1992variance,gelman2005analysis}.
In such models, the likelihood depends on the data only through the sums of squares of each level, and the maximum-likelihood estimates under non-negative components are obtained by pooling the adjacent mean squares that violate their order~\cite{thomson1962variance}.
This pooling is an instance of isotonic regression, which is solved by PAVA~\cite{ayer1955empirical,barlow1972statistical,robertson1988order,deleeuw2009isotone}.
\Cref{thm:gauss} specialises these classical results to the quadtree of the residual field $\uu_0$, while our contribution is to use this structure both to detect generated images and to explain the decision.
Moreover, multiscale models defined on trees allow exact inference with one bottom-up and one top-down pass~\cite{BassevilleBCGNW92,BoumanS94}, on a hierarchical structure that is classical in image processing~\cite{samet1984quadtree}.
Our conditional and MAP queries follow the same two-pass scheme.
Finally, probabilistic circuits, such as sum-product networks, guarantee that classes of queries (marginals, conditionals, MAP) are computed exactly in time linear in the size of the model~\cite{poon2011spn,choi2020probabilistic,peharz2020einsum,gala2024pic}.
The Gaussian model of the quadtree shares this property for its queries, with a structure fixed by the grid of blocks and parameters computed in closed form from each image instead of being learned.

\noindpar{Statistical tests and calibration.}
Conformal prediction turns any score into a valid $p$-value under exchangeability with a calibration set~\cite{vovk2005algorithmic,angelopoulos2023gentle}, and conformal $p$-values have been studied for outlier detection with finite-sample control of the FPR~\cite{bates2023testing}.
Combining $p$-values computed on the same data requires care, since classical rules such as those of Fisher and Stouffer assume independence~\cite{pestana2011pvalues,vovk2020combining}.
For this reason, we rank the combined statistic $s$ against a separate set $\mathcal D_{\mathrm{cal}}$ (\cref{sec:calibration}).
E-values~\cite{vovk2021evalues} and universal inference~\cite{wasserman2020universal} provide alternative routes to valid tests, which we leave to future work.
Likelihood-based out-of-distribution detection, in turn, is known to fail when the raw likelihood of a model is used directly, because it is dominated by the complexity of the input~\cite{nalisnick2019deep,serra2020input}.
Therefore, our decomposition compares the model $p_\lambda$ fitted to the image with the model $p_{iid}$ through the log-likelihood ratio $\Lambda$ (\cref{eq:lrt}), rather than relying on the likelihood alone.

\noindpar{Evaluating explanations.}
Saliency methods for deep detectors are usually evaluated by how quickly the score changes when the most relevant regions are removed or inserted~\cite{samek2017evaluating,petsiuk2018rise}, which probes the network through perturbations of the input.
The queries of \methodname are instead exact functions of a probabilistic model, and the evidence map $\bf a$ sums exactly to the log-likelihood ratio $\Lambda$ that it explains (\cref{prop:map}).
On local-edit benchmarks with ground-truth masks, the maps can also be evaluated as localisation outputs, as done for forensic localisation methods~\cite{cozzolino2015splicebuster,ferrara2012image,guillaro2023trufor}.

\section{Implementation and Evaluation Details}
\label{supp:implementation}

This section provides the details needed to reproduce \methodname and its evaluation.
We first describe how the camera photographs of $\mathcal D$ are split into $\mathcal D_{\mathrm{ref}}$, $\mathcal D_{\mathrm{cal}}$ and $\mathcal D_{\mathrm{eval}}$ (\cref{supp:splits}), and how \methodname reads images of different sizes through its tiles (\cref{supp:tiles}).
We then detail the PAVA algorithm that gives the variances $\lambda_\ell$ (\cref{supp:pava}).
Next, we report how the baselines are configured and calibrated (\cref{supp:baselines}), together with the protocol shared by all the methods (\cref{supp:protocol}).
Finally, we summarise the whole procedure as pseudocode (\cref{supp:algorithm}).
The code is included in the supplementary material and will be made publicly available.

\subsection{Splits of the reference, calibration and evaluation dataset}
\label{supp:splits}

The camera photographs of RAISE~\cite{dangnguyen2015raise}, HDR+~\cite{hasinoff2016hdrplus} and MIT-Adobe FiveK~\cite{bychkovsky2011fivek}, which form $\mathcal D$, are split into five disjoint sets of equal expected size.
There are three sets forming the reference set $\mathcal D_{\mathrm{ref}}$, one the calibration set $\mathcal D_{\mathrm{cal}}$ and one the evaluation set $\mathcal D_{\mathrm{eval}}$, about $60\%$, $20\%$ and $20\%$ of each source ($1694$, $540$ and $555$ photographs). 
The split depends only on the name of each photograph, not on its content, on the order of the files or on any score.
Therefore, it is fixed before any experiment and is reproducible, since hashing the same file names always gives the same three sets. 
All downscaled and compressed versions of a photograph inherit its set, so no version of a calibration or evaluation photograph is ever part of the reference set, and every set keeps the three sources in about the same proportions.

The \emph{reference set} $\mathcal D_{\mathrm{ref}}$ gives the photographic statistics underlying $s$.
Its photographs, give the mean $\mu_\ell^{\mathrm{ref}}$ and the standard deviation $\sigma_\ell^{\mathrm{ref}}$ of each log ratio $\rho_\ell$, and the reference values of $SE$ and $PE$ behind $p_{SE}$ and $p_{PE}$ (\cref{sec:scale,sec:calibration}).

The \emph{calibration set} $\mathcal D_{\mathrm{cal}}$ gives the $p$-value $p_s$, as it only needs enough photographs for the rank of~\cref{eq:conformal} to be fine and stable at $\alpha=0.05$. 
With $m=\lvert\mathcal D_{\mathrm{cal}}\rvert=540$, $p_s$ moves in steps of $1/541$, an image is reported as generated when its $s$ is above the $27$th highest calibration value, and the smallest attainable $p_s$ is $0.0018$. 
Fewer photographs already keep the average False-Positive Rate (FPR) at the same level, but its spread increases; with $100$ photographs, we get $6.7\%$ on average with $1.8$--$11.9\%$ between the $5$th and $95$th percentiles of $200$ random draws.

With $555$ photographs in $\mathcal D_{\mathrm{eval}}$, the standard error of an FPR of $5\%$ is about $0.9$ points, so the measured $6.7\%$ ($37$ of $555$, \cref{tab:tprfpr}) is within two standard errors of the level $\alpha=0.05$. 
An FPR above $\alpha$ on one split does not contradict the guarantee of~\cref{sec:calibration}, which controls the FPR on average over the draw of $\mathcal D_{\mathrm{cal}}$~\cite{bates2023testing}.
We verify this over $2000$ random re-splits of the photographs of $\mathcal D_{\mathrm{cal}}$ and $\mathcal D_{\mathrm{eval}}$, with $\mathcal D_{\mathrm{ref}}$ fixed.
The FPR is $5.0\%$ on average, and it lies between $2.5\%$ and $7.9\%$ in $95\%$ of the re-splits. 
Our split is fixed by the hash of the file names before any experiment, so it is not chosen in favour of \methodname.

\subsection{Tiles for Images of Different Sizes}
\label{supp:tiles}

For simplicity, \methodname is described on a single tile of $T\times T$ pixels.
However, when an image is larger than one tile, \methodname reads several tiles so that they cover the image better.
Here, we explain how $T$ is chosen, how many tiles are read from an image that is larger than one tile, and how their measurements are combined into one $SE$ and one $PE$ per image.
In all cases, images are decoded at their stored resolution and are never resized.

\noindpar{Tile size.}
We set $T=512$ whenever the shorter side of the image is at least $512$\,px, since the blocks measure $8\times8$ pixels, this gives a quadtree with $L=6$ levels, whose regions measure from $8$ to $256$\,px.
For smaller images, $T$ is instead the largest of $256$ and $128$ that fits the shorter side, which gives $L=5$ and $L=4$ levels, respectively, whrn an image whose shorter side is below $128$\,px is below $128$\,px is not scored.

\noindpar{Number of tiles.}
An image of width $W$ and height $H$ can be covered from edge to edge by $\lceil W/T\rceil\times\lceil H/T\rceil$ tiles.
The first and the last tile of each row and column touch the image border, while the others are spaced evenly between them, so that neighbouring tiles overlap when a side is not a multiple of $T$.
If this cover has at most eight tiles, we read all of them.
Otherwise, we read a grid of $N_x\times N_y\le 8$ tiles, with $N_x/N_y$ close to $W/H$, which are again spaced evenly from border to border.
In this way, the tiles sample the whole image and not only its centre.
In both cases, the origin of each tile lies on a multiple of $8$\,px, therefore the blocks coincide with the JPEG grid, and every tile keeps the pixel phase of the image, as $PE$ requires (\cref{supp:phase}).
\cref{tab:tiles} reports the number of tiles for some common image sizes.

\begin{table}[t]
  \centering
  \caption{\textbf{Tiles read from images of different sizes.}
  $T$ is the side of the tile and $L$ is the number of levels of the quadtree.
  Cover is the number of tiles needed to cover the image from edge to edge, while Read is the grid of $N_x\times N_y$ tiles that \methodname reads.}
  \label{tab:tiles}
  \small
  \begin{tabular}{lcccc}
    \toprule
    Image ($W\times H$) & $T$ & $L$ & Cover & Read \\
    \midrule
    $200\times150$   & $128$ & $4$ & $4$  & $2\times2$ \\
    $640\times480$   & $256$ & $5$ & $6$  & $3\times2$ \\
    $512\times512$   & $512$ & $6$ & $1$  & $1\times1$ \\
    $1024\times768$  & $512$ & $6$ & $4$  & $2\times2$ \\
    $1024\times1024$ & $512$ & $6$ & $4$  & $2\times2$ \\
    $1536\times1024$ & $512$ & $6$ & $6$  & $3\times2$ \\
    $1920\times1080$ & $512$ & $6$ & $12$ & $4\times2$ \\
    $2048\times2048$ & $512$ & $6$ & $16$ & $4\times2$ \\
    $4032\times3024$ & $512$ & $6$ & $48$ & $4\times2$ \\
    $4288\times2848$ & $512$ & $6$ & $54$ & $4\times2$ \\
    \bottomrule
  \end{tabular}
\end{table}

\noindpar{One $SE$ and one $PE$ per image.}
Each tile is processed independently up to the log ratios.
The log ratio $\rho_\ell$ of the image is then the mean of the log ratios of its tiles, and $SE$ is computed once from these means (\cref{eq:scale}).
Meanwhile, for $PE$, the squared residuals $r_c^2$ of each colour channel and each phase of the $2\times2$ cell are averaged over all the tiles of the image, and $PE$ is computed once from these averages (\cref{eq:phase}).
The image therefore receives a single $SE$, a single $PE$ and a single test statistic $s$, whatever its number of tiles.

\noindpar{Reference statistics per tile size.}
The number of levels $L$ depends on $T$, so the values of $SE$ obtained with different tile sizes are not comparable.
For this reason, everything that is estimated on $\mathcal D_{\mathrm{ref}}$ is computed separately for $T=512$, $256$ and $128$, on the same photographs read through tiles of that size.
This includes the statistics $\mu_\ell^{\mathrm{ref}}$ and $\sigma_\ell^{\mathrm{ref}}$, as well as the values of $SE$ and $PE$ against which a test image is ranked to obtain $p_{SE}$ and $p_{PE}$ (\cref{sec:calibration}).
A test image is therefore always compared with reference photographs read through tiles of its own size.
The final ranking against $\mathcal D_{\mathrm{cal}}$ uses instead a single set of values of $s$ for all tile sizes.

\subsection{PAVA algorithm}
\label{supp:pava}

\Cref{alg:pava} details how the variances $\lambda_\ell$ of~\cref{eq:lambda} are obtained from the mean squares $q_\ell$ and their degrees of freedom $\df_\ell$, where the order $\lambda_0\le\cdots\le\lambda_{L-1}$ is required by the Gaussian model of~\cref{eq:tree}.
Since $\lambda_\ell=\sum_{j=0}^{\ell}4^{j}\tau_j$ (\cref{thm:gauss}), we have $\lambda_\ell-\lambda_{\ell-1}=4^{\ell}\tau_\ell$, so the variances $\tau_\ell$ are non-negative only if the $\lambda_\ell$ are ordered in this way.
The mean squares $q_\ell$ do not always satisfy this order, and PAVA enforces it.
A pool $k$ stores its value $\bar q_k$, its weight $\bar\df_k$, and the number $n_k$ of levels it covers.
At the start, every level is its own pool, and whenever a pool has a larger value than the next one, the two are merged, and the new value is their mean weighted by the degrees of freedom.
Then, the algorithm steps back by one set of $\bar q_k$, since the merged value may now violate the order with the previous pool.
At the end, each level $\ell$ of the quadtree takes the value of the pool that covers it.

\begin{algorithm}[ht]
\caption{PAVA for the variances $\lambda_\ell$ (\cref{eq:lambda})}
\label{alg:pava}
\begin{algorithmic}[1]
\Require mean squares $q_0,\ldots,q_{L-1}$; degrees of freedom $\df_0,\ldots,\df_{L-1}$
\Ensure $\lambda_0\le\cdots\le\lambda_{L-1}$
\State $K \gets L$ \Comment{number of pools}
\For{$k = 0,\ldots,L-1$}
  \State $(\bar q_k,\ \bar\df_k,\ n_k) \gets (q_k,\ \df_k,\ 1)$ \Comment{one pool per level}
\EndFor
\State $k \gets 0$
\While{$k < K-1$}
  \If{$\bar q_k > \bar q_{k+1}$} \Comment{order violated}
    \State $\bar q_k \gets \dfrac{\bar\df_k\,\bar q_k+\bar\df_{k+1}\,\bar q_{k+1}}{\bar\df_k+\bar\df_{k+1}}$
    \State $\bar\df_k \gets \bar\df_k+\bar\df_{k+1}$
    \State $n_k \gets n_k+n_{k+1}$
    \State remove pool $k+1$ and shift the following pools down by one
    \State $K \gets K-1$
    \State $k \gets \max(k-1,\,0)$ \Comment{recheck the previous pool}
  \Else
    \State $k \gets k+1$
  \EndIf
\EndWhile
\State $\ell \gets 0$
\For{$k = 0,\ldots,K-1$} \Comment{expand the pools back to the levels}
  \For{$j = 1,\ldots,n_k$}
    \State $\lambda_\ell \gets \bar q_k$
    \State $\ell \gets \ell+1$
  \EndFor
\EndFor
\State \Return $(\lambda_0,\ldots,\lambda_{L-1})$
\end{algorithmic}

\end{algorithm}

\subsection{Implementation of the Baselines}
\label{supp:baselines}

We compare \methodname with five training-free and three supervised detectors.
For every baseline except WaRPAD, we use the code and the weights released by the authors, without retraining or fine-tuning, and we keep the pre-processing of their test scripts.
\cref{tab:baselines} summarises the configuration of each method.

\begin{table}[t]
  \centering
  \caption{\textbf{Configuration of the baselines.}
  All methods use the released weights and the default hyperparameters of the authors.
  WaRPAD is our reimplementation.}
  \label{tab:baselines}
  \scriptsize
  \setlength{\tabcolsep}{3pt}
  \begin{tabular}{@{}lp{0.68\linewidth}@{}}
    \toprule
    Method & Configuration \\
    \midrule
    \multicolumn{2}{@{}l}{\emph{Training-free}} \\
    AEROBLADE~\cite{ricker2024aeroblade} & Autoencoders of Stable Diffusion 1, Stable Diffusion 2, and Kandinsky 2.1. LPIPS distance (VGG, second layer). Minimum distance over the three autoencoders. \\
    RIGID~\cite{he2024rigid} & DINOv2 ViT-L/14. Input resized to $224$\,px. Gaussian noise of level $0.05$. Cosine similarity between the two embeddings. \\
    WaRPAD~\cite{choi2025warpad} & DINOv2 ViT-L/14. Input resized to $896$\,px and split into $16$ patches of $224$\,px. Haar wavelet perturbation with two levels and strength $0.1$. Mean over patches. \\
    FSD~\cite{nguyen2025fsd} & Released residual extractor and Gaussian mixture model. \\
    RealStats~\cite{zisman2026realstats} & Released pair of statistics (DINOv2 and CLIP, noise level $0.05$), combined with Stouffer's rule. Reference $p$-values from the photographs of $\mathcal D_{\mathrm{ref}}$. \\
    \midrule
    \multicolumn{2}{@{}l}{\emph{Supervised}} \\
    SPAI~\cite{karageorgiou2025spai} & Released checkpoint. Input at its original resolution, without resizing. \\
    B-Free~\cite{guillaro2025bfree} & Released checkpoint (DINOv2 ViT-B with registers). Five crops of $504$\,px. \\
    Community Forensics~\cite{park2025commfor} & Released ViT checkpoint and pre-processor. Input resized to $384$\,px. \\
    \bottomrule
  \end{tabular}
\end{table}

\noindpar{WaRPAD.}
At the time of the experiments, we implemented WaRPAD from the description in its paper.
We later compared our implementation with the code released by the authors, and we found that it follows the same steps with the same hyperparameters.

\noindpar{RealStats.}
RealStats needs a set of real images to turn its statistics into $p$-values.
We use the statistics and the aggregation released by the authors, while we compute the reference $p$-values on the photographs of $\mathcal D_{\mathrm{ref}}$, so that RealStats and \methodname have access to the same real images.

\noindpar{FSD.}
Since FSD takes about $3.5$\,s per image (\cref{tab:speed}), we evaluate it on the first $100$ images of each subset, whereas the other methods are evaluated on all the images (\cref{supp:protocol}).

\noindpar{Verification of the baselines.}
We ran each baseline in the setting of its authors, with the same code and the same score direction that we use in the paper.
AEROBLADE reproduces its published AUC on all seven generators within $2$ points, RIGID gives $87.8$ against a published $87.7$, and our implementation of WaRPAD reproduces the published AUC ($83.4$) on all nine generators of Synthbuster~\cite{bammey2024synthbuster}.
Moreover, FSD gives $99.8$ against a published $96.7$, and RealStats is above chance on all seven of its test sets.
On every benchmark, the score direction is the one of the authors, and it is never chosen per benchmark, since this would require labels.

The values in \cref{tab:main} differ from the published ones because, to compare all the detectors on an equal footing, we evaluate them with the same protocol (\cref{supp:protocol}), and in particular with the same real images.
In this protocol, the real images of several benchmarks are camera originals, whereas on the benchmarks whose real images are compressed or collected online (OpenFake-core, WildRF, OpenFake Reddit, SocialRF), \methodname remains the
best or second-best training-free detector.
For example, on Synthbuster, FSD goes from $99.8$ with COCO photographs as real images to $63.9$ with the camera originals of RAISE~\cite{dangnguyen2015raise}, and RIGID is at $55.4$ on the same originals, close to the value reported by an independent work ($58.7$~\cite{choi2025warpad}).
The low values in \cref{tab:main} on the benchmarks whose real images are camera originals are therefore consistent with the change of real images, and not with a mismatch of our pipeline.

\noindpar{Decision threshold.}
AUC and AP are computed directly on the scores of each method.
For the TPR and the FPR at $\alpha=0.05$ (\cref{tab:tprfpr}), however, no baseline provides a threshold that is valid for photographs it has not seen.
We therefore apply to every baseline the decision rule of \methodname (\cref{sec:calibration}).
Specifically, the score of a test image is ranked against the scores that the same baseline assigns to the photographs in $\mathcal D_{\mathrm{cal}}$ (\cref{eq:conformal}), and the image is reported as generated when the resulting $p$-value is at most $\alpha$.
In this way, all methods are compared at the same level $\alpha$ and with the same calibration photographs.

\subsection{Evaluation protocol}
\label{supp:protocol}

Every comparison uses the same images for every method.
All methods see the images at their original size.
\methodname reads up to eight tiles of $T\times T$ pixels spread over the image (\cref{supp:tiles}).
Each baseline sees the image pre-processed as in its paper.

On twelve of the thirteen benchmarks, $T=512$.
On GenImage, many images are smaller, so $T$ is adaptive.
For each image, $T$ is the largest of $512$, $256$ and $128$\,px that fits its shorter side.
Each benchmark is divided into subsets.
A subset is one generator, one camera source, one platform, or one processed version.
A subset is evaluated only if it has at least $50$ images.
On the twelve benchmarks with $T=512$, we also require that at least $80\%$ of its images have a shorter side of at least $512$\,px.
On each subset, a method is scored on the images that all the methods of the table could read.
Two exceptions apply.
First, FSD takes about $3.5$\,s per image (\cref{tab:speed}), so we run it on the first $100$ images of each subset.
This restriction applies to FSD only and does not restrict the other methods.
Second, SPAI cannot read the $128$\,px BigGAN images of GenImage, so it is left out of that subset.

Generated images are compared with the real images of the same benchmark. 
Meanwhile, five benchmarks have no real images; therefore, for Core, DMimage, and TGIF2-FLUX, we use the photographs of $\mathcal D_{\mathrm{eval}}$.
For AEROBLADE and Playground v2.5, we use the full-resolution RAISE photographs~\cite{dangnguyen2015raise} of the Community Forensics release~\cite{park2025commfor}.
AUC and AP are computed from the same pairs of real and generated images.

\subsection{Pseudocode of \methodname}
\label{supp:algorithm}

This section gives details of the pseudocode of \methodname.
\cref{supp:tiles} explains how $T$ is chosen and how the measurements of several tiles are combined when the image is larger than one tile.
The algorithm has two parts, where the first (\cref{alg:esper}) is applied to one test tile and returns its $p$-value and the decision at level $\alpha$, and the second (\cref{alg:reference}) is run once, before any test image is seen, and returns the reference statistics that \cref{alg:esper} needs.

\noindpar{One tile.}
\cref{alg:esper} is divided in three main steps
The first step computes the log ratios $\rho_\ell$ from the residual field of the tile and its quadtree (\cref{sec:scale}), while the second step computes $PE$ from the pixels of the tile (\cref{sec:phase}).
These two steps use only the tile itself.
The third step (lines 12--18) compares the tile with camera photographs (\cref{sec:calibration}).
It standardises $\rho_\ell$ with the statistics of $\mathcal D_{\mathrm{ref}}$, computes $SE$, ranks $SE$ and $PE$ against their values on $\mathcal D_{\mathrm{ref}}$, combines the two ranks into the statistic $s$, and ranks $s$ against $\mathcal D_{\mathrm{cal}}$.
Every operation is in closed form, and no parameter is learned by gradient descent.

\noindpar{Reference statistics.}
\cref{alg:reference} applies the first two steps of \cref{alg:esper} to camera photographs only, and returns the reference statistics that the third step needs.
We denote them by $\Theta$, which collects the mean $\mu^{\mathrm{ref}}_\ell$ and the standard deviation $\sigma^{\mathrm{ref}}_\ell$ of the log ratios, together with the values of $SE$, $PE$ and $s$ of the photographs of $\mathcal D_{\mathrm{ref}}$.
In particular, the values of $s$ are ranked against the same photographs that give $\mu^{\mathrm{ref}}_\ell$ and $\sigma^{\mathrm{ref}}_\ell$.
The photographs of $\mathcal D_{\mathrm{cal}}$, instead, are not used for $\Theta$.
They are scored with \cref{alg:esper}, and their values are used only for the final rank.
In \cref{tab:tprfpr}, these photographs first receive the resolution, format, and compression quality of the real images of each benchmark, which gives one set of calibration values per benchmark.
Finally, $\Theta$ is computed separately for each tile size $T$ (\cref{supp:tiles}), and no generated image is used in \cref{alg:reference}.

\begin{algorithm}[t]
\caption{\methodname on one tile}
\label{alg:esper}
\footnotesize
\begin{algorithmic}[1]
\Require tile $\bm x_{\mathrm{test}}$ of $T{\times}T$ pixels, level $\alpha$, reference statistics $\Theta$ and calibration values $s_1,\dots,s_m$ (\cref{alg:reference})
\Ensure $p$-value $p_s$ and decision
\Statex \textit{Step 1. Log ratios (\cref{sec:scale})}
\State $\uu_0\gets$ residual field of the tile \Comment{\cref{supp:field}}
\State $\uu_\ell\gets$ mean of the four children, for $\ell=1,\dots,L$ \Comment{\cref{fig:quadtree}}
\State $\lam_\ell,\ \lam_{iid}\gets$ variances of the levels \Comment{\cref{eq:lambda,eq:lambda_iid}}
\State $\rho_\ell\gets\log\big(\lam_\ell/\lam_{iid}\big)$, for $\ell=0,\dots,L-1$
\Statex \textit{Step 2. Phase Evidence (\cref{sec:phase})}
\State $P^{\mathrm{row}}_c,P^{\mathrm{col}}_c,P^{\mathrm{diag}}_c\gets$ pattern strengths of channel $c$ \Comment{\cref{eq:patterns}}
\State $PE\gets$ coherence of the three patterns \Comment{\cref{eq:phase}}
\Statex \textit{Step 3. Comparison with camera photographs (\cref{sec:calibration})}
\State $\tilde\rho_\ell\gets\big(\rho_\ell-\mu^{\mathrm{ref}}_\ell\big)/\sigma^{\mathrm{ref}}_\ell$
\State $SE\gets\max(0,-\tilde\rho_0)^2+\sum_{\ell=1}^{L-1}\max(0,\tilde\rho_\ell)^2$ \Comment{\cref{eq:scale}}
\State $p_{SE},\ p_{PE}\gets$ ranks of $SE$ and $PE$ in $\mathcal D_{\mathrm{ref}}$ \Comment{\cref{eq:conformal}}
\State $s\gets$ Stouffer combination of $p_{SE}$ and $p_{PE}$ \Comment{\cref{eq:stouffer}}
\State $p_s\gets$ rank of $s$ among $s_1,\dots,s_m$ \Comment{\cref{eq:conformal}}
\State \Return $p_s$, and ``generated'' if $p_s\le\alpha$
\end{algorithmic}
\end{algorithm}

\begin{algorithm}[t]
\caption{Reference statistics and calibration values}
\label{alg:reference}
\footnotesize
\begin{algorithmic}[1]
\Require camera photographs $\mathcal D_{\mathrm{ref}}$ and $\mathcal D_{\mathrm{cal}}$
\Ensure reference statistics $\Theta$ and calibration values $s_1,\dots,s_m$
\For{each photograph of $\mathcal D_{\mathrm{ref}}$}
  \State compute $\rho_\ell$ and $PE$ \Comment{lines 1--6 of \cref{alg:esper}}
\EndFor
\State $\mu^{\mathrm{ref}}_\ell,\ \sigma^{\mathrm{ref}}_\ell\gets$ mean and standard deviation of $\rho_\ell$
\State $\Theta\gets\mu^{\mathrm{ref}}_\ell$, $\sigma^{\mathrm{ref}}_\ell$, and the values of $SE$ and $PE$ of these photographs
\For{each photograph $\bm x_i$ of $\mathcal D_{\mathrm{cal}}$}
  \State $s_i\gets$ test statistic $s$ of $\bm x_i$ \Comment{lines 1--10 of \cref{alg:esper}}
\EndFor
\State \Return $\Theta$ and $s_1,\dots,s_m$
\end{algorithmic}
\end{algorithm}

\section{Additional Experimental Results}
\label{supp:results}

This section complements the experiments of \cref{sec:experiments}.
We first report the detection results of \cref{tab:tprfpr,tab:main} on every subset of each benchmark (\cref{supp:detection}).
We then detail the cost of one decision, which is summarised in \cref{tab:speed} (\cref{supp:cost}).
Next, we measure how much the results of \methodname depend on the split of $\mathcal D$ into $\mathcal D_{\mathrm{ref}}$ and $\mathcal D_{\mathrm{cal}}$, and on how the photographs of $\mathcal D_{\mathrm{cal}}$ are matched to each benchmark (\cref{supp:seeds}).
Finally, we evaluate \methodname and the baselines under benign processing and under attacks (\cref{supp:robust}).

\subsection{Detailed detection results over all the benchmarks}
\label{supp:detection}

This section reports, for every benchmark of \cref{tab:tprfpr,tab:main}, the results on each of its subsets.
Every table has three panels.
The first reports the TPR at $\alpha=0.05$, as in \cref{tab:tprfpr}.
The other two report the AUC and the AP, as in \cref{tab:main}.
The mean column of each table is the cell of that benchmark in the main tables.
All the generated subsets of a benchmark are compared with the same real images.
The FPR is therefore one value per method and benchmark, and each table reports it once.
The protocol is described in \cref{supp:protocol}.

\noindpar{Lab.}
On the AEROBLADE benchmark (\cref{tab:det_aero}), \methodname has an AUC between $99.7$ and $99.9$ on the seven generators and $99.9$ on Playground v2.5.
AEROBLADE reaches $96.7$ on its own benchmark and $67.2$ on Playground v2.5, whose autoencoder is not among those it reconstructs with.
At $\alpha=0.05$, \methodname has a TPR of $79.1\%$ and $83.4\%$ on the two benchmarks, with an FPR of $0.2\%$.
On Core (\cref{tab:det_core}), \methodname has the best mean AUC of the training-free detectors and the best AUC on $4$ of the $12$ generators.
It is also the most stable of them across generators.
Its AUC stays between $77.5$ and $91.8$, while AEROBLADE goes from $46.2$ to $98.4$ and WaRPAD from $33.2$ to $92.8$.
AEROBLADE is higher on the generators whose autoencoder it reconstructs with, which is also where its TPR is higher ($48.9\%$ on average against $22.9\%$).
The TPR of \methodname goes from $0.2\%$ (DALL$\cdot$E 2) to $44.2\%$ (Midjourney v5).
The generated images are ranked above the photographs on every generator, but on several of them only a part has $p_s\le\alpha$.
On Community Forensics (\cref{tab:det_commfor}), \methodname is the best training-free detector by AUC on $10$ of the $19$ generators, and its lowest AUC is $69.1$ (Firefly Image 3).
On DMimage (\cref{tab:det_dmimage}), the subsets with images of $512$\,px or more are mostly GANs.
\methodname is the best training-free detector by AUC on $8$ of the $9$ subsets.
On \ofs (\cref{tab:det_openfake}), which contains the most recent generators, the AUC of \methodname is above that of the three supervised detectors on $16$ of the $20$ generators.
Its lowest AUC is $59.6$, and its lowest TPR is $17.4\%$, both on Seedream 5.0.

\noindpar{In the wild.}
\cref{tab:det_wild} reports the three platforms of WildRF, together with OpenFake Reddit and SocialRF.
On WildRF, the AUC of \methodname is $78.0$ on Facebook, $79.5$ on Reddit and $84.5$ on Twitter.
WaRPAD is slightly above it on the pooled images ($80.6$ against $79.6$).
These images were re-compressed, and often downscaled, by the platforms, which removes part of the traces read by $SE$ and $PE$ (\cref{sec:conclusion}).
The FPR on the three benchmarks is $9.6\%$, $1.1\%$, and $2.8\%$.
Their real images are not exchangeable with the photographs of $\mathcal D_{\mathrm{cal}}$, which only copy their resolution, format, and compression quality.
The level $\alpha$ is therefore not guaranteed on them (\cref{sec:calibration}).
Within WildRF, the FPR differs between platforms, and it is highest on the Facebook photographs ($23.9\%$).

\noindpar{Local edits.}
In these benchmarks (\cref{tab:det_edits}), only a region of a photograph is regenerated.
In TGIF and TGIF2-FLUX, the region is either spliced into the original photograph (SP), or the whole image is passed through the autoencoder of the generator (FR).
Splicing keeps the camera noise outside the region.
\methodname is a test on the whole image, and its results follow this difference.
On TGIF2-FLUX, the mean AUC is $83.2$ on the fully regenerated images and $77.0$ on the spliced ones.
On TGIF, it is $73.8$ on the fully regenerated images and $44.2$ on the spliced ones.
The latter is below chance, so a spliced image is not separated from an unedited photograph.
The TPR is low on both benchmarks (on TGIF2-FLUX, $11.3\%$ and $2.6\%$).
On B-Free, the AUC is $86.8$ on FLUX and $60.9$ on SD~3 Large.

\noindpar{Downscaled.}
On GenImage (\cref{tab:det_genimage}), the real images are downscaled photographs and most images are smaller than $512$\,px.
\methodname therefore reads tiles of $T=256$ or $T=128$\,px (\cref{supp:protocol}).
Its AUC goes from $67.0$ (BigGAN) to $93.7$ (ADM), with a mean of $82.7$, close to RIGID ($85.7$) and AEROBLADE ($82.6$).
Its AP ($51.7$) is lower than its AUC because each generator has far fewer images than the real set.
The chance level of AP is therefore low on this benchmark (\cref{supp:protocol}).
SPAI cannot read the $128$\,px BigGAN images.
The score of FSD takes almost the same value on every $128$\,px image size, real or generated, so it carries no information there.
Both are left out of that subset, and their means are over the other six generators.

\begin{table*}[ht]
  \centering
  \caption{\textbf{AEROBLADE benchmark and Playground v2.5, per generator.} Real images: full-resolution RAISE photographs. Values are in \%. Training-free detectors in black, with the best in \best{bold} and the second best \second{underlined}; supervised detectors on a grey background, with the best in \textbf{bold}.}
  \label{tab:det_aero}
  \scriptsize
  \setlength{\tabcolsep}{3pt}
  \begin{adjustbox}{max width=\linewidth}
\begin{tabular}{l*{10}{c}}
\toprule
Method & \rot{SD 1.1} & \rot{SD 1.5} & \rot{SD 2.1} & \rot{Kandinsky 2.1} & \rot{Midjourney v4} & \rot{Midjourney v5} & \rot{Midjourney v5.1} & \rot{\textbf{Mean (7)}} & \rot{Playground v2.5} & \rot{FPR} \\
\midrule
\multicolumn{11}{l}{\emph{TPR at $\alpha=0.05$ (last column: FPR on the real images)}} \\
\midrule
\rowcolor{nfpblue!6}\methodname (ours) & \second{83.6} & \second{83.3} & \second{88.7} & \second{84.8} & \second{63.9} & \second{74.0} & \second{75.3} & \second{79.1} & \best{83.4} & \best{0.2} \\
\midrule
AEROBLADE~\cite{ricker2024aeroblade} & \best{99.2} & \best{97.6} & \best{99.6} & \best{99.4} & \best{99.3} & \best{96.7} & \best{96.9} & \best{98.4} & 12.2 & 8.2 \\
RIGID~\cite{he2024rigid} & 0.0 & 0.1 & 0.5 & 2.1 & 3.1 & 1.9 & 0.9 & 1.2 & 0.2 & 6.7 \\
WaRPAD~\cite{choi2025warpad} & 22.0 & 15.4 & 18.9 & 47.2 & 23.6 & 6.1 & 4.1 & 19.6 & \second{18.6} & 6.1 \\
FSD~\cite{nguyen2025fsd} & 6.0 & 3.0 & 6.0 & 11.0 & 14.0 & 3.0 & 12.0 & 7.9 & 0.0 & 11.1 \\
RealStats~\cite{zisman2026realstats} & 0.2 & 0.7 & 0.2 & 1.6 & 2.0 & 3.4 & 1.1 & 1.3 & 0.4 & \second{5.6} \\
\midrule
\rowcolor{black!6}SPAI~\cite{karageorgiou2025spai} & 98.4 & 97.3 & 75.5 & 42.8 & 33.4 & 33.3 & 42.0 & 60.4 & 47.8 & 12.1 \\
\rowcolor{black!6}B-Free~\cite{guillaro2025bfree} & 99.9 & \textbf{100.0} & 99.9 & 99.6 & 99.5 & 98.5 & 99.5 & 99.6 & 99.8 & \textbf{6.3} \\
\rowcolor{black!6}Comm.\ Forensics~\cite{park2025commfor} & \textbf{100.0} & \textbf{100.0} & \textbf{100.0} & \textbf{99.9} & \textbf{100.0} & \textbf{99.5} & \textbf{100.0} & \textbf{99.9} & \textbf{100.0} & 14.5 \\
\midrule
\multicolumn{11}{l}{\emph{AUC}} \\
\midrule
\rowcolor{nfpblue!6}\methodname (ours) & \best{99.9} & \best{99.9} & \best{99.9} & \best{99.9} & \best{99.8} & \best{99.7} & \best{99.8} & \best{99.8} & \best{99.9} &  \\
\midrule
AEROBLADE~\cite{ricker2024aeroblade} & \second{95.8} & \second{95.6} & \second{97.2} & \second{97.3} & \second{97.2} & \second{96.8} & \second{96.7} & \second{96.7} & 67.2 &  \\
RIGID~\cite{he2024rigid} & 35.0 & 33.2 & 37.7 & 54.8 & 60.0 & 56.2 & 52.5 & 47.1 & 44.4 &  \\
WaRPAD~\cite{choi2025warpad} & 73.3 & 68.6 & 72.1 & 87.6 & 74.1 & 59.5 & 56.1 & 70.2 & \second{67.6} &  \\
FSD~\cite{nguyen2025fsd} & 47.7 & 46.5 & 45.0 & 44.9 & 41.5 & 29.3 & 40.7 & 42.2 & 17.8 &  \\
RealStats~\cite{zisman2026realstats} & 29.7 & 30.2 & 33.7 & 47.3 & 52.1 & 54.1 & 49.7 & 42.4 & 47.8 &  \\
\midrule
\rowcolor{black!6}SPAI~\cite{karageorgiou2025spai} & 95.8 & 95.6 & 89.0 & 75.1 & 68.6 & 66.1 & 73.6 & 80.5 & 78.5 &  \\
\rowcolor{black!6}B-Free~\cite{guillaro2025bfree} & 99.9 & \textbf{100.0} & \textbf{100.0} & \textbf{99.9} & \textbf{99.9} & 99.5 & \textbf{99.9} & \textbf{99.9} & \textbf{100.0} &  \\
\rowcolor{black!6}Comm.\ Forensics~\cite{park2025commfor} & \textbf{100.0} & \textbf{100.0} & \textbf{100.0} & 99.6 & 99.8 & \textbf{99.7} & 99.7 & 99.8 & 99.9 &  \\
\midrule
\multicolumn{11}{l}{\emph{AP}} \\
\midrule
\rowcolor{nfpblue!6}\methodname (ours) & \best{99.9} & \best{99.9} & \best{99.9} & \best{99.9} & \best{99.8} & \best{99.8} & \best{99.9} & \best{99.9} & \best{99.8} &  \\
\midrule
AEROBLADE~\cite{ricker2024aeroblade} & \second{92.5} & \second{92.4} & \second{94.6} & \second{94.8} & \second{94.9} & \second{94.9} & \second{94.5} & \second{94.1} & 57.7 &  \\
RIGID~\cite{he2024rigid} & 50.3 & 49.5 & 51.6 & 60.7 & 64.2 & 62.0 & 59.4 & 56.8 & 41.6 &  \\
WaRPAD~\cite{choi2025warpad} & 79.9 & 75.7 & 78.1 & 91.0 & 80.4 & 66.4 & 62.8 & 76.3 & \second{65.1} &  \\
FSD~\cite{nguyen2025fsd} & 45.8 & 45.1 & 45.4 & 46.6 & 47.0 & 38.1 & 45.6 & 44.8 & 34.4 &  \\
RealStats~\cite{zisman2026realstats} & 48.1 & 48.5 & 49.8 & 57.0 & 59.3 & 61.5 & 57.9 & 54.6 & 43.4 &  \\
\midrule
\rowcolor{black!6}SPAI~\cite{karageorgiou2025spai} & 95.2 & 95.0 & 90.7 & 80.6 & 76.4 & 75.3 & 80.4 & 84.8 & 74.9 &  \\
\rowcolor{black!6}B-Free~\cite{guillaro2025bfree} & \textbf{100.0} & \textbf{100.0} & \textbf{100.0} & \textbf{100.0} & \textbf{99.9} & 99.7 & \textbf{99.9} & \textbf{99.9} & \textbf{100.0} &  \\
\rowcolor{black!6}Comm.\ Forensics~\cite{park2025commfor} & \textbf{100.0} & \textbf{100.0} & \textbf{100.0} & 99.8 & \textbf{99.9} & \textbf{99.8} & 99.8 & \textbf{99.9} & 99.9 &  \\
\bottomrule
\end{tabular}%
  \end{adjustbox}
\end{table*}

\begin{table*}[ht]
  \centering
  \caption{\textbf{Core, per generator.} Real images: the photographs of $\mathcal D_{\mathrm{eval}}$. Values are in \%. Training-free detectors in black, with the best in \best{bold} and the second best \second{underlined}; supervised detectors on a grey background, with the best in \textbf{bold}.}
  \label{tab:det_core}
  \scriptsize
  \setlength{\tabcolsep}{3pt}
  \begin{adjustbox}{max width=\linewidth}
\begin{tabular}{l*{14}{c}}
\toprule
Method & \rot{SD 1.3} & \rot{SD 1.4} & \rot{SD 2} & \rot{SD-XL} & \rot{Midjourney v5} & \rot{DALL$\cdot$E 3} & \rot{DALL$\cdot$E 2} & \rot{Firefly} & \rot{Kandinsky 2.1} & \rot{Sana} & \rot{SD 3.5 M} & \rot{FLUX.1 s} & \rot{\textbf{Mean (12)}} & \rot{FPR} \\
\midrule
\multicolumn{15}{l}{\emph{TPR at $\alpha=0.05$ (last column: FPR on the real images)}} \\
\midrule
\rowcolor{nfpblue!6}\methodname (ours) & \second{29.0} & \second{30.2} & 8.2 & 10.2 & \second{44.2} & \best{10.4} & 0.2 & 10.2 & \second{37.8} & 28.4 & \best{37.0} & \second{28.6} & \second{22.9} & 6.7 \\
\midrule
AEROBLADE~\cite{ricker2024aeroblade} & \best{93.4} & \best{94.4} & \best{89.6} & \best{22.4} & \best{90.2} & \second{4.4} & 2.2 & 11.0 & \best{98.4} & \second{35.2} & \second{10.6} & \best{34.4} & \best{48.9} & 6.5 \\
RIGID~\cite{he2024rigid} & 0.2 & 0.0 & 2.2 & 3.8 & 1.0 & 0.0 & \second{2.4} & 5.8 & 2.2 & 2.8 & 1.8 & 1.0 & 1.9 & \second{4.5} \\
WaRPAD~\cite{choi2025warpad} & 11.0 & 10.0 & \second{10.8} & \second{17.0} & 8.0 & 1.2 & \best{50.6} & \best{28.6} & 24.4 & \best{42.8} & 4.6 & 5.4 & 17.9 & \best{4.0} \\
FSD~\cite{nguyen2025fsd} & 0.0 & 0.0 & 3.0 & 1.0 & 3.0 & 4.0 & 1.0 & \second{20.0} & 3.0 & 9.0 & 0.0 & 1.0 & 3.8 & \second{4.5} \\
RealStats~\cite{zisman2026realstats} & 0.0 & 0.2 & 1.0 & 5.6 & 2.0 & 0.4 & \second{2.4} & 10.4 & 3.2 & 1.6 & 1.8 & 1.8 & 2.5 & 5.0 \\
\midrule
\rowcolor{black!6}SPAI~\cite{karageorgiou2025spai} & 97.6 & 97.8 & 73.8 & 63.4 & 54.4 & 29.0 & 28.6 & 36.8 & 45.8 & 75.6 & 74.8 & 25.6 & 58.6 & 7.0 \\
\rowcolor{black!6}B-Free~\cite{guillaro2025bfree} & \textbf{100.0} & 99.6 & 99.4 & \textbf{100.0} & 98.4 & 92.6 & 85.0 & \textbf{98.6} & \textbf{99.8} & 99.8 & \textbf{98.4} & 70.6 & 95.2 & \textbf{4.7} \\
\rowcolor{black!6}Comm.\ Forensics~\cite{park2025commfor} & \textbf{100.0} & \textbf{100.0} & \textbf{100.0} & \textbf{100.0} & \textbf{99.6} & \textbf{93.0} & \textbf{94.6} & 98.2 & 99.4 & \textbf{100.0} & 94.2 & \textbf{94.6} & \textbf{97.8} & 5.6 \\
\midrule
\multicolumn{15}{l}{\emph{AUC}} \\
\midrule
\rowcolor{nfpblue!6}\methodname (ours) & \second{89.6} & \second{89.7} & \second{83.7} & \best{82.9} & \second{91.8} & \best{86.7} & \second{77.5} & \second{86.3} & \second{90.5} & \second{88.7} & \best{91.0} & \best{89.3} & \best{87.3} &  \\
\midrule
AEROBLADE~\cite{ricker2024aeroblade} & \best{97.1} & \best{97.1} & \best{96.4} & 76.8 & \best{97.4} & \second{58.6} & 46.2 & 65.2 & \best{98.4} & 81.7 & \second{53.5} & \second{79.6} & \second{79.0} &  \\
RIGID~\cite{he2024rigid} & 28.3 & 27.5 & 46.8 & 58.7 & 39.6 & 21.7 & 52.7 & 62.8 & 54.3 & 48.8 & 37.8 & 38.0 & 43.1 &  \\
WaRPAD~\cite{choi2025warpad} & 81.9 & 80.2 & 71.2 & \second{78.6} & 60.4 & 33.2 & \best{92.8} & \best{87.3} & 82.8 & \best{92.3} & 52.3 & 52.9 & 72.2 &  \\
FSD~\cite{nguyen2025fsd} & 43.3 & 38.5 & 43.4 & 29.1 & 29.0 & 40.2 & 47.4 & 61.0 & 33.1 & 42.0 & 30.3 & 20.1 & 38.1 &  \\
RealStats~\cite{zisman2026realstats} & 28.6 & 28.6 & 49.1 & 62.4 & 47.9 & 42.1 & 51.4 & 67.7 & 53.7 & 54.4 & 38.9 & 41.5 & 47.2 &  \\
\midrule
\rowcolor{black!6}SPAI~\cite{karageorgiou2025spai} & 98.2 & 98.3 & 90.7 & 89.6 & 83.9 & 73.7 & 75.4 & 79.1 & 79.0 & 92.4 & 92.3 & 68.1 & 85.0 &  \\
\rowcolor{black!6}B-Free~\cite{guillaro2025bfree} & \textbf{100.0} & 99.9 & 99.7 & 99.9 & 99.7 & \textbf{98.6} & 97.0 & \textbf{99.7} & \textbf{99.9} & 99.9 & \textbf{99.8} & 93.2 & 98.9 &  \\
\rowcolor{black!6}Comm.\ Forensics~\cite{park2025commfor} & \textbf{100.0} & \textbf{100.0} & \textbf{99.9} & \textbf{100.0} & \textbf{99.8} & 98.3 & \textbf{98.3} & 99.4 & 99.7 & \textbf{100.0} & 98.5 & \textbf{98.5} & \textbf{99.4} &  \\
\midrule
\multicolumn{15}{l}{\emph{AP}} \\
\midrule
\rowcolor{nfpblue!6}\methodname (ours) & \second{81.3} & \second{80.8} & \second{70.5} & \second{69.5} & \second{86.2} & \best{72.8} & \second{61.5} & \second{73.5} & \second{84.1} & \second{81.0} & \best{84.0} & \best{81.5} & \best{77.2} &  \\
\midrule
AEROBLADE~\cite{ricker2024aeroblade} & \best{92.1} & \best{92.7} & \best{91.2} & 68.6 & \best{95.3} & \second{49.8} & 43.4 & 58.0 & \best{96.6} & 76.2 & \second{50.9} & \second{75.2} & \second{74.2} &  \\
RIGID~\cite{he2024rigid} & 34.5 & 34.2 & 43.8 & 51.2 & 39.1 & 32.5 & 47.6 & 55.6 & 47.5 & 44.5 & 39.1 & 38.8 & 42.4 &  \\
WaRPAD~\cite{choi2025warpad} & 73.2 & 71.8 & 65.8 & \best{73.7} & 56.9 & 37.4 & \best{91.0} & \best{83.6} & 79.1 & \best{90.1} & 48.6 & 49.8 & 68.4 &  \\
FSD~\cite{nguyen2025fsd} & 33.2 & 31.3 & 35.4 & 29.1 & 28.7 & 34.1 & 35.7 & 55.8 & 31.0 & 38.1 & 28.6 & 26.8 & 34.0 &  \\
RealStats~\cite{zisman2026realstats} & 34.6 & 34.6 & 44.3 & 54.5 & 43.3 & 40.3 & 46.9 & 61.1 & 47.7 & 47.6 & 39.7 & 40.6 & 44.6 &  \\
\midrule
\rowcolor{black!6}SPAI~\cite{karageorgiou2025spai} & 96.7 & 96.7 & 90.0 & 87.9 & 83.3 & 71.2 & 72.2 & 76.5 & 79.0 & 91.1 & 91.0 & 67.4 & 83.6 &  \\
\rowcolor{black!6}B-Free~\cite{guillaro2025bfree} & \textbf{100.0} & 99.9 & 99.7 & 99.9 & 99.7 & \textbf{98.4} & 97.0 & \textbf{99.6} & \textbf{99.9} & 99.9 & \textbf{99.7} & 93.4 & 98.9 &  \\
\rowcolor{black!6}Comm.\ Forensics~\cite{park2025commfor} & \textbf{100.0} & \textbf{100.0} & \textbf{99.9} & \textbf{100.0} & \textbf{99.8} & 98.0 & \textbf{97.9} & 99.3 & 99.7 & \textbf{100.0} & 98.3 & \textbf{98.4} & \textbf{99.3} &  \\
\bottomrule
\end{tabular}%
  \end{adjustbox}
\end{table*}

\begin{table*}[ht]
  \centering
  \caption{\textbf{Community Forensics, per generator.} Subsets with at least $80\%$ of the images of $512$\,px or more. Values are in \%. Training-free detectors in black, with the best in \best{bold} and the second best \second{underlined}; supervised detectors on a grey background, with the best in \textbf{bold}.}
  \label{tab:det_commfor}
  \scriptsize
  \setlength{\tabcolsep}{3pt}
  \begin{adjustbox}{max width=\linewidth}
\begin{tabular}{l*{21}{c}}
\toprule
Method & \rot{DALL$\cdot$E 2} & \rot{DALL$\cdot$E 3} & \rot{DeciDiffusion v2} & \rot{FLUX.1 dev} & \rot{FLUX.1 schnell} & \rot{Firefly Image 2} & \rot{Firefly Image 3} & \rot{Hourglass} & \rot{Ideogram v1} & \rot{Ideogram v2} & \rot{Imagen 3} & \rot{LCM SD 1.5} & \rot{LCM SD-XL} & \rot{LCM SSD-1B} & \rot{Midjourney v5.2} & \rot{Midjourney v6.1} & \rot{Kandinsky 2.2} & \rot{Midjourney v6 (LoRA)} & \rot{Stable Cascade} & \rot{\textbf{Mean (19)}} & \rot{FPR} \\
\midrule
\multicolumn{22}{l}{\emph{TPR at $\alpha=0.05$ (last column: FPR on the real images)}} \\
\midrule
\rowcolor{nfpblue!6}\methodname (ours) & 7.4 & \second{65.2} & \second{62.2} & \best{76.0} & \best{74.6} & 2.4 & 2.6 & \second{34.9} & \best{57.0} & \best{63.6} & \best{71.0} & \second{80.6} & \best{67.0} & \best{26.4} & \second{64.8} & \best{61.4} & \second{73.0} & \second{71.7} & \best{91.8} & \best{55.5} & 5.2 \\
\midrule
AEROBLADE~\cite{ricker2024aeroblade} & \second{18.6} & \best{88.2} & \best{97.6} & \second{75.0} & \second{65.2} & \second{16.4} & \best{24.8} & 9.1 & \second{23.4} & \second{29.2} & \second{34.4} & \best{100.0} & 0.2 & 1.2 & \best{96.8} & \second{12.2} & \best{92.8} & \best{86.0} & \second{37.6} & \second{47.8} & 4.8 \\
RIGID~\cite{he2024rigid} & 4.2 & 1.0 & 1.6 & 4.0 & 6.4 & 4.6 & 7.2 & 0.7 & 3.6 & 2.8 & 1.8 & 8.2 & 0.8 & 2.0 & 1.6 & 0.8 & 1.4 & 1.2 & 5.8 & 3.1 & 5.6 \\
WaRPAD~\cite{choi2025warpad} & \best{53.2} & 14.0 & 9.6 & 5.4 & 6.2 & \best{20.0} & \second{13.4} & 22.4 & 12.2 & 11.4 & 5.2 & 6.8 & \second{3.6} & \second{7.6} & 13.8 & 6.4 & 11.2 & 21.0 & 15.2 & 13.6 & \best{1.5} \\
FSD~\cite{nguyen2025fsd} & 5.0 & 1.7 & 0.0 & 0.0 & 0.0 & 11.7 & 10.0 & \best{40.8} & 3.3 & 0.0 & 6.7 & 0.0 & 0.0 & 1.7 & 0.0 & 3.3 & 0.0 & 0.0 & 3.3 & 4.6 & 20.0 \\
RealStats~\cite{zisman2026realstats} & 3.0 & 1.0 & 2.0 & 2.2 & 5.4 & 10.8 & 9.6 & 2.9 & 0.6 & 0.6 & 2.4 & 8.8 & 1.0 & 1.4 & 1.6 & 0.2 & 3.4 & 1.0 & 6.6 & 3.4 & \second{4.2} \\
\midrule
\rowcolor{black!6}SPAI~\cite{karageorgiou2025spai} & 33.4 & 78.6 & 87.6 & 20.2 & 26.0 & 43.6 & 64.4 & \textbf{45.0} & 29.6 & 23.6 & 34.0 & 46.9 & 27.4 & 44.2 & 18.6 & 42.2 & 31.4 & 96.2 & 88.0 & 46.4 & 15.7 \\
\rowcolor{black!6}B-Free~\cite{guillaro2025bfree} & 85.8 & 99.6 & 99.6 & 39.0 & 73.6 & \textbf{96.6} & \textbf{95.4} & 0.2 & 91.4 & 85.2 & \textbf{67.8} & 98.8 & \textbf{99.6} & 99.0 & 97.4 & 68.6 & \textbf{99.4} & \textbf{100.0} & \textbf{99.8} & 84.0 & \textbf{5.4} \\
\rowcolor{black!6}Comm.\ Forensics~\cite{park2025commfor} & \textbf{91.8} & \textbf{100.0} & \textbf{100.0} & \textbf{96.8} & \textbf{97.0} & 94.2 & 84.4 & 10.6 & \textbf{97.4} & \textbf{95.0} & 65.8 & \textbf{100.0} & 99.2 & \textbf{99.6} & \textbf{98.8} & \textbf{72.2} & 99.0 & \textbf{100.0} & \textbf{99.8} & \textbf{89.6} & 6.8 \\
\midrule
\multicolumn{22}{l}{\emph{AUC}} \\
\midrule
\rowcolor{nfpblue!6}\methodname (ours) & \second{81.2} & \second{95.0} & \second{94.6} & \best{96.4} & \best{96.1} & \second{80.2} & 69.1 & \best{91.4} & \best{92.8} & \best{94.5} & \best{95.6} & \second{97.0} & \best{94.6} & \best{87.8} & \second{94.5} & \best{93.7} & \second{96.3} & \second{95.7} & \best{98.6} & \best{91.8} &  \\
\midrule
AEROBLADE~\cite{ricker2024aeroblade} & 60.9 & \best{96.8} & \best{97.8} & \second{94.4} & \second{92.2} & 63.8 & 71.3 & 78.0 & \second{80.4} & \second{82.9} & \second{86.8} & \best{98.8} & 30.3 & 62.7 & \best{97.7} & \second{62.9} & \best{97.3} & \best{96.6} & \second{85.4} & \second{80.9} &  \\
RIGID~\cite{he2024rigid} & 60.6 & 50.1 & 42.4 & 55.4 & 60.4 & 69.9 & 67.6 & 66.2 & 53.3 & 48.4 & 43.2 & 73.7 & 47.3 & 49.7 & 61.4 & 37.3 & 57.8 & 47.3 & 71.0 & 56.0 &  \\
WaRPAD~\cite{choi2025warpad} & \best{94.0} & 73.2 & 79.1 & 70.6 & 64.7 & \best{86.9} & \best{74.2} & \second{86.4} & 72.6 & 73.7 & 61.9 & 76.6 & \second{65.0} & \second{67.4} & 75.1 & 56.7 & 78.6 & 87.1 & 76.9 & 74.8 &  \\
FSD~\cite{nguyen2025fsd} & 35.3 & 24.8 & 21.0 & 10.4 & 12.2 & 41.2 & 40.2 & 70.0 & 20.0 & 16.9 & 26.1 & 14.4 & 8.2 & 17.2 & 8.4 & 29.1 & 18.4 & 22.0 & 34.2 & 24.7 &  \\
RealStats~\cite{zisman2026realstats} & 56.6 & 40.9 & 49.0 & 53.5 & 56.7 & 78.3 & \second{71.8} & 66.5 & 44.9 & 45.6 & 44.7 & 81.5 & 48.8 & 48.7 & 53.9 & 38.2 & 69.7 & 53.3 & 77.8 & 56.9 &  \\
\midrule
\rowcolor{black!6}SPAI~\cite{karageorgiou2025spai} & 68.0 & 87.3 & 90.9 & 57.0 & 60.9 & 76.5 & 82.8 & \textbf{75.0} & 61.2 & 56.6 & 66.0 & 75.7 & 61.7 & 72.0 & 46.8 & 67.2 & 60.0 & 94.2 & 91.5 & 71.1 &  \\
\rowcolor{black!6}B-Free~\cite{guillaro2025bfree} & 97.1 & 99.9 & 99.9 & 78.8 & 93.0 & \textbf{99.2} & \textbf{99.0} & 48.2 & 97.6 & 96.0 & 90.3 & 99.7 & \textbf{99.8} & \textbf{99.8} & 99.4 & 90.2 & \textbf{99.8} & \textbf{100.0} & 99.9 & 94.1 &  \\
\rowcolor{black!6}Comm.\ Forensics~\cite{park2025commfor} & \textbf{98.1} & \textbf{100.0} & \textbf{100.0} & \textbf{98.8} & \textbf{99.2} & 98.7 & 96.8 & 67.3 & \textbf{99.1} & \textbf{98.7} & \textbf{92.8} & \textbf{100.0} & 99.6 & \textbf{99.8} & \textbf{99.7} & \textbf{94.3} & 99.7 & \textbf{100.0} & \textbf{100.0} & \textbf{97.0} &  \\
\midrule
\multicolumn{22}{l}{\emph{AP}} \\
\midrule
\rowcolor{nfpblue!6}\methodname (ours) & \second{38.1} & \best{82.2} & \second{79.8} & \best{87.3} & \best{86.7} & 35.9 & 27.7 & \best{59.1} & \best{76.4} & \best{81.4} & \best{84.8} & \best{88.8} & \best{79.9} & \best{55.6} & \second{81.2} & \best{79.1} & \best{85.9} & \best{85.3} & \best{95.3} & \best{73.2} &  \\
\midrule
AEROBLADE~\cite{ricker2024aeroblade} & 31.3 & \second{76.9} & \best{81.9} & \second{73.8} & \second{69.8} & 31.6 & \second{39.2} & 33.7 & \second{46.1} & \second{51.2} & \second{53.9} & \second{87.7} & 13.8 & 23.7 & \best{82.0} & \second{30.6} & \second{78.6} & \second{75.5} & \second{53.6} & \second{54.5} &  \\
RIGID~\cite{he2024rigid} & 24.1 & 19.4 & 16.6 & 22.0 & 25.1 & 29.8 & 29.6 & 22.4 & 20.8 & 18.9 & 16.9 & 32.4 & 17.8 & 18.7 & 24.4 & 15.2 & 21.4 & 17.9 & 29.7 & 22.3 &  \\
WaRPAD~\cite{choi2025warpad} & \best{83.0} & 46.6 & 46.8 & 36.3 & 32.9 & \best{62.3} & \best{45.5} & \second{58.1} & 43.9 & 43.9 & 29.7 & 40.2 & \second{29.9} & \second{34.1} & 45.5 & 28.1 & 45.0 & 61.8 & 48.5 & 45.4 &  \\
FSD~\cite{nguyen2025fsd} & 10.2 & 8.3 & 8.0 & 7.3 & 7.4 & 10.6 & 11.4 & 18.3 & 8.0 & 7.6 & 8.4 & 7.4 & 7.2 & 7.6 & 7.2 & 8.7 & 7.9 & 8.2 & 9.4 & 8.9 &  \\
RealStats~\cite{zisman2026realstats} & 22.1 & 16.5 & 19.0 & 21.0 & 23.4 & \second{40.1} & 34.8 & 23.6 & 17.3 & 17.6 & 17.8 & 41.8 & 18.5 & 18.6 & 20.7 & 15.6 & 30.2 & 20.6 & 36.8 & 24.0 &  \\
\midrule
\rowcolor{black!6}SPAI~\cite{karageorgiou2025spai} & 31.2 & 59.7 & 65.0 & 23.4 & 27.0 & 39.1 & 50.8 & \textbf{34.8} & 28.8 & 24.8 & 31.6 & 39.9 & 27.6 & 38.3 & 20.4 & 35.7 & 28.7 & 70.3 & 65.8 & 39.1 &  \\
\rowcolor{black!6}B-Free~\cite{guillaro2025bfree} & 92.4 & 99.8 & 99.7 & 57.2 & 84.2 & \textbf{98.0} & \textbf{97.4} & 15.2 & 94.5 & 91.2 & \textbf{79.9} & 99.2 & \textbf{99.3} & \textbf{99.4} & 98.5 & 79.7 & \textbf{99.6} & \textbf{100.0} & 99.8 & 88.7 &  \\
\rowcolor{black!6}Comm.\ Forensics~\cite{park2025commfor} & \textbf{92.9} & \textbf{99.9} & \textbf{99.9} & \textbf{96.2} & \textbf{97.3} & 96.1 & 89.7 & 25.5 & \textbf{96.7} & \textbf{95.6} & 76.5 & \textbf{100.0} & 98.6 & 99.1 & \textbf{99.2} & \textbf{81.4} & 99.1 & \textbf{100.0} & \textbf{99.9} & \textbf{91.8} &  \\
\bottomrule
\end{tabular}%
  \end{adjustbox}
\end{table*}

\begin{table*}[ht]
  \centering
  \caption{\textbf{DMimage, per subset.} Subsets with at least $80\%$ of the images of $512$\,px or more. Real images: the photographs of $\mathcal D_{\mathrm{eval}}$. Values are in \%. Training-free detectors in black, with the best in \best{bold} and the second best \second{underlined}; supervised detectors on a grey background, with the best in \textbf{bold}.}
  \label{tab:det_dmimage}
  \scriptsize
  \setlength{\tabcolsep}{3pt}
  \begin{adjustbox}{max width=\linewidth}
\begin{tabular}{l*{11}{c}}
\toprule
Method & \rot{BigGAN} & \rot{DALL$\cdot$E 2} & \rot{EG3D} & \rot{StyleGAN2 AFHQ} & \rot{StyleGAN2 FFHQ} & \rot{StyleGAN3-R AFHQ} & \rot{StyleGAN3-R FFHQ-U} & \rot{StyleGAN3-T AFHQ} & \rot{StyleGAN3-T FFHQ-U} & \rot{\textbf{Mean (9)}} & \rot{FPR} \\
\midrule
\multicolumn{12}{l}{\emph{TPR at $\alpha=0.05$ (last column: FPR on the real images)}} \\
\midrule
\rowcolor{nfpblue!6}\methodname (ours) & 18.8 & 0.6 & \best{73.8} & \best{92.8} & \second{43.2} & \best{29.5} & 1.8 & \best{32.5} & 1.2 & \best{32.7} & 6.7 \\
\midrule
AEROBLADE~\cite{ricker2024aeroblade} & 4.8 & 2.6 & 0.0 & 1.2 & 3.0 & 0.0 & 1.8 & 0.6 & 0.6 & 1.6 & 6.5 \\
RIGID~\cite{he2024rigid} & 10.8 & \second{3.0} & 26.8 & 10.5 & 0.9 & 0.6 & 1.8 & 0.6 & 1.2 & 6.2 & \second{4.5} \\
WaRPAD~\cite{choi2025warpad} & \best{25.2} & \best{60.8} & \second{35.6} & 18.6 & 33.6 & \second{15.7} & \second{18.6} & \second{17.5} & \best{21.6} & \second{27.5} & \best{4.0} \\
FSD~\cite{nguyen2025fsd} & \second{23.3} & 1.7 & 0.0 & \second{53.3} & \best{58.3} & 5.0 & \best{35.0} & 15.0 & \second{16.7} & 23.1 & \second{4.5} \\
RealStats~\cite{zisman2026realstats} & 13.8 & 2.2 & 7.4 & 2.7 & 2.4 & 0.0 & 1.2 & 0.0 & 3.0 & 3.6 & 5.0 \\
\midrule
\rowcolor{black!6}SPAI~\cite{karageorgiou2025spai} & 21.6 & 28.0 & 60.4 & 16.8 & 45.9 & 15.7 & 78.4 & 12.0 & 65.3 & 38.2 & 7.0 \\
\rowcolor{black!6}B-Free~\cite{guillaro2025bfree} & 94.2 & 82.2 & 90.4 & 59.5 & 11.1 & 11.4 & 14.4 & 10.8 & 17.4 & 43.5 & \textbf{4.7} \\
\rowcolor{black!6}Comm.\ Forensics~\cite{park2025commfor} & \textbf{99.8} & \textbf{97.2} & \textbf{100.0} & \textbf{98.8} & \textbf{99.4} & \textbf{100.0} & \textbf{98.8} & \textbf{99.4} & \textbf{99.4} & \textbf{99.2} & 5.6 \\
\midrule
\multicolumn{12}{l}{\emph{AUC}} \\
\midrule
\rowcolor{nfpblue!6}\methodname (ours) & \best{87.5} & \second{80.9} & \best{95.7} & \best{98.5} & \best{91.3} & \best{90.7} & \best{84.3} & \best{91.0} & \best{84.5} & \best{89.4} &  \\
\midrule
AEROBLADE~\cite{ricker2024aeroblade} & 41.5 & 55.2 & 50.6 & 57.3 & 57.4 & 39.9 & 48.9 & 47.6 & 51.4 & 50.0 &  \\
RIGID~\cite{he2024rigid} & 61.7 & 49.6 & \second{88.3} & 57.6 & 61.4 & 25.7 & 64.7 & 25.5 & 67.7 & 55.8 &  \\
WaRPAD~\cite{choi2025warpad} & \second{87.1} & \best{94.5} & 88.0 & 62.6 & 84.6 & 47.3 & 79.9 & 58.1 & \second{81.0} & \second{75.9} &  \\
FSD~\cite{nguyen2025fsd} & 67.2 & 46.0 & 46.5 & \second{88.3} & \second{90.0} & \second{62.9} & \second{82.2} & \second{65.0} & 67.7 & 68.4 &  \\
RealStats~\cite{zisman2026realstats} & 59.7 & 52.1 & 70.2 & 49.0 & 60.0 & 29.6 & 58.5 & 30.3 & 62.5 & 52.4 &  \\
\midrule
\rowcolor{black!6}SPAI~\cite{karageorgiou2025spai} & 67.8 & 76.5 & 91.3 & 59.6 & 86.3 & 62.4 & 93.7 & 58.0 & 92.0 & 76.4 &  \\
\rowcolor{black!6}B-Free~\cite{guillaro2025bfree} & 98.5 & 95.2 & 98.3 & 91.3 & 61.7 & 76.2 & 72.0 & 75.1 & 79.4 & 83.1 &  \\
\rowcolor{black!6}Comm.\ Forensics~\cite{park2025commfor} & \textbf{99.9} & \textbf{99.0} & \textbf{100.0} & \textbf{99.5} & \textbf{99.7} & \textbf{100.0} & \textbf{99.5} & \textbf{99.9} & \textbf{99.6} & \textbf{99.7} &  \\
\midrule
\multicolumn{12}{l}{\emph{AP}} \\
\midrule
\rowcolor{nfpblue!6}\methodname (ours) & \second{77.0} & \second{64.3} & \best{93.6} & \best{97.2} & \second{80.1} & \best{59.9} & 43.8 & \best{61.4} & 44.1 & \best{69.0} &  \\
\midrule
AEROBLADE~\cite{ricker2024aeroblade} & 42.5 & 47.7 & 42.9 & 38.6 & 39.0 & 17.9 & 20.5 & 20.0 & 21.3 & 32.3 &  \\
RIGID~\cite{he2024rigid} & 58.2 & 45.0 & 80.8 & 45.1 & 40.7 & 15.1 & 27.8 & 15.0 & 29.7 & 39.7 &  \\
WaRPAD~\cite{choi2025warpad} & \best{80.7} & \best{93.2} & \second{85.3} & 57.2 & 76.3 & 32.2 & \second{52.9} & 38.2 & \best{54.0} & \second{63.3} &  \\
FSD~\cite{nguyen2025fsd} & 50.1 & 24.8 & 25.3 & \second{79.6} & \best{80.8} & \second{36.9} & \best{65.9} & \second{41.3} & \second{47.4} & 50.2 &  \\
RealStats~\cite{zisman2026realstats} & 60.0 & 46.5 & 60.3 & 36.5 & 41.2 & 15.7 & 24.8 & 15.9 & 27.4 & 36.5 &  \\
\midrule
\rowcolor{black!6}SPAI~\cite{karageorgiou2025spai} & 65.2 & 73.1 & 88.3 & 49.3 & 76.8 & 32.9 & 81.0 & 29.7 & 75.2 & 63.5 &  \\
\rowcolor{black!6}B-Free~\cite{guillaro2025bfree} & 98.2 & 95.8 & 98.0 & 86.6 & 47.8 & 41.0 & 40.0 & 39.2 & 46.8 & 65.9 &  \\
\rowcolor{black!6}Comm.\ Forensics~\cite{park2025commfor} & \textbf{99.9} & \textbf{98.8} & \textbf{100.0} & \textbf{99.3} & \textbf{99.5} & \textbf{100.0} & \textbf{98.5} & \textbf{99.7} & \textbf{98.5} & \textbf{99.4} &  \\
\bottomrule
\end{tabular}%
  \end{adjustbox}
\end{table*}

\begin{table*}[ht]
  \centering
  \caption{\textbf{\ofs, per generator.} Values are in \%. Training-free detectors in black, with the best in \best{bold} and the second best \second{underlined}; supervised detectors on a grey background, with the best in \textbf{bold}.}
  \label{tab:det_openfake}
  \scriptsize
  \setlength{\tabcolsep}{3pt}
  \begin{adjustbox}{max width=\linewidth}
\begin{tabular}{l*{22}{c}}
\toprule
Method & \rot{Aurora} & \rot{ERNIE-Image} & \rot{ERNIE-Image Turbo} & \rot{FLUX.2 klein 9B} & \rot{Frames} & \rot{GPT-Image 1.5} & \rot{GPT-Image 2} & \rot{Halfmoon} & \rot{Ideogram 2.0} & \rot{Illustrious} & \rot{Lumina} & \rot{Midjourney v7} & \rot{Nano Banana Pro} & \rot{Recraft v2} & \rot{Recraft v3} & \rot{Seedream 5.0} & \rot{Sora 2} & \rot{Veo 3} & \rot{Wan 2.5} & \rot{Z-Image Turbo} & \rot{\textbf{Mean (20)}} & \rot{FPR} \\
\midrule
\multicolumn{23}{l}{\emph{TPR at $\alpha=0.05$ (last column: FPR on the real images)}} \\
\midrule
\rowcolor{nfpblue!6}\methodname (ours) & \best{100.0} & \best{84.9} & \best{87.3} & \best{95.3} & \best{83.8} & \best{74.7} & \best{66.0} & \best{100.0} & \best{95.8} & \second{57.3} & \best{92.0} & \best{95.3} & \best{77.6} & \best{80.9} & \best{91.3} & 17.4 & \best{48.0} & \best{77.3} & \best{85.2} & \best{85.3} & \best{79.8} & 5.3 \\
\midrule
AEROBLADE~\cite{ricker2024aeroblade} & \second{4.3} & 10.8 & 4.0 & 3.3 & 23.0 & 5.3 & 8.0 & 21.2 & 12.6 & 44.7 & \second{46.0} & 8.0 & 31.6 & 2.2 & 0.7 & 0.0 & 6.0 & 17.3 & \second{15.4} & 28.0 & 14.6 & \second{4.6} \\
RIGID~\cite{he2024rigid} & 0.0 & 1.1 & 0.7 & 0.0 & 0.0 & 0.0 & 0.7 & 0.0 & 0.0 & 7.3 & 4.0 & 0.7 & 1.0 & 0.0 & 0.0 & 0.9 & 1.3 & 0.7 & 2.7 & 2.7 & 1.2 & \best{2.7} \\
WaRPAD~\cite{choi2025warpad} & 3.3 & \second{24.7} & \second{21.3} & \second{22.0} & \second{71.6} & 32.0 & 12.0 & \second{36.5} & \second{32.6} & \best{58.7} & 30.0 & \second{50.0} & \second{40.8} & \second{3.4} & \second{25.3} & \best{46.8} & 7.3 & \second{22.0} & 12.8 & \second{44.7} & \second{29.9} & 17.0 \\
FSD~\cite{nguyen2025fsd} & 2.2 & 3.2 & 1.0 & 2.0 & 52.7 & \second{55.0} & \second{20.0} & 1.9 & 0.0 & 4.0 & 0.0 & 3.0 & 8.2 & 0.0 & 0.0 & \second{29.0} & \second{12.0} & 6.0 & 7.1 & 1.0 & 10.4 & 9.0 \\
RealStats~\cite{zisman2026realstats} & 1.1 & 2.2 & 1.3 & 0.0 & 2.7 & 0.7 & 0.7 & 1.9 & 0.0 & 7.3 & 2.0 & 3.3 & 6.1 & 0.0 & 0.0 & 0.9 & 2.0 & 2.7 & 3.4 & 2.0 & 2.0 & 9.1 \\
\midrule
\rowcolor{black!6}SPAI~\cite{karageorgiou2025spai} & 46.7 & 34.4 & 21.3 & 1.3 & 39.2 & 36.0 & 12.7 & 36.5 & 31.6 & 34.7 & 30.7 & 30.7 & 6.1 & 16.9 & 9.3 & 23.9 & 5.3 & 10.0 & 5.4 & 17.3 & 22.5 & \textbf{2.7} \\
\rowcolor{black!6}B-Free~\cite{guillaro2025bfree} & 55.4 & 72.0 & 66.0 & 6.7 & 48.6 & 30.7 & 22.0 & 65.4 & 90.5 & 95.3 & \textbf{98.0} & 64.7 & \textbf{85.7} & \textbf{96.6} & 58.0 & 92.7 & \textbf{44.7} & \textbf{71.3} & 79.9 & 60.0 & 65.2 & 24.7 \\
\rowcolor{black!6}Comm.\ Forensics~\cite{park2025commfor} & \textbf{70.7} & \textbf{81.7} & \textbf{69.3} & \textbf{8.7} & \textbf{83.8} & \textbf{50.7} & \textbf{38.7} & \textbf{94.2} & \textbf{100.0} & \textbf{98.0} & \textbf{98.0} & \textbf{86.7} & 69.4 & 87.6 & \textbf{58.7} & \textbf{95.4} & 39.3 & 66.0 & \textbf{81.9} & \textbf{76.7} & \textbf{72.8} & 17.7 \\
\midrule
\multicolumn{23}{l}{\emph{AUC}} \\
\midrule
\rowcolor{nfpblue!6}\methodname (ours) & \best{99.8} & \best{96.3} & \best{95.4} & \best{98.4} & \best{96.5} & \best{90.3} & \best{89.5} & \best{99.6} & \best{99.0} & \second{85.9} & \best{97.2} & \best{99.3} & \best{95.5} & \best{92.8} & \best{97.9} & 59.6 & \best{73.8} & \best{95.4} & \best{96.2} & \best{96.6} & \best{92.8} &  \\
\midrule
AEROBLADE~\cite{ricker2024aeroblade} & \second{77.7} & \second{70.2} & \second{63.8} & 44.3 & 82.7 & 47.7 & \second{51.0} & \second{78.3} & \second{75.2} & \best{91.6} & \second{84.0} & 67.2 & \second{86.2} & \second{61.0} & 56.2 & 54.5 & \second{58.9} & \second{80.9} & \second{87.0} & \second{80.5} & \second{70.0} &  \\
RIGID~\cite{he2024rigid} & 38.4 & 41.6 & 39.5 & 19.3 & 42.7 & 34.4 & 43.2 & 43.5 & 42.6 & 75.3 & 50.5 & 56.0 & 55.6 & 25.2 & 26.2 & 62.9 & 45.2 & 47.0 & 54.4 & 40.8 & 44.2 &  \\
WaRPAD~\cite{choi2025warpad} & 27.2 & 60.8 & 58.1 & \second{62.9} & \second{89.0} & 62.2 & 41.1 & 68.7 & 68.5 & 79.8 & 63.7 & \second{73.7} & 68.7 & 46.2 & \second{65.9} & \best{73.7} & 36.2 & 64.9 & 59.5 & 74.1 & 62.2 &  \\
FSD~\cite{nguyen2025fsd} & 33.7 & 37.9 & 41.4 & 34.7 & 75.2 & \second{78.1} & 49.8 & 28.0 & 25.3 & 35.6 & 20.8 & 35.6 & 53.3 & 24.7 & 24.5 & \second{68.2} & 42.2 & 46.4 & 48.5 & 34.8 & 41.9 &  \\
RealStats~\cite{zisman2026realstats} & 19.1 & 17.2 & 16.0 & 4.0 & 21.5 & 11.9 & 13.3 & 18.2 & 15.4 & 41.9 & 21.2 & 28.0 & 33.9 & 6.3 & 7.7 & 40.8 & 22.0 & 23.0 & 28.3 & 16.7 & 20.3 &  \\
\midrule
\rowcolor{black!6}SPAI~\cite{karageorgiou2025spai} & \textbf{91.0} & 75.3 & 66.4 & 31.6 & 81.9 & \textbf{82.0} & 59.6 & 88.3 & 76.6 & 82.5 & 74.3 & 74.9 & 59.8 & 58.6 & 61.0 & 74.3 & 57.1 & 61.3 & 60.0 & 72.3 & 69.4 &  \\
\rowcolor{black!6}B-Free~\cite{guillaro2025bfree} & 74.7 & 80.3 & 75.5 & 30.6 & 66.6 & 52.3 & 51.6 & 79.6 & 94.2 & 97.1 & 97.6 & 77.6 & \textbf{90.7} & \textbf{97.2} & 73.3 & 95.9 & 62.6 & 81.5 & 86.2 & 75.1 & 77.0 &  \\
\rowcolor{black!6}Comm.\ Forensics~\cite{park2025commfor} & 86.7 & \textbf{89.3} & \textbf{82.5} & \textbf{36.4} & \textbf{92.5} & 72.1 & \textbf{68.8} & \textbf{94.4} & \textbf{99.0} & \textbf{98.8} & \textbf{98.8} & \textbf{92.9} & 84.1 & 93.2 & \textbf{80.7} & \textbf{96.8} & \textbf{65.9} & \textbf{81.7} & \textbf{91.8} & \textbf{88.4} & \textbf{84.7} &  \\
\midrule
\multicolumn{23}{l}{\emph{AP}} \\
\midrule
\rowcolor{nfpblue!6}\methodname (ours) & \best{98.0} & \best{83.4} & \best{87.8} & \best{93.2} & \best{81.5} & \second{78.4} & \best{70.5} & \best{94.2} & \best{93.3} & \best{62.2} & \best{91.9} & \best{97.2} & \best{74.2} & \best{81.9} & \best{91.9} & \second{23.3} & \best{51.2} & \best{80.3} & \best{82.8} & \best{86.2} & \best{80.2} &  \\
\midrule
AEROBLADE~\cite{ricker2024aeroblade} & 17.8 & 14.6 & 17.2 & 11.2 & 21.0 & 12.2 & 13.8 & 14.0 & 17.9 & \second{51.3} & \second{51.4} & 20.4 & 31.4 & 9.5 & 13.4 & 10.2 & 17.2 & 31.8 & 37.4 & 37.9 & 22.6 &  \\
RIGID~\cite{he2024rigid} & 6.3 & 7.3 & 10.4 & 7.7 & 5.8 & 9.3 & 11.2 & 4.1 & 7.0 & 26.9 & 14.6 & 14.6 & 10.0 & 5.1 & 8.3 & 13.8 & 11.6 & 11.7 & 13.8 & 11.1 & 10.5 &  \\
WaRPAD~\cite{choi2025warpad} & 5.4 & 12.1 & 18.0 & 16.6 & 39.9 & 22.3 & 10.9 & 9.2 & 13.9 & 43.8 & 18.6 & 33.8 & 18.0 & 7.0 & 17.9 & 19.6 & 9.8 & 17.5 & 14.6 & 32.0 & 19.1 &  \\
FSD~\cite{nguyen2025fsd} & \second{37.5} & \second{40.5} & \second{43.5} & \second{39.9} & \second{75.0} & \best{82.0} & \second{56.9} & \second{24.7} & \second{35.0} & 41.0 & 34.9 & \second{40.9} & \second{51.2} & \second{33.5} & \second{35.8} & \best{68.2} & \second{49.1} & \second{48.8} & \second{49.4} & \second{40.2} & \second{46.4} &  \\
RealStats~\cite{zisman2026realstats} & 4.9 & 5.1 & 7.5 & 7.1 & 4.4 & 7.2 & 7.3 & 2.9 & 4.9 & 11.2 & 8.2 & 8.6 & 6.8 & 4.4 & 7.1 & 7.7 & 8.3 & 8.1 & 9.0 & 7.6 & 6.9 &  \\
\midrule
\rowcolor{black!6}SPAI~\cite{karageorgiou2025spai} & \textbf{53.2} & 37.8 & 32.4 & 9.5 & 40.3 & \textbf{53.7} & 23.5 & 33.0 & 36.7 & 51.2 & 43.7 & 42.9 & 13.2 & 18.4 & 20.9 & 32.1 & 18.3 & 21.6 & 17.5 & 31.5 & 31.6 &  \\
\rowcolor{black!6}B-Free~\cite{guillaro2025bfree} & 31.1 & 43.3 & 44.3 & 9.1 & 23.1 & 24.6 & 13.2 & 39.8 & 79.9 & 91.0 & 91.5 & 47.8 & \textbf{67.0} & \textbf{83.7} & 36.5 & \textbf{86.6} & \textbf{31.8} & \textbf{51.6} & 68.1 & 47.6 & 50.6 &  \\
\rowcolor{black!6}Comm.\ Forensics~\cite{park2025commfor} & 47.7 & \textbf{63.5} & \textbf{62.1} & \textbf{10.4} & \textbf{66.8} & 43.0 & \textbf{24.5} & \textbf{67.1} & \textbf{92.8} & \textbf{96.2} & \textbf{95.9} & \textbf{71.0} & 55.2 & 67.7 & \textbf{41.6} & 83.1 & 26.9 & 48.8 & \textbf{73.1} & \textbf{63.9} & \textbf{60.1} &  \\
\bottomrule
\end{tabular}%
  \end{adjustbox}
\end{table*}

\begin{table*}[ht]
  \centering
  \caption{\textbf{In the wild.}
  WildRF per platform and pooled (the cell of the main tables), OpenFake Reddit, and SocialRF.
  Each column has its own real images, so the FPR is reported as a panel.
  Values are \%.
  Training-free detectors are in black, with the best in \best{bold} and the second best \second{underlined}, while supervised detectors are on a grey background, with the best in \textbf{bold}.}
  \label{tab:det_wild}
  \scriptsize
  \setlength{\tabcolsep}{3pt}
  \begin{adjustbox}{max width=\linewidth}
\begin{tabular}{l*{6}{c}c*{6}{c}}
\toprule
 & \multicolumn{6}{c}{\emph{TPR at $\alpha=0.05$}} & & \multicolumn{6}{c}{\emph{FPR at $\alpha=0.05$}} \\
\cmidrule(lr){2-7}\cmidrule(lr){9-14}
 & \multicolumn{4}{c}{\emph{WildRF}} & & & & \multicolumn{4}{c}{\emph{WildRF}} & & \\
\cmidrule(lr){2-5}\cmidrule(lr){9-12}
Method & \rot{Facebook} & \rot{Reddit} & \rot{Twitter} & \rot{\textbf{Pooled}} & \rot{OpenFake Reddit} & \rot{SocialRF} & & \rot{Facebook} & \rot{Reddit} & \rot{Twitter} & \rot{\textbf{Pooled}} & \rot{OpenFake Reddit} & \rot{SocialRF} \\
\midrule
\rowcolor{nfpblue!6}\methodname (ours) & \best{63.1} & \second{39.5} & \best{57.1} & \best{46.8} & \best{17.5} & \second{15.3} &  & 23.9 & 6.9 & 7.7 & 9.6 & \second{1.1} & \second{2.8} \\
\midrule
AEROBLADE~\cite{ricker2024aeroblade} & 6.4 & 25.3 & 9.9 & 19.1 & \second{16.4} & \best{21.9} &  & 3.2 & 6.9 & \second{0.7} & 5.4 & 14.8 & 10.9 \\
RIGID~\cite{he2024rigid} & 0.6 & 4.9 & 2.6 & 3.8 & 5.3 & 10.8 &  & \best{1.3} & 7.4 & \best{0.0} & 5.4 & 14.5 & 6.8 \\
WaRPAD~\cite{choi2025warpad} & \second{8.3} & \best{39.6} & \second{18.7} & \second{30.5} & 8.7 & 10.5 &  & \second{1.9} & \best{4.0} & 1.4 & \best{3.3} & 6.5 & \best{2.3} \\
FSD~\cite{nguyen2025fsd} & 3.1 & 1.0 & 7.0 & 3.7 & 6.0 & 7.0 &  & \best{1.3} & \second{5.4} & 4.9 & \second{3.9} & \best{0.0} & 11.0 \\
RealStats~\cite{zisman2026realstats} & 0.6 & 2.2 & 2.2 & 2.0 & 6.1 & 10.5 &  & 3.9 & 9.4 & \second{0.7} & 7.3 & 15.9 & 17.0 \\
\midrule
\rowcolor{black!6}SPAI~\cite{karageorgiou2025spai} & 38.9 & 45.7 & 38.1 & 43.0 & 21.9 & 39.3 &  & \textbf{3.2} & \textbf{4.1} & \textbf{2.1} & \textbf{3.7} & \textbf{6.9} & \textbf{8.2} \\
\rowcolor{black!6}B-Free~\cite{guillaro2025bfree} & 96.8 & 88.8 & 97.1 & 91.8 & \textbf{58.2} & \textbf{92.4} &  & 3.9 & 20.7 & \textbf{2.1} & 15.4 & 30.9 & 35.9 \\
\rowcolor{black!6}Comm.\ Forensics~\cite{park2025commfor} & \textbf{99.4} & \textbf{95.8} & \textbf{98.2} & \textbf{96.8} & 49.2 & 84.3 &  & \textbf{3.2} & 13.4 & 7.7 & 11.0 & 12.1 & 9.7 \\
\midrule
 & \multicolumn{6}{c}{\emph{AUC}} & & \multicolumn{6}{c}{\emph{AP}} \\
\cmidrule(lr){2-7}\cmidrule(lr){9-14}
\rowcolor{nfpblue!6}\methodname (ours) & \best{78.0} & \second{79.5} & \best{84.5} & \second{79.6} & \best{81.8} & \best{68.6} &  & \best{79.9} & \second{80.1} & \best{90.7} & \second{82.0} & \best{81.7} & \best{69.5} \\
\midrule
AEROBLADE~\cite{ricker2024aeroblade} & \second{73.0} & 68.8 & 73.0 & 69.8 & \second{60.4} & 61.3 &  & 70.1 & 69.4 & 83.8 & 71.7 & 54.6 & 62.1 \\
RIGID~\cite{he2024rigid} & 47.8 & 52.5 & 59.4 & 52.5 & 42.7 & 54.3 &  & 48.4 & 51.3 & 74.6 & 54.2 & 43.2 & 54.2 \\
WaRPAD~\cite{choi2025warpad} & 71.7 & \best{85.5} & \second{75.0} & \best{80.6} & 55.7 & \second{63.0} &  & \second{71.2} & \best{86.4} & \second{85.9} & \best{83.7} & 54.8 & \second{64.1} \\
FSD~\cite{nguyen2025fsd} & 47.5 & 40.2 & 51.4 & 46.2 & 54.8 & 44.3 &  & 39.1 & 29.2 & 46.2 & 36.3 & \second{59.0} & 47.9 \\
RealStats~\cite{zisman2026realstats} & 35.3 & 34.7 & 40.6 & 35.8 & 35.7 & 43.8 &  & 40.5 & 41.1 & 62.5 & 44.2 & 40.3 & 45.3 \\
\midrule
\rowcolor{black!6}SPAI~\cite{karageorgiou2025spai} & 84.5 & 82.6 & 86.2 & 83.4 & 68.2 & 76.3 &  & 84.9 & 84.0 & 92.5 & 85.7 & 67.6 & 76.8 \\
\rowcolor{black!6}B-Free~\cite{guillaro2025bfree} & 98.8 & 94.2 & \textbf{99.6} & 96.4 & 68.1 & 91.5 &  & 99.1 & 95.5 & \textbf{99.8} & 97.4 & 73.5 & 92.2 \\
\rowcolor{black!6}Comm.\ Forensics~\cite{park2025commfor} & \textbf{99.9} & \textbf{97.8} & 99.3 & \textbf{98.4} & \textbf{76.6} & \textbf{95.0} &  & \textbf{99.9} & \textbf{98.0} & 99.6 & \textbf{98.7} & \textbf{79.9} & \textbf{95.4} \\
\bottomrule
\end{tabular}%
  \end{adjustbox}
\end{table*}

\begin{table*}[ht]
  \centering
  \caption{\textbf{Local edits, per subset.} SP: the regenerated region is spliced into the original photograph; FR: the whole image is passed through the autoencoder of the generator. Real images of TGIF2-FLUX: the photographs of $\mathcal D_{\mathrm{eval}}$. The False-Positive Rate is the same in every column of a benchmark, whose subsets share the real images. Values are in \%. Training-free detectors in black, with the best in \best{bold} and the second best \second{underlined}; supervised detectors on a grey background, with the best in \textbf{bold}.}
  \label{tab:det_edits}
  \scriptsize
  \setlength{\tabcolsep}{3pt}
  \begin{adjustbox}{max width=\linewidth}
\begin{tabular}{l*{16}{c}}
\toprule
 & \multicolumn{3}{c}{\emph{B-Free}} & \multicolumn{5}{c}{\emph{TGIF}} & \multicolumn{8}{c}{\emph{TGIF2-FLUX}} \\
\cmidrule(lr){2-4}\cmidrule(lr){5-9}\cmidrule(lr){10-17}
Method & \rot{FLUX} & \rot{SD 3 Large} & \rot{\textbf{Mean (2)}} & \rot{Photoshop, SP} & \rot{SD 2, SP} & \rot{SD 2, FR} & \rot{SD-XL, FR} & \rot{\textbf{Mean (4)}} & \rot{FLUX.1 dev, SP} & \rot{FLUX.1 dev, FR} & \rot{FLUX.1 Fill, SP} & \rot{FLUX.1 Fill, FR} & \rot{FLUX.1 schnell, SP} & \rot{FLUX.1 schnell, FR} & \rot{\texttt{orig-flux}} & \rot{\textbf{Mean (7)}} \\
\midrule
\multicolumn{17}{l}{\emph{TPR at $\alpha=0.05$}} \\
\midrule
\rowcolor{nfpblue!6}\methodname (ours) & \best{37.8} & \second{6.8} & \best{22.3} & \second{3.2} & \second{3.6} & \second{35.8} & \best{14.6} & \second{14.3} & \second{3.0} & \best{11.4} & \second{2.4} & \best{12.2} & 2.4 & \second{10.4} & \second{4.2} & \second{6.6} \\
\midrule
AEROBLADE~\cite{ricker2024aeroblade} & \second{18.6} & \best{7.2} & \second{12.9} & \best{4.4} & \best{4.2} & \best{90.0} & 1.6 & \best{25.1} & \best{7.6} & \second{10.0} & \best{9.0} & \second{5.8} & \best{7.8} & \best{11.0} & \best{9.2} & \best{8.6} \\
RIGID~\cite{he2024rigid} & 3.0 & 0.8 & 1.9 & 0.0 & 1.2 & 2.2 & 1.0 & 1.1 & 0.2 & 0.4 & 0.2 & 0.0 & 0.4 & 0.2 & 0.2 & 0.2 \\
WaRPAD~\cite{choi2025warpad} & 1.8 & 4.8 & 3.3 & 1.0 & 0.8 & 5.6 & \second{14.0} & 5.3 & 0.0 & 3.2 & 1.8 & 2.3 & 0.0 & 3.4 & 1.4 & 1.7 \\
FSD~\cite{nguyen2025fsd} & 0.0 & 0.0 & 0.0 & 0.0 & 0.0 & 8.3 & 0.0 & 2.1 & 0.0 & 0.0 & 0.0 & 0.0 & \second{6.7} & 0.0 & 0.0 & 1.0 \\
RealStats~\cite{zisman2026realstats} & 1.4 & 0.8 & 1.1 & 0.8 & 1.2 & 0.0 & 0.2 & 0.5 & 1.6 & 1.8 & \second{2.4} & 2.1 & 1.2 & 1.2 & 2.0 & 1.8 \\
\midrule
\rowcolor{black!6}SPAI~\cite{karageorgiou2025spai} & 39.4 & 51.2 & 45.3 & 7.2 & 13.8 & 69.6 & 46.6 & 34.3 & 5.4 & 14.4 & 4.2 & 19.2 & 5.4 & 15.8 & 0.8 & 9.3 \\
\rowcolor{black!6}B-Free~\cite{guillaro2025bfree} & 89.8 & \textbf{99.0} & \textbf{94.4} & \textbf{38.6} & \textbf{66.0} & \textbf{100.0} & \textbf{99.8} & \textbf{76.1} & \textbf{25.4} & \textbf{32.2} & \textbf{22.2} & \textbf{34.3} & \textbf{15.8} & \textbf{26.8} & \textbf{1.0} & \textbf{22.5} \\
\rowcolor{black!6}Comm.\ Forensics~\cite{park2025commfor} & \textbf{91.6} & 95.2 & 93.4 & 3.8 & 11.2 & 99.6 & 93.4 & 52.0 & 4.4 & 14.8 & 3.6 & 20.7 & 3.4 & 16.6 & 0.4 & 9.1 \\
\midrule
\multicolumn{17}{l}{\emph{FPR at $\alpha=0.05$}} \\
\midrule
\rowcolor{nfpblue!6}\methodname (ours) & 2.0 & 2.0 & 2.0 & 7.8 & 7.8 & 7.8 & 7.8 & 7.8 & 6.7 & 6.7 & 6.7 & 6.7 & 6.7 & 6.7 & 6.7 & 6.7 \\
\midrule
AEROBLADE~\cite{ricker2024aeroblade} & 5.2 & 5.2 & 5.2 & 2.8 & 2.8 & 2.8 & 2.8 & 2.8 & 6.5 & 6.5 & 6.5 & 6.5 & 6.5 & 6.5 & 6.5 & 6.5 \\
RIGID~\cite{he2024rigid} & 2.6 & 2.6 & 2.6 & 0.8 & 0.8 & 0.8 & 0.8 & 0.8 & \second{4.5} & \second{4.5} & \second{4.5} & \second{4.5} & \second{4.5} & \second{4.5} & \second{4.5} & \second{4.5} \\
WaRPAD~\cite{choi2025warpad} & 2.2 & 2.2 & 2.2 & \best{0.0} & \best{0.0} & \best{0.0} & \best{0.0} & \best{0.0} & \best{4.0} & \best{4.0} & \best{4.0} & \best{4.0} & \best{4.0} & \best{4.0} & \best{4.0} & \best{4.0} \\
FSD~\cite{nguyen2025fsd} & \second{1.5} & \second{1.5} & \second{1.5} & 1.5 & 1.5 & 1.5 & 1.5 & 1.5 & \second{4.5} & \second{4.5} & \second{4.5} & \second{4.5} & \second{4.5} & \second{4.5} & \second{4.5} & \second{4.5} \\
RealStats~\cite{zisman2026realstats} & \best{0.8} & \best{0.8} & \best{0.8} & \second{0.4} & \second{0.4} & \second{0.4} & \second{0.4} & \second{0.4} & 5.0 & 5.0 & 5.0 & 5.0 & 5.0 & 5.0 & 5.0 & 5.0 \\
\midrule
\rowcolor{black!6}SPAI~\cite{karageorgiou2025spai} & \textbf{3.2} & \textbf{3.2} & \textbf{3.2} & 2.4 & 2.4 & 2.4 & 2.4 & 2.4 & 7.0 & 7.0 & 7.0 & 7.0 & 7.0 & 7.0 & 7.0 & 7.0 \\
\rowcolor{black!6}B-Free~\cite{guillaro2025bfree} & 7.4 & 7.4 & 7.4 & 2.4 & 2.4 & 2.4 & 2.4 & 2.4 & \textbf{4.7} & \textbf{4.7} & \textbf{4.7} & \textbf{4.7} & \textbf{4.7} & \textbf{4.7} & \textbf{4.7} & \textbf{4.7} \\
\rowcolor{black!6}Comm.\ Forensics~\cite{park2025commfor} & 5.0 & 5.0 & 5.0 & \textbf{0.0} & \textbf{0.0} & \textbf{0.0} & \textbf{0.0} & \textbf{0.0} & 5.6 & 5.6 & 5.6 & 5.6 & 5.6 & 5.6 & 5.6 & 5.6 \\
\midrule
\multicolumn{17}{l}{\emph{AUC}} \\
\midrule
\rowcolor{nfpblue!6}\methodname (ours) & \best{86.8} & \second{60.9} & \best{73.9} & 43.6 & 44.9 & 79.9 & 67.7 & 59.0 & \best{77.2} & \best{83.6} & \best{76.6} & \best{82.6} & \best{77.2} & \best{83.4} & \best{78.6} & \best{79.9} \\
\midrule
AEROBLADE~\cite{ricker2024aeroblade} & \second{68.9} & 58.5 & \second{63.7} & 50.4 & 52.0 & \best{99.0} & 60.8 & \second{65.6} & 50.6 & 53.7 & 49.3 & 47.7 & 50.0 & 53.1 & 50.5 & 50.7 \\
RIGID~\cite{he2024rigid} & 47.9 & 35.7 & 41.8 & 51.4 & \second{53.0} & 63.4 & 68.9 & 59.2 & 20.9 & 22.3 & 26.0 & 24.5 & 19.8 & 20.6 & 19.5 & 22.0 \\
WaRPAD~\cite{choi2025warpad} & 43.8 & \best{63.2} & 53.5 & \best{61.6} & \best{64.6} & \second{80.9} & \best{87.1} & \best{73.6} & \second{57.6} & \second{62.8} & \second{59.0} & \second{60.5} & \second{59.1} & \second{63.4} & \second{53.4} & \second{59.4} \\
FSD~\cite{nguyen2025fsd} & 24.1 & 48.4 & 36.2 & \second{53.1} & 49.1 & 51.0 & 30.0 & 45.8 & 37.3 & 19.1 & 35.4 & 25.1 & 38.1 & 21.6 & 31.0 & 29.7 \\
RealStats~\cite{zisman2026realstats} & 51.0 & 46.7 & 48.8 & 48.4 & 50.6 & 60.4 & \second{69.3} & 57.2 & 25.4 & 26.8 & 31.5 & 29.7 & 23.6 & 25.8 & 24.7 & 26.8 \\
\midrule
\rowcolor{black!6}SPAI~\cite{karageorgiou2025spai} & 84.7 & 90.8 & 87.7 & 59.7 & 67.3 & 94.3 & 90.6 & 78.0 & 39.9 & 62.1 & 42.4 & \textbf{69.4} & 40.2 & 62.1 & 30.1 & 49.5 \\
\rowcolor{black!6}B-Free~\cite{guillaro2025bfree} & 96.7 & \textbf{99.7} & \textbf{98.2} & \textbf{73.7} & \textbf{85.7} & \textbf{100.0} & \textbf{100.0} & \textbf{89.9} & \textbf{52.0} & 66.8 & \textbf{53.4} & 67.4 & \textbf{49.2} & 65.7 & 21.9 & \textbf{53.8} \\
\rowcolor{black!6}Comm.\ Forensics~\cite{park2025commfor} & \textbf{97.7} & 98.7 & \textbf{98.2} & 63.7 & 69.1 & \textbf{100.0} & 99.9 & 83.2 & 44.2 & \textbf{66.9} & 43.7 & 68.6 & 45.9 & \textbf{68.4} & \textbf{32.8} & 52.9 \\
\midrule
\multicolumn{17}{l}{\emph{AP}} \\
\midrule
\rowcolor{nfpblue!6}\methodname (ours) & \best{86.5} & \second{59.4} & \best{73.0} & 44.2 & 45.1 & 79.4 & 64.9 & 58.4 & \best{62.7} & \best{71.9} & \best{62.2} & \best{70.4} & \best{62.7} & \best{71.4} & \best{64.3} & \best{66.5} \\
\midrule
AEROBLADE~\cite{ricker2024aeroblade} & \second{67.4} & 56.3 & \second{61.8} & 50.9 & 52.1 & \best{99.0} & 53.2 & \second{63.8} & 48.8 & 50.7 & 48.6 & 44.8 & 48.3 & 50.2 & 48.4 & 48.5 \\
RIGID~\cite{he2024rigid} & 48.7 & 40.6 & 44.7 & \second{51.6} & \second{55.0} & 63.4 & \second{66.1} & 59.0 & 32.4 & 32.8 & 33.9 & 32.1 & 32.1 & 32.3 & 32.1 & 32.5 \\
WaRPAD~\cite{choi2025warpad} & 46.2 & \best{59.7} & 53.0 & \best{60.4} & \best{62.3} & \second{80.5} & \best{87.8} & \best{72.7} & \second{50.2} & \second{56.8} & \second{52.3} & \second{53.3} & \second{51.2} & \second{57.1} & \second{48.6} & \second{52.8} \\
FSD~\cite{nguyen2025fsd} & 15.4 & 22.3 & 18.9 & 27.4 & 24.7 & 30.6 & 16.1 & 24.7 & 22.2 & 17.9 & 22.0 & 17.0 & 24.5 & 18.2 & 20.5 & 20.3 \\
RealStats~\cite{zisman2026realstats} & 50.3 & 46.5 & 48.4 & 49.0 & 51.7 & 57.9 & 63.4 & 55.5 & 34.4 & 34.9 & 37.7 & 34.9 & 33.6 & 34.5 & 34.5 & 34.9 \\
\midrule
\rowcolor{black!6}SPAI~\cite{karageorgiou2025spai} & 84.6 & 90.2 & 87.4 & 59.7 & 68.1 & 94.8 & 90.7 & 78.3 & 41.4 & 59.0 & 42.6 & 63.6 & 41.7 & 59.1 & 35.3 & 49.0 \\
\rowcolor{black!6}B-Free~\cite{guillaro2025bfree} & 97.3 & \textbf{99.7} & 98.5 & \textbf{79.3} & \textbf{90.0} & \textbf{100.0} & \textbf{100.0} & \textbf{92.3} & \textbf{61.4} & \textbf{71.5} & \textbf{60.2} & \textbf{70.7} & \textbf{56.0} & \textbf{69.3} & 33.0 & \textbf{60.3} \\
\rowcolor{black!6}Comm.\ Forensics~\cite{park2025commfor} & \textbf{98.2} & 99.0 & \textbf{98.6} & 66.0 & 72.4 & \textbf{100.0} & 99.9 & 84.6 & 43.2 & 62.8 & 43.1 & 65.0 & 43.7 & 63.9 & \textbf{36.4} & 51.2 \\
\bottomrule
\end{tabular}%
  \end{adjustbox}
\end{table*}

\begin{table*}[ht]
  \centering
  \caption{\textbf{GenImage, per generator.} Tiles of $512$, $256$ or $128$\,px according to the short side of the image.  Values are in \%. Training-free detectors in black, with the best in \best{bold} and the second best \second{underlined}; supervised detectors on a grey background, with the best in \textbf{bold}.}
  \label{tab:det_genimage}
  \scriptsize
  \setlength{\tabcolsep}{3pt}
  \begin{adjustbox}{max width=\linewidth}
\begin{tabular}{l*{9}{c}}
\toprule
Method & \rot{ADM} & \rot{BigGAN} & \rot{GLIDE} & \rot{Midjourney} & \rot{SD 1.5} & \rot{VQDM} & \rot{Wukong} & \rot{\textbf{Mean (7)}} & \rot{FPR} \\
\midrule
\multicolumn{10}{l}{\emph{TPR at $\alpha=0.05$ (last column: FPR on the real images)}} \\
\midrule
\rowcolor{nfpblue!6}\methodname (ours) & \best{83.0} & \second{35.6} & 39.4 & \second{57.2} & \second{72.4} & \second{41.8} & \second{71.6} & \best{57.3} & 9.4 \\
\midrule
AEROBLADE~\cite{ricker2024aeroblade} & 18.8 & 4.4 & \best{65.8} & \best{90.6} & \best{80.2} & 7.0 & \best{86.0} & \second{50.4} & 1.5 \\
RIGID~\cite{he2024rigid} & 3.4 & 20.2 & 19.0 & 0.8 & 0.4 & 12.0 & 0.6 & 8.1 & \best{0.1} \\
WaRPAD~\cite{choi2025warpad} & \second{42.2} & \best{98.0} & \second{65.2} & 2.0 & 9.6 & \best{45.0} & 8.4 & 38.6 & 1.9 \\
FSD~\cite{nguyen2025fsd} & 1.0 & -- & 8.0 & 10.0 & 19.0 & 1.0 & 10.0 & 8.2 & \second{1.0} \\
RealStats~\cite{zisman2026realstats} & 3.6 & 29.4 & 4.4 & 0.0 & 0.0 & 2.4 & 0.0 & 5.7 & \best{0.1} \\
\midrule
\rowcolor{black!6}SPAI~\cite{karageorgiou2025spai} & 19.2 & -- & 59.6 & 39.4 & 98.2 & 68.0 & 94.0 & 63.1 & 1.9 \\
\rowcolor{black!6}B-Free~\cite{guillaro2025bfree} & 52.4 & 27.4 & 61.8 & 85.0 & \textbf{100.0} & 74.4 & \textbf{99.8} & 71.5 & 2.1 \\
\rowcolor{black!6}Comm.\ Forensics~\cite{park2025commfor} & \textbf{90.2} & \textbf{82.6} & \textbf{99.8} & \textbf{96.2} & \textbf{100.0} & \textbf{100.0} & \textbf{99.8} & \textbf{95.5} & \textbf{1.4} \\
\midrule
\multicolumn{10}{l}{\emph{AUC}} \\
\midrule
\rowcolor{nfpblue!6}\methodname (ours) & \best{93.7} & 67.0 & 73.3 & \second{87.4} & \second{92.2} & 74.3 & \second{91.2} & \second{82.7} &  \\
\midrule
AEROBLADE~\cite{ricker2024aeroblade} & 72.8 & 51.2 & \best{96.5} & \best{99.3} & \best{99.0} & 60.2 & \best{99.1} & 82.6 &  \\
RIGID~\cite{he2024rigid} & 89.7 & 97.0 & \second{95.9} & 77.6 & 70.7 & \best{94.2} & 74.9 & \best{85.7} &  \\
WaRPAD~\cite{choi2025warpad} & \second{92.1} & \best{99.3} & 95.6 & 42.3 & 70.6 & \second{91.9} & 64.0 & 79.4 &  \\
FSD~\cite{nguyen2025fsd} & 50.1 & -- & 76.4 & 55.9 & 67.2 & 36.1 & 43.2 & 54.8 &  \\
RealStats~\cite{zisman2026realstats} & 84.5 & \second{97.3} & 91.9 & 46.9 & 31.4 & 86.3 & 29.2 & 66.8 &  \\
\midrule
\rowcolor{black!6}SPAI~\cite{karageorgiou2025spai} & 83.1 & -- & 95.5 & 93.1 & 99.3 & 96.5 & 99.1 & 94.4 &  \\
\rowcolor{black!6}B-Free~\cite{guillaro2025bfree} & 91.1 & 91.9 & 93.7 & 97.9 & \textbf{100.0} & 96.3 & \textbf{100.0} & 95.8 &  \\
\rowcolor{black!6}Comm.\ Forensics~\cite{park2025commfor} & \textbf{99.2} & \textbf{98.7} & \textbf{100.0} & \textbf{99.8} & \textbf{100.0} & \textbf{100.0} & \textbf{100.0} & \textbf{99.7} &  \\
\midrule
\multicolumn{10}{l}{\emph{AP}} \\
\midrule
\rowcolor{nfpblue!6}\methodname (ours) & \best{78.7} & 29.5 & 35.7 & 52.0 & 67.0 & 36.2 & \second{62.8} & 51.7 &  \\
\midrule
AEROBLADE~\cite{ricker2024aeroblade} & 39.6 & 16.3 & \best{84.3} & \best{94.5} & \best{90.1} & 22.6 & \best{91.2} & \best{62.7} &  \\
RIGID~\cite{he2024rigid} & 61.2 & 85.1 & 80.9 & 29.7 & 23.6 & \best{75.1} & 27.6 & 54.7 &  \\
WaRPAD~\cite{choi2025warpad} & \second{65.1} & \best{98.6} & \second{81.6} & 11.5 & 27.9 & \second{69.0} & 22.5 & 53.7 &  \\
FSD~\cite{nguyen2025fsd} & 50.6 & -- & 75.0 & \second{62.5} & \second{71.8} & 41.5 & 55.3 & \second{59.5} &  \\
RealStats~\cite{zisman2026realstats} & 50.3 & \second{86.5} & 62.2 & 11.2 & 8.7 & 48.9 & 8.4 & 39.4 &  \\
\midrule
\rowcolor{black!6}SPAI~\cite{karageorgiou2025spai} & 42.8 & -- & 76.9 & 66.4 & 92.7 & 81.4 & 91.5 & 75.3 &  \\
\rowcolor{black!6}B-Free~\cite{guillaro2025bfree} & 71.6 & 58.3 & 78.6 & 93.2 & 99.9 & 86.8 & 99.9 & 84.0 &  \\
\rowcolor{black!6}Comm.\ Forensics~\cite{park2025commfor} & \textbf{96.5} & \textbf{93.5} & \textbf{99.9} & \textbf{98.9} & \textbf{100.0} & \textbf{100.0} & \textbf{100.0} & \textbf{98.4} &  \\
\bottomrule
\end{tabular}%
  \end{adjustbox}
\end{table*}


\subsection{Efficiency Results}
\label{supp:cost}

This section details the cost of one decision reported in \cref{tab:speed}.
It covers three points.
The first is where the operations of \methodname go.
The second is how much of the detection time is spent reading the file.
The third is how cost and accuracy compare across detectors.
All the times are those of \cref{tab:speed}, measured on the same $64$ images.

\noindpar{Where the operations go.}
\methodname runs no network, so its operations are counted analytically.
We count every arithmetic operation of $SE$ and $PE$, which is an upper bound in the unit used for the networks.
One tile of $T=512$\,px costs $17.4$ million operations.
Of these, $11.2$ million are for $SE$ (noise level $e_{t,0}$, residual field $\uu_0$ and quadtree) and $6.2$ million for $PE$.
The eight tiles of the largest reading give $0.139$ GFLOPs, as shown in \cref{tab:speed}.
The operations that are run once per image are negligible.
The quantile used to clip the phase residual adds $4$ million operations ($0.143$ GFLOPs in total), and the calibration is about $64$.
For the baselines, \cref{tab:cost_detail} reports the kind of operation that dominates the count.
AEROBLADE spends $96\%$ of its operations in the convolutions of the autoencoders it reconstructs the image with.
The detectors built on a vision transformer spend their time in its linear layers ($96\%$ for RIGID, $96\%$ for WaRPAD).

\noindpar{Reading the file against computing.}
Detection time includes reading and decoding the file, which no detector can avoid.
The difference between detection and inference time is between $18.8$ and $22.0$\,ms for the detectors that take less than $60$\,ms (\cref{tab:cost_detail}).
For \methodname, the computation is only $13\%$ of the detection time on a GPU ($3.3$ of $25.3$\,ms).
Most of the time of one decision is therefore spent decoding the image.
For the detectors built on large networks, the opposite holds.
The computation is $87\%$ of the detection time for WaRPAD and $95\%$ for AEROBLADE.

\begin{figure}[ht]
  \centering
  \includegraphics[width=\linewidth]{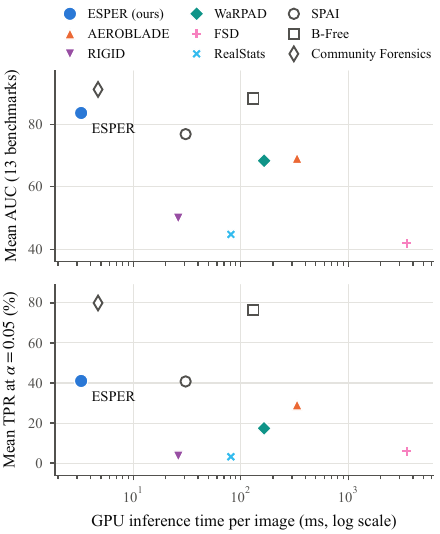}
  \caption{\textbf{Cost against accuracy.}
  GPU inference time per image (\cref{tab:speed}) against the mean AUC (top) and the mean TPR at $\alpha=0.05$ (bottom) over the thirteen benchmarks.
  Filled markers are training-free detectors.
  Empty markers are supervised detectors.}
  \label{fig:cost_tradeoff}
\end{figure}

\noindpar{Cost against accuracy.}
\cref{fig:cost_tradeoff} places every detector by its GPU inference time and by its mean AUC and mean TPR over the thirteen benchmarks (\cref{tab:tprfpr,tab:main}).
Among the training-free detectors, \methodname is both the fastest and the most accurate, and no other training-free detector is better on either axis.
The supervised Community Forensics has a similar cost ($4.7$\,ms) and a higher mean AUC ($91.1$ against $83.6$).
However, it needs generated images to be trained, and its mean FPR at $\alpha=0.05$ is above the level (\cref{tab:tprfpr}).

\begin{table}[ht]
  \centering
  \caption{\textbf{Details of the cost per image.}
  GFLOPs are those of \cref{tab:speed}, with the kind of operation that takes the largest share.
  Read is the GPU detection time minus the inference time (ms), that is, the time to read and decode the file and to prepare the input.
  Comp.\ is the share of the GPU detection time spent computing (\%).
  The last two columns report the inference time per megapixel (MP) read (ms).
  Supervised detectors are on a grey background.}
  \label{tab:cost_detail}
  \footnotesize
  \setlength{\tabcolsep}{3pt}
  \begin{adjustbox}{max width=\columnwidth}
\begin{tabular}{lrlrrrr}
\toprule
 & & & & & \multicolumn{2}{c}{\emph{ms per MP}} \\
\cmidrule(lr){6-7}
Method & GFLOPs & Largest share & Read & Comp. & GPU & CPU \\
\midrule
\rowcolor{nfpblue!6}\methodname (ours) & 0.139 & $SE$ (64\%) & 22.0 & 13 & 3.1 & 37.6 \\
\midrule
AEROBLADE~\cite{ricker2024aeroblade} & 11{,}206 & convolutions (96\%) & 18.1 & 95 & 1{,}275 & 56{,}323 \\
RIGID~\cite{he2024rigid} & 324 & linear layers (96\%) & 19.1 & 58 & 100 & 1{,}286 \\
WaRPAD~\cite{choi2025warpad} & 5{,}185 & linear layers (96\%) & 24.7 & 87 & 629 & 19{,}858 \\
FSD~\cite{nguyen2025fsd} & 2{,}538 & matrix products (100\%) & 28.4 & 99 & 13{,}397 & 25{,}679 \\
RealStats~\cite{zisman2026realstats} & 648 & linear layers (96\%) & 19.2 & 81 & 309 & 2{,}787 \\
\midrule
\rowcolor{black!6}SPAI~\cite{karageorgiou2025spai} & 525 & linear layers (96\%) & 18.8 & 62 & 117 & 2{,}122 \\
\rowcolor{black!6}B-Free~\cite{guillaro2025bfree} & 1{,}418 & linear layers (78\%) & 18.2 & 88 & 500 & 8{,}699 \\
\rowcolor{black!6}Comm.\ Forensics~\cite{park2025commfor} & 31.0 & linear layers (79\%) & 19.1 & 20 & 17.9 & 144 \\
\bottomrule
\end{tabular}%
  \end{adjustbox}
\end{table}

\subsection{Sensitivity to the Draw of the Calibration Photographs}
\label{supp:seeds}

The decision of \methodname relies on the rank of $s$ against the photographs of $\mathcal D_{\mathrm{cal}}$ (\cref{sec:calibration}), so it depends on which photographs are in this set.
This section measures how much the results of \cref{tab:tprfpr} and \cref{tab:main} change when the set varies.
To this end, the photographs that are not in $\mathcal D_{\mathrm{eval}}$ are pooled and split again at random into $\mathcal D_{\mathrm{ref}}$ and $\mathcal D_{\mathrm{cal}}$, with the same number of photographs per source in $\mathcal D_{\mathrm{cal}}$.
We consider six different splits, with $540$ photographs in $\mathcal D_{\mathrm{cal}}$ each, where the first resampling is the split of \cref{supp:splits} used in the main paper.
For each resampling, the reference statistics are estimated again, and the calibration follows \cref{tab:tprfpr}; that is, the photographs of $\mathcal D_{\mathrm{cal}}$ receive the resolution, format, and compression quality of the real images of each benchmark.
Since $\mathcal D_{\mathrm{eval}}$ and the images of the benchmarks are the same in every draw, the columns are comparable.
The baselines are not included, since the aim of this section is to measure how much the results of \methodname depend on the split of $\mathcal D$ into $\mathcal D_{\mathrm{ref}}$ and $\mathcal D_{\mathrm{cal}}$.

\noindpar{AUC and AP scores}
The AUC and the AP do not depend on $\alpha$, and they change little between draws.
As shown in \cref{tab:seeds_auc}, over the six draws, the standard deviation is at most $0.1$ for the AUC and $0.5$ for the AP on every benchmark.

\noindpar{Decision at level $\alpha$.}
\cref{tab:seeds_draws} reports the TPR and the FPR at $\alpha=0.05$ for each draw, while 
The mean TPR over the thirteen benchmarks is between $39.0\%$ and $41.0\%$ (mean and std $39.8\pm0.8$), and the mean FPR is between $4.5\%$ and $4.9\%$ (mean and std $4.7\pm0.1$).
Indeed, the level $\alpha$ holds on average over the draws of $\mathcal D_{\mathrm{cal}}$ (\cref{sec:calibration}), and not for each of them.

\begin{table*}[ht]
  \centering
  \caption{\textbf{\methodname at $\alpha=0.05$ for six draws of $\mathcal D_{\mathrm{cal}}$.}
  The calibration is as in \cref{tab:tprfpr}, and the first draw is the one reported there.
  $\mathcal D_{\mathrm{eval}}$ and the images of the benchmarks are the same in every draw.
  The FPR is the rate observed on the real images of each benchmark.
  The benchmarks are in the order of \cref{tab:tprfpr}, with abbreviated names.
  Values are in \%.}
  \label{tab:seeds_draws}
  \scriptsize
  \setlength{\tabcolsep}{3.5pt}
  \begin{adjustbox}{max width=\linewidth}
\begin{tabular}{lccccccccccccc c}
\toprule
Draw & AERO & PG & Core & CommFor & DMimg & OF-core & WildRF & OF-Reddit & SocialRF & B-Free & TGIF & TGIF2 & GenImg & \textbf{Mean} \\
\midrule
\multicolumn{15}{l}{\emph{TPR at $\alpha=0.05$}} \\
\midrule
1 & 79.1 & 83.4 & 22.9 & 55.5 & 32.7 & 79.8 & 46.8 & 17.5 & 15.3 & 22.3 & 14.3 & 6.6 & 57.3 & 41.0 \\
2 & 75.6 & 79.4 & 9.6 & 53.9 & 19.4 & 79.8 & 51.8 & 20.4 & 17.3 & 22.2 & 14.8 & 1.9 & 60.5 & 39.0 \\
3 & 78.1 & 81.8 & 13.0 & 51.4 & 22.8 & 80.1 & 48.1 & 21.8 & 16.7 & 28.1 & 15.2 & 3.1 & 59.0 & 39.9 \\
4 & 75.7 & 79.4 & 9.6 & 55.0 & 19.3 & 80.5 & 47.5 & 21.9 & 17.6 & 27.4 & 15.4 & 1.9 & 56.7 & 39.1 \\
5 & 74.5 & 78.4 & 9.8 & 56.1 & 19.5 & 79.7 & 49.3 & 20.8 & 17.5 & 29.0 & 15.5 & 2.1 & 58.0 & 39.2 \\
6 & 79.6 & 83.8 & 13.7 & 55.0 & 23.7 & 83.4 & 46.8 & 23.8 & 16.0 & 23.3 & 13.9 & 3.4 & 57.7 & 40.3 \\
\midrule
\rowcolor{nfpblue!6}Mean & 77.1 & 81.0 & 13.1 & 54.5 & 22.9 & 80.6 & 48.4 & 21.0 & 16.7 & 25.4 & 14.9 & 3.2 & 58.2 & \textbf{39.8} \\
\rowcolor{nfpblue!6}Std. & 2.1 & 2.3 & 5.1 & 1.7 & 5.2 & 1.4 & 1.9 & 2.1 & 0.9 & 3.1 & 0.6 & 1.8 & 1.4 & 0.8 \\
\midrule
\multicolumn{15}{l}{\emph{FPR at $\alpha=0.05$}} \\
\midrule
1 & 0.2 & 0.2 & 6.7 & 5.2 & 6.7 & 5.3 & 9.6 & 1.1 & 2.8 & 2.0 & 7.8 & 6.7 & 9.4 & 4.9 \\
2 & 0.2 & 0.2 & 3.6 & 5.0 & 3.6 & 5.3 & 12.4 & 1.4 & 3.4 & 2.0 & 8.4 & 3.6 & 10.3 & 4.6 \\
3 & 0.2 & 0.2 & 4.5 & 4.2 & 4.5 & 5.6 & 10.5 & 1.5 & 3.2 & 4.8 & 8.8 & 4.5 & 9.6 & 4.8 \\
4 & 0.2 & 0.2 & 3.4 & 5.2 & 3.4 & 5.7 & 10.0 & 1.6 & 3.5 & 4.2 & 9.0 & 3.4 & 8.6 & 4.5 \\
5 & 0.2 & 0.2 & 3.8 & 5.4 & 3.8 & 5.2 & 11.0 & 1.5 & 3.5 & 5.0 & 8.4 & 3.8 & 9.6 & 4.7 \\
6 & 0.2 & 0.2 & 4.7 & 5.1 & 4.7 & 8.0 & 9.4 & 1.9 & 2.8 & 2.0 & 7.8 & 4.7 & 9.6 & 4.7 \\
\midrule
\rowcolor{nfpblue!6}Mean & 0.2 & 0.2 & 4.4 & 5.0 & 4.4 & 5.8 & 10.5 & 1.5 & 3.2 & 3.3 & 8.4 & 4.4 & 9.5 & \textbf{4.7} \\
\rowcolor{nfpblue!6}Std. & 0.0 & 0.0 & 1.2 & 0.4 & 1.2 & 1.1 & 1.1 & 0.3 & 0.3 & 1.5 & 0.5 & 1.2 & 0.6 & 0.1 \\
\bottomrule
\end{tabular}%
  \end{adjustbox}
\end{table*}

\begin{table*}[ht]
  \centering
  \caption{\textbf{AUC and AP of \methodname for six draws of $\mathcal D_{\mathrm{cal}}$.}
  The draws are the same as in \cref{tab:seeds_draws}.
  The AUC and the AP do not depend on the threshold, so they change only through the reference statistics, which are estimated again in each draw.
  Values are in \%, with the standard deviation reported with two decimals.}
  \label{tab:seeds_auc}
  \scriptsize
  \setlength{\tabcolsep}{3.5pt}
  \begin{adjustbox}{max width=\linewidth}
\begin{tabular}{lccccccccccccc c}
\toprule
Draw & AERO & PG & Core & CommFor & DMimg & OF-core & WildRF & OF-Reddit & SocialRF & B-Free & TGIF & TGIF2 & GenImg & \textbf{Mean} \\
\midrule
\multicolumn{15}{l}{\emph{AUC}} \\
\midrule
1 & 99.8 & 99.9 & 87.1 & 91.9 & 89.2 & 92.8 & 79.5 & 81.9 & 68.6 & 73.9 & 59.1 & 79.8 & 82.5 & 83.5 \\
2 & 99.8 & 99.9 & 87.0 & 91.9 & 89.1 & 92.8 & 79.6 & 81.9 & 68.5 & 73.9 & 59.1 & 79.7 & 82.7 & 83.5 \\
3 & 99.8 & 99.9 & 87.1 & 91.9 & 89.1 & 92.7 & 79.5 & 81.9 & 68.6 & 74.0 & 59.1 & 79.8 & 82.8 & 83.6 \\
4 & 99.8 & 99.9 & 87.0 & 91.9 & 89.0 & 92.8 & 79.6 & 81.9 & 68.6 & 73.9 & 59.1 & 79.7 & 82.8 & 83.5 \\
5 & 99.8 & 99.9 & 86.9 & 92.0 & 88.9 & 92.8 & 79.5 & 81.9 & 68.5 & 73.9 & 59.1 & 79.6 & 82.7 & 83.5 \\
6 & 99.8 & 99.9 & 87.1 & 91.9 & 89.1 & 92.7 & 79.5 & 81.9 & 68.6 & 73.9 & 59.1 & 79.7 & 82.5 & 83.5 \\
\midrule
\rowcolor{nfpblue!6}Mean & 99.8 & 99.9 & 87.1 & 91.9 & 89.1 & 92.8 & 79.6 & 81.9 & 68.6 & 73.9 & 59.1 & 79.7 & 82.7 & \textbf{83.5} \\
\rowcolor{nfpblue!6}Std. & 0.01 & 0.00 & 0.08 & 0.03 & 0.10 & 0.02 & 0.03 & 0.02 & 0.03 & 0.04 & 0.02 & 0.06 & 0.13 & 0.02 \\
\midrule
\multicolumn{15}{l}{\emph{AP}} \\
\midrule
1 & 99.9 & 99.8 & 76.6 & 73.4 & 68.4 & 80.1 & 81.9 & 81.7 & 69.4 & 73.1 & 58.5 & 66.2 & 50.1 & 75.3 \\
2 & 99.8 & 99.8 & 76.4 & 73.3 & 68.3 & 80.1 & 81.9 & 81.7 & 69.4 & 73.2 & 58.5 & 66.0 & 51.2 & 75.4 \\
3 & 99.9 & 99.8 & 76.6 & 73.6 & 68.3 & 80.1 & 81.9 & 81.8 & 69.4 & 73.2 & 58.5 & 66.2 & 50.9 & 75.4 \\
4 & 99.8 & 99.8 & 76.3 & 73.6 & 68.0 & 80.2 & 82.0 & 81.8 & 69.4 & 73.2 & 58.5 & 66.0 & 50.6 & 75.3 \\
5 & 99.8 & 99.8 & 75.9 & 73.9 & 67.5 & 80.1 & 81.8 & 81.7 & 69.3 & 73.3 & 58.6 & 65.8 & 50.1 & 75.2 \\
6 & 99.9 & 99.8 & 76.5 & 73.6 & 68.2 & 80.2 & 81.9 & 81.8 & 69.4 & 73.2 & 58.5 & 66.2 & 50.2 & 75.3 \\
\midrule
\rowcolor{nfpblue!6}Mean & 99.9 & 99.8 & 76.4 & 73.6 & 68.1 & 80.1 & 81.9 & 81.7 & 69.4 & 73.2 & 58.5 & 66.1 & 50.5 & \textbf{75.3} \\
\rowcolor{nfpblue!6}Std. & 0.01 & 0.01 & 0.25 & 0.20 & 0.32 & 0.06 & 0.04 & 0.01 & 0.03 & 0.05 & 0.05 & 0.15 & 0.48 & 0.06 \\
\bottomrule
\end{tabular}%
  \end{adjustbox}
\end{table*}

\noindpar{Calibration without the benchmark metadata.}
In the ideal case, the photographs of $\mathcal D_{\mathrm{cal}}$ are exchangeable with the real images met at test time, and the guarantee of \cref{sec:calibration} then gives an FPR equal to the level $\alpha$.
In practice, the real images of most benchmarks were downscaled or compressed, which changes the noise residual of a photograph, and hence the distribution of $s$, so that the photographs of $\mathcal D_{\mathrm{cal}}$ as they are stored are not exchangeable with them.
For this reason, in \cref{tab:tprfpr} the photographs of $\mathcal D_{\mathrm{cal}}$ receive the resolution, format, and compression quality of the real images of each benchmark before they are ranked.
\cref{tab:seeds_clean} compares these results with those obtained on the same split when this step is removed.
In addition to the level $\alpha=0.05$ used in the main paper, the table also reports the results at $\alpha=0.01$ and $\alpha=0.10$, in order to show that the same behaviour holds at different levels.
With the matching, the mean FPR over the thirteen benchmarks is $0.7\%$, $4.9\%$ and $10.1\%$ at $\alpha=0.01$, $0.05$ and $0.10$, respectively, that is, close to the level that the test declares.
Without the matching, instead, it drops to $0.2\%$, $2.7\%$ and $7.4\%$, while the mean TPR drops from $19.2\%$, $41.0\%$ and $55.1\%$ to $4.0\%$, $21.8\%$ and $41.7\%$.
The test thus becomes conservative on average, since fewer real images are reported as generated and the generated images are detected less often.
The effect, however, is not the same on every benchmark, as at $\alpha=0.10$ the FPR without the matching goes from $0.2\%$ on \ofs to $17.2\%$ on TGIF, so the level is missed in both directions.
The three benchmarks whose real images are the photographs of $\mathcal D_{\mathrm{eval}}$ (Core, DMimage and TGIF2-FLUX) are instead unchanged at every level, because their calibration photographs are not processed in either setting.
Therefore, the main paper reports the results with the calibration matched to each benchmark, as only in this case the observed FPR is close to $\alpha$ on average and the TPR is measured at the level that the test declares.
Finally, the matching uses only the resolution, format, and compression quality of the real images of a benchmark, and it uses no generated images.

\begin{table*}[ht]
  \centering
  \caption{\textbf{\methodname at $\alpha\in\{0.01,0.05,0.1\}$ with and without matching the calibration to the benchmark.}
  In the matched rows, the photographs of $\mathcal D_{\mathrm{cal}}$ receive the resolution, format, and compression quality of the real images of each benchmark, as in \cref{tab:tprfpr}.
  In the other rows, the photographs of $\mathcal D_{\mathrm{cal}}$ are ranked as they are stored.
  The split of $\mathcal D$ is the one of the main paper in all rows.
  The FPR is the rate observed on the real images of each benchmark.
  The benchmarks are in the order of \cref{tab:tprfpr}, with abbreviated names.
  Values are \%.}
  \label{tab:seeds_clean}
  \scriptsize
  \setlength{\tabcolsep}{3.5pt}
  \begin{adjustbox}{max width=\linewidth}
\begin{tabular}{llccccccccccccc c}
\toprule
Calibration & $\alpha$ & AERO & PG & Core & CommFor & DMimg & OF-core & WildRF & OF-Reddit & SocialRF & B-Free & TGIF & TGIF2 & GenImg & \textbf{Mean} \\
\midrule
\multicolumn{16}{l}{\emph{TPR}} \\
\midrule
\rowcolor{nfpblue!6}Matched & $0.01$ & 44.2 & 43.6 & 2.2 & 24.1 & 9.3 & 56.0 & 19.3 & 8.0 & 4.9 & 10.6 & 3.7 & 0.5 & 23.8 & \textbf{19.2} \\
\rowcolor{nfpblue!6}Matched (\cref{tab:tprfpr}) & $0.05$ & 79.1 & 83.4 & 22.9 & 55.5 & 32.7 & 79.8 & 46.8 & 17.5 & 15.3 & 22.3 & 14.3 & 6.6 & 57.3 & \textbf{41.0} \\
\rowcolor{nfpblue!6}Matched & $0.10$ & 99.1 & 99.8 & 48.8 & 67.5 & 55.1 & 87.9 & 64.1 & 27.5 & 21.8 & 32.9 & 21.4 & 20.3 & 69.9 & \textbf{55.1} \\
Not matched & $0.01$ & 6.1 & 6.2 & 2.2 & 8.4 & 9.3 & 2.7 & 2.3 & 0.9 & 1.2 & 1.1 & 1.5 & 0.5 & 9.6 & 4.0 \\
Not matched & $0.05$ & 34.2 & 32.8 & 22.9 & 36.8 & 32.7 & 18.0 & 14.9 & 9.2 & 12.9 & 14.5 & 12.0 & 6.6 & 36.6 & 21.8 \\
Not matched & $0.10$ & 59.5 & 61.6 & 48.8 & 58.1 & 55.1 & 39.1 & 29.8 & 20.8 & 27.1 & 36.3 & 28.8 & 20.3 & 56.9 & 41.7 \\
\midrule
\multicolumn{16}{l}{\emph{FPR}} \\
\midrule
\rowcolor{nfpblue!6}Matched & $0.01$ & 0.2 & 0.2 & 0.5 & 0.4 & 0.5 & 0.9 & 1.8 & 0.4 & 0.4 & 1.0 & 0.6 & 0.5 & 1.4 & \textbf{0.7} \\
\rowcolor{nfpblue!6}Matched (\cref{tab:tprfpr}) & $0.05$ & 0.2 & 0.2 & 6.7 & 5.2 & 6.7 & 5.3 & 9.6 & 1.1 & 2.8 & 2.0 & 7.8 & 6.7 & 9.4 & \textbf{4.9} \\
\rowcolor{nfpblue!6}Matched & $0.10$ & 0.4 & 0.4 & 13.0 & 9.5 & 13.0 & 14.3 & 21.9 & 2.6 & 6.1 & 6.8 & 13.0 & 13.0 & 17.1 & \textbf{10.1} \\
Not matched & $0.01$ & 0.0 & 0.0 & 0.5 & 0.0 & 0.5 & 0.0 & 0.0 & 0.1 & 0.0 & 0.0 & 0.0 & 0.5 & 0.4 & 0.2 \\
Not matched & $0.05$ & 0.0 & 0.0 & 6.7 & 1.4 & 6.7 & 0.0 & 0.9 & 0.4 & 1.6 & 1.6 & 6.4 & 6.7 & 3.2 & 2.7 \\
Not matched & $0.10$ & 0.2 & 0.2 & 13.0 & 6.3 & 13.0 & 0.2 & 3.9 & 1.5 & 8.5 & 10.0 & 17.2 & 13.0 & 9.3 & 7.4 \\
\bottomrule
\end{tabular}%
  \end{adjustbox}
\end{table*}

\subsection{Robustness and Attacks}
\label{supp:robust}

This section reports how \methodname and the baselines behave under processing and attacks.
We first apply benign processing to both real and generated images (\cref{tab:robust}), and we identify which component fails under it (\cref{tab:robustvariants}).
We then apply noise and white-box attacks to the generated images only (\cref{tab:attack,tab:attack_base}).

\noindpar{Benign processing.}
\cref{tab:robust} applies the same JPEG, WebP, downscaling, upscaling, and social-media processing to real and generated images.
\methodname keeps an AUC of $88.5$ at JPEG quality $95$, $78.0$ at quality $50$, and $73.3$ after a social-media chain, with an average of $79.0$ over the nine processed versions.
This is the best result among the training-free detectors in every column, against $63.7$ for WaRPAD and $59.9$ for AEROBLADE, and it is on par with the supervised SPAI ($78.9$).
Upscaling by $1.25$ raises the AUC to $92.0$, whereas downscaling by $0.5$ is the worst case ($63.6$).
The reason is that averaging neighbouring pixels removes both the independent noise of the blocks, which $SE$ reads, and the pattern of the colour filter array, which $PE$ reads.
Only the supervised B-Free and Community Forensics, which are trained with such processing as data augmentation, stay above $91$ in every column.

\begin{table*}[ht]
  \centering
  \caption{\textbf{Robustness to benign processing.}
  AUC (\%), averaged over the twelve Core generators, after the same processing is applied to real and generated images.
  Social is a chain of resizing, JPEG compression, and re-encoding.
  Avg.\ and Worst are taken over the nine processed columns.
  Training-free detectors are in black, with the best in \best{bold} and the second best \second{underlined}, while supervised detectors are in grey.
  $^\dagger$\,After downscaling, some images fall below $512$\,px.}
  \label{tab:robust}
  \footnotesize
  \setlength{\tabcolsep}{4.2pt}
  \begin{adjustbox}{max width=\linewidth}
\begin{tabular}{lcccccccccccc}
\toprule
 & & \multicolumn{4}{c}{\emph{JPEG quality}} & & \multicolumn{3}{c}{\emph{resize}} & & \multicolumn{2}{c}{\emph{processed}} \\
\cmidrule(lr){3-6}\cmidrule(lr){8-10}\cmidrule(lr){12-13}
Method & Clean & Q95 & Q85 & Q75 & Q50 & WebP 80 & $\times$0.5$^\dagger$ & $\times$0.75$^\dagger$ & $\times$1.25 & Social & \textbf{Avg.} & \textbf{Worst} \\
\midrule
\rowcolor{nfpblue!6}\methodname (ours) & \best{87.3} & \best{88.5} & \best{82.6} & \best{80.7} & \best{78.0} & \best{77.6} & \best{63.6} & \best{74.6} & \best{92.0} & \best{73.3} & \best{79.0} & \best{63.6} \\
\midrule
AEROBLADE~\cite{ricker2024aeroblade} & \second{79.0} & \second{77.8} & \second{70.7} & 62.6 & 50.5 & 52.9 & 59.2 & \second{63.4} & 55.6 & 46.4 & 59.9 & 46.4 \\
RIGID~\cite{he2024rigid} & 43.1 & 42.4 & 41.6 & 41.8 & 38.2 & 33.0 & 44.0 & 46.6 & 41.6 & 34.0 & 40.4 & 33.0 \\
WaRPAD~\cite{choi2025warpad} & 72.2 & 72.7 & 66.4 & \second{63.2} & \second{60.3} & \second{56.8} & \second{61.2} & 61.0 & \second{71.8} & \second{59.4} & \second{63.7} & \second{56.8} \\
FSD~\cite{nguyen2025fsd} & 38.1 & 23.0 & 24.6 & 37.8 & 33.5 & 24.0 & 30.0 & 28.2 & 17.9 & 48.0 & 29.7 & 17.9 \\
RealStats~\cite{zisman2026realstats} & 47.2 & 46.7 & 47.0 & 45.3 & 40.6 & 39.9 & 54.6 & 53.9 & 43.1 & 38.1 & 45.5 & 38.1 \\
\midrule
SPAI~\cite{karageorgiou2025spai} & \textcolor{refgray}{85.0} & \textcolor{refgray}{83.0} & \textcolor{refgray}{81.3} & \textcolor{refgray}{80.6} & \textcolor{refgray}{79.9} & \textcolor{refgray}{79.1} & \textcolor{refgray}{64.4} & \textcolor{refgray}{75.7} & \textcolor{refgray}{87.7} & \textcolor{refgray}{78.2} & \textcolor{refgray}{78.9} & \textcolor{refgray}{64.4} \\
B-Free~\cite{guillaro2025bfree} & \textcolor{refgray}{98.9} & \textcolor{refgray}{98.8} & \textcolor{refgray}{98.7} & \textcolor{refgray}{98.3} & \textcolor{refgray}{96.7} & \textcolor{refgray}{98.1} & \textcolor{refgray}{91.4} & \textcolor{refgray}{96.5} & \textcolor{refgray}{98.8} & \textcolor{refgray}{94.1} & \textcolor{refgray}{96.8} & \textcolor{refgray}{91.4} \\
Community Forensics~\cite{park2025commfor} & \textcolor{refgray}{99.4} & \textcolor{refgray}{99.3} & \textcolor{refgray}{99.0} & \textcolor{refgray}{98.7} & \textcolor{refgray}{96.8} & \textcolor{refgray}{98.1} & \textcolor{refgray}{97.8} & \textcolor{refgray}{98.9} & \textcolor{refgray}{99.5} & \textcolor{refgray}{97.7} & \textcolor{refgray}{98.4} & \textcolor{refgray}{96.8} \\
\bottomrule
\end{tabular}
  \end{adjustbox}
\end{table*}

\noindpar{The components under processing.}
\cref{tab:robustvariants} scores each component of \methodname under the same processing.
The log ratio of the finest level, $-\rho_0$, is the most robust score (average $85.0$, worst $66.2$), and it stays above $86$ at every JPEG quality.
$PE$ is instead the fragile component.
In particular, JPEG at quality $85$ or below erases the pixel-phase pattern and brings $PE$ to chance or below ($43$--$50$), while $SE$ alone keeps $88.6$ at quality $85$.
Under heavy compression, a deployment can therefore rely on $SE$ alone.

\begin{table*}[ht]
  \centering
  \caption{\textbf{The components under processing.}
  AUC (\%), averaged over the Core generators, on the same images as~\cref{tab:robust}, so that the last row equals the row of \methodname there.
  The best of each column is in \best{bold}.
  The rows of $\LRT$ and $-\rho_0$ read tiles of $T=512$\,px only, so they are scored on the generators whose processed images keep one.
  These are $7$ generators at $\times0.5$, and $9$ at $\times0.75$ and after the social-media chain.
  The other rows read smaller tiles and are scored on the generators of~\cref{tab:robust}.}
  \label{tab:robustvariants}
  \footnotesize
  \setlength{\tabcolsep}{4.2pt}
  \begin{adjustbox}{max width=\linewidth}
\begin{tabular}{lcccccccccccc}
\toprule
Score & Clean & Q95 & Q85 & Q75 & Q50 & WebP 80 & $\times$0.5 & $\times$0.75 & $\times$1.25 & Social & \textbf{Avg.} & \textbf{Worst} \\
\midrule
Log-likelihood ratio $\LRT$ (\cref{eq:lrt}) & 86.4 & 89.7 & 88.5 & 88.2 & 86.5 & 88.9 & 64.9 & 78.2 & 89.0 & 82.3 & 84.0 & 64.9 \\
Log ratio $-\rho_0$ (level $\ell=0$) & 88.4 & \best{91.1} & \best{89.5} & \best{89.2} & \best{86.9} & \best{89.0} & \best{66.2} & \best{80.1} & 90.0 & \best{83.0} & \best{85.0} & \best{66.2} \\
$SE$ alone & \best{89.3} & 90.9 & 88.6 & 87.7 & 83.2 & 84.0 & 58.9 & 73.3 & 90.0 & 73.2 & 81.1 & 58.9 \\
$PE$ alone & 81.8 & 70.7 & 49.8 & 42.9 & 47.4 & 58.6 & 62.0 & 61.8 & 77.7 & 60.3 & 59.0 & 42.9 \\
\rowcolor{nfpblue!6}\methodname ($s$) & 87.3 & 88.5 & 82.6 & 80.7 & 78.0 & 77.6 & 63.6 & 74.6 & \best{92.0} & 73.3 & 79.0 & 63.6 \\
\bottomrule
\end{tabular}
  \end{adjustbox}
\end{table*}

\noindpar{Noise and white-box attacks.}
\cref{tab:attack} perturbs the generated images only, which is the most direct way to fool a detector based on noise.
Gaussian noise with a standard deviation of $4$ grey levels ($36$\,dB) slightly lowers the performance of \methodname in terms of AUC ($87.6\to82.4$).
Camera-like noise does no better, since signal-dependent noise and a transplanted camera residual leave an AUC between $80.0$ and $86.6$.
Under the same Gaussian noise, the training-free baselines tend to be less performing than our method (\cref{tab:attack_base}).
The decision at $\alpha=0.05$ is more fragile than the ranking, because with the same noise the TPR falls from $24.6\%$ to $12.6\%$.
A white-box PGD attack (Projected Gradient Descent) makes \methodname underperform ($50$--$54$).

\begin{table}[ht]
  \centering
  \caption{\textbf{Perturbations and adversarial attacks on the generated images.}
  The first rows add blind noise, namely Gaussian noise with a standard deviation of $\sigma$ grey levels, signal-dependent noise that imitates a sensor, and a camera residual transplanted with weight $\gamma$.
  The following rows apply a white-box PGD attack with $30$ gradient steps against \methodname, where each pixel changes by at most $\epsilon$ grey levels.
  The last rows re-save the same images as JPEG at quality $95$.
  PSNR measures the change, and a higher value is less visible.
  AUC (\%) is averaged over the twelve Core generators ($200$ images each) against the photographs of $\mathcal D_{\mathrm{eval}}$.
  $\Delta$AUC is its change from the clean images, coloured from green (small) to vermilion (large).}
  \label{tab:attack}
  \scriptsize
  \setlength{\tabcolsep}{4pt}
\begin{tabular}{llccc}
\toprule
Attack & & PSNR (dB) & AUC & $\Delta$AUC \\
\midrule
none & & -- & 87.6 & -- \\
\midrule
Gaussian & $\sigma{=}1$ & 47.8 & 87.0 & \cellcolor{camgreen!43}$-0.6$ \\
 & $\sigma{=}2$ & 42.0 & 85.7 & \cellcolor{camgreen!38}$-1.8$ \\
 & $\sigma{=}4$ & 36.1 & 82.4 & \cellcolor{camgreen!27}$-5.1$ \\
 & $\sigma{=}8$ & 30.2 & 75.7 & \cellcolor{camgreen!2}$-11.8$ \\
\midrule
signal-dependent & level $2$ & 45.1 & 86.5 & \cellcolor{camgreen!41}$-1.1$ \\
 & level $4$ & 39.2 & 84.5 & \cellcolor{camgreen!34}$-3.1$ \\
 & level $8$ & 33.2 & 80.0 & \cellcolor{camgreen!18}$-7.6$ \\
\midrule
noise transplant & $\gamma{=}0.5$ & 41.3 & 86.6 & \cellcolor{camgreen!41}$-1.0$ \\
 & $\gamma{=}1$ & 35.5 & 84.8 & \cellcolor{camgreen!35}$-2.8$ \\
\midrule
white-box PGD & $\epsilon{=}1$ & 56.4 & 53.5 & \cellcolor{genred!55}$-34.0$ \\
 & $\epsilon{=}2$ & 53.7 & 50.0 & \cellcolor{genred!55}$-37.5$ \\
 & $\epsilon{=}4$ & 51.4 & 50.9 & \cellcolor{genred!55}$-36.6$ \\
\midrule
+ JPEG 95 & Gaussian $\sigma{=}2$ & 40.0 & 81.3 & \cellcolor{camgreen!23}$-6.2$ \\
 & Gaussian $\sigma{=}4$ & 35.0 & 75.5 & \cellcolor{camgreen!1}$-12.1$ \\
 & PGD $\epsilon{=}2$ & 41.7 & 62.0 & \cellcolor{genred!55}$-25.6$ \\
\bottomrule
\end{tabular}
\end{table}

\begin{table}[ht]
  \centering
  \caption{\textbf{Gaussian noise on the generated images, for \methodname and three training-free baselines.}
  AUC (\%), averaged over the Core generators, on the same images as \cref{tab:attack}.
  The last column is the loss from the clean images to $\sigma=4$.}
  \label{tab:attack_base}
  \scriptsize
  \setlength{\tabcolsep}{5pt}
  \begin{adjustbox}{max width=\linewidth}
\begin{tabular}{lcccc}
\toprule
Method & Clean & $\sigma{=}2$ & $\sigma{=}4$ & Drop at $\sigma{=}4$ \\
\midrule
\rowcolor{nfpblue!6}\methodname (ours) & \best{87.6} & \best{85.7} & \best{82.4} & 5.1 \\
\midrule
AEROBLADE~\cite{ricker2024aeroblade} & \second{79.0} & \second{71.8} & 57.4 & 21.6 \\
WaRPAD~\cite{choi2025warpad} & 68.9 & 64.0 & \second{57.5} & 11.4 \\
RIGID~\cite{he2024rigid} & 44.2 & 38.0 & 27.8 & 16.4 \\
\bottomrule
\end{tabular}
  \end{adjustbox}
\end{table}

\section{Ablations}
\label{supp:ablation}

This section studies the two pieces of evidence of \methodname separately.
We first verify on real data the behaviour of the variances $\lambda_\ell$ that \cref{sec:scale} describes (\cref{supp:lambda}).
We then compare the standardised log ratios $\tilde\rho_\ell$ of generated images with those of real images that differ from the photographs of $\mathcal D_{\mathrm{ref}}$ without being generated (\cref{supp:gen-vs-anomaly}).
Next, we ablate $SE$, by using it alone, one level at a time, and with different design choices (\cref{supp:abla-se}).
Finally, we evaluate $PE$, by reporting its sign, the contribution of its three terms, and the choice of the weight of its diagonal term (\cref{supp:phase_empirical}).

\subsection{Empirical Values of \texorpdfstring{$\lambda_\ell$}{lambda-l} and \texorpdfstring{$\lambda_{iid}$}{lambda-idd}}
\label{supp:lambda}

This section separates the ideal case that defines $\rho_\ell$ from what we measure on images.
The values reported here were measured after \methodname was designed, with the only aim of evaluating its internal quantities empirically, and none of them enter the method.
In the ideal case of \cref{sec:scale}, the values of $\uu_0$ are independent with equal variance, so the mean square of every level has the same expectation, which gives $\lambda_\ell=\lambda_{iid}$ and $\rho_\ell=0$ for all $\ell$.
We use this case only to fix the origin of $\rho_\ell$, and we do not assume that a camera photograph satisfies it.
Indeed, $\uu_0$ is not the sensor noise, but the residual of the log noise level of each block after a regression on texture and brightness, standardised within the tile (\cref{supp:field}).
The regression removes the part of the noise level that these two descriptors explain, while whatever else varies slowly across the tile remains in $\uu_0$, such as the scene content that the descriptors miss, defocus, and the spatially varying processing of the camera.
This remaining part is shared by neighbouring blocks, and it therefore raises $\lambda_\ell$ at the upper levels for every image, whether it is a photograph or a generated image.
For this reason, $SE$ does not compare $\rho_\ell$ with zero.
Instead, each $\rho_\ell$ is standardised with the mean $\mu_\ell^{\mathrm{ref}}$ and the standard deviation $\sigma_\ell^{\mathrm{ref}}$ of the photographs of $\mathcal D_{\mathrm{ref}}$ (\cref{eq:scale}), so that the null hypothesis is the profile of a camera photograph, and not that of independent blocks.
The direction of each term of \cref{eq:scale} is then a choice of alternative, which is made before any generated image is seen.
Specifically, PAVA preserves the weighted mean of the mean squares, so $\lambda_{iid}$ is the weighted mean of the ordered $\lambda_\ell$, and thus $\rho_0\le0\le\rho_{L-1}$ for every image.
An image whose neighbouring blocks share more of their residual than those of a photograph therefore has a lower $\rho_0$ and a higher $\rho_\ell$ at the upper levels, and the rest of this section checks a posteriori that generated images fall on that side.
To this end, \cref{tab:lambda} reports the median of $\lambda_\ell/\lambda_{iid}$ at each level of the quadtree
Since $\uu_0$ is standardised within each tile, its total sum of squares equals its total number of degrees of freedom, so $\lambda_{iid}=1$ for every image and the ratio coincides with $\lambda_\ell$.

\begin{table}[t]
  \centering
  \caption{\textbf{Median of $\lambda_\ell/\lambda_{iid}$ at each level.}
  The second header row gives the side of the regions at each level of the quadtree.
  The camera photographs are those of $\mathcal D_{\mathrm{eval}}$ ($555$ images).
  The generated images are those of the twelve Core generators, with $500$ images each, and six of them are also reported separately.}
  \label{tab:lambda}
  \scriptsize
  \setlength{\tabcolsep}{3pt}
  \begin{adjustbox}{max width=\columnwidth}
  \begin{tabular}{@{}lcccccc@{}}
    \toprule
    & $\ell=0$ & $1$ & $2$ & $3$ & $4$ & $5$ \\
    Images & $8$\,px & $16$ & $32$ & $64$ & $128$ & $256$ \\
    \midrule
    Camera & $0.76$ & $1.12$ & $2.05$ & $4.62$ & $11.99$ & $32.83$ \\
    Generated & $0.54$ & $1.14$ & $2.89$ & $8.40$ & $24.00$ & $64.64$ \\
    \midrule
    \quad SD 2 & $0.67$ & $1.19$ & $2.48$ & $5.87$ & $14.18$ & $35.93$ \\
    \quad Firefly & $0.62$ & $1.15$ & $2.56$ & $7.34$ & $19.75$ & $56.12$ \\
    \quad SD-XL & $0.52$ & $1.17$ & $3.00$ & $8.56$ & $24.76$ & $74.18$ \\
    \quad DALL$\cdot$E 3 & $0.49$ & $1.11$ & $3.14$ & $9.81$ & $28.74$ & $81.67$ \\
    \quad FLUX.1 schnell & $0.48$ & $1.15$ & $3.10$ & $9.24$ & $27.21$ & $82.26$ \\
    \quad Midjourney v5 & $0.47$ & $1.05$ & $2.96$ & $9.62$ & $33.79$ & $104.15$ \\
    \bottomrule
  \end{tabular}
  \end{adjustbox}
\end{table}

\noindpar{Camera photographs.}
If the values of $\uu_0$ were independent, $\lambda_\ell$ would be equal to $1$ at every level (\cref{sec:scale}).
This is not what we measure, since on the photographs of $\mathcal D_{\mathrm{eval}}$ the median grows from $0.76$ at $\ell=0$ to $32.8$ at $\ell=5$.
A likely reason is that the residual of a photograph still contains content that changes slowly across the tile, which adds variance to the higher levels.
For this reason, $SE$ does not compare $\rho_\ell$ with zero, but with the mean $\mu_\ell^{\mathrm{ref}}$ and the standard deviation $\sigma_\ell^{\mathrm{ref}}$ of the photographs in $\mathcal D_{\mathrm{ref}}$.

\noindpar{Generated images.}
On the twelve Core generators, $\lambda_0$ is lower than on photographs ($0.54$ against $0.76$), while $\lambda_\ell$ is higher from $\ell=2$ upwards, by a factor between $1.4$ and $2.0$.
At $\ell=1$, instead, the two groups have almost the same value ($1.14$ and $1.12$).
These are the two effects described in \cref{sec:scale}.
Neighbouring blocks share part of their residual, which lowers the variance at the finest level and raises it at the higher ones.
The size of the difference depends on the generator.
In particular, it is large for Midjourney v5, DALL$\cdot$E 3 and FLUX.1 schnell, and small for SD 2 and Firefly, which are also among the generators with the smallest terms of $SE$ (\cref{fig:supp_se_terms}).

\subsection{Comparisons of \texorpdfstring{$\rho_\ell$}{ro-l} values for generated vs anomaly}
\label{supp:gen-vs-anomaly}

An image can differ from the photographs of $\mathcal D_{\mathrm{ref}}$ without being generated, and we call such an image an anomaly.
This section compares the standardised log ratios $\tilde\rho_\ell$ of generated images with those of two kinds of anomalies.
The first are the photographs of $\mathcal D_{\mathrm{eval}}$ after common processing, and the second are the real images of the benchmarks collected in the wild.
\cref{tab:rho_anomaly} reports the median of $\tilde\rho_\ell$ for each group.

\begin{table}[t]
  \centering
  \caption{\textbf{Median of $\tilde\rho_\ell$ for generated images and for real images that differ from the photographic reference.}
  The first two rows are the photographs of $\mathcal D_{\mathrm{eval}}$ and the generated images of Core.
  The second group applies common processing to the photographs of $\mathcal D_{\mathrm{eval}}$, and the third group reports the real images of four benchmarks.
  The last two columns give the share of images (\%) above the $95$th percentile of $\mathcal D_{\mathrm{eval}}$ for $SE$ (\cref{eq:scale}) and for its two-sided version $\sum_{\ell=0}^{L-1}\tilde\rho_\ell^{\,2}$.}
  \label{tab:rho_anomaly}
  \scriptsize
  \setlength{\tabcolsep}{2.5pt}
  \begin{adjustbox}{max width=\columnwidth}
  \begin{tabular}{@{}lcccccccc@{}}
    \toprule
    & \multicolumn{6}{c}{Median of $\tilde\rho_\ell$} & \multicolumn{2}{c}{Above (\%)} \\
    \cmidrule(lr){2-7}\cmidrule(l){8-9}
    Images & $\ell=0$ & $1$ & $2$ & $3$ & $4$ & $5$ & $SE$ & 2-sided \\
    \midrule
    Camera & $0.27$ & $-0.04$ & $-0.06$ & $0.01$ & $0.05$ & $0.10$ & $5.0$ & $5.0$ \\
    Generated & $-1.38$ & $0.12$ & $1.20$ & $1.17$ & $0.95$ & $0.71$ & $53.7$ & $28.5$ \\
    \midrule
    JPEG 75 & $0.73$ & $-0.06$ & $-0.64$ & $-0.64$ & $-0.55$ & $-0.36$ & $0.4$ & $8.3$ \\
    WebP 80 & $0.41$ & $0.81$ & $-0.14$ & $-0.40$ & $-0.41$ & $-0.26$ & $1.8$ & $2.9$ \\
    Social chain & $0.57$ & $0.25$ & $-0.36$ & $-0.47$ & $-0.40$ & $-0.29$ & $0.5$ & $3.8$ \\
    Resized $\times1.25$ & $0.64$ & $-0.29$ & $-0.39$ & $-0.47$ & $-0.39$ & $-0.19$ & $1.3$ & $7.4$ \\
    Resized $\times0.75$ & $-0.17$ & $0.10$ & $0.38$ & $0.39$ & $0.35$ & $0.27$ & $15.0$ & $7.4$ \\
    Resized $\times0.5$ & $-0.66$ & $0.17$ & $0.75$ & $0.70$ & $0.55$ & $0.32$ & $34.4$ & $15.5$ \\
    \midrule
    \ofs & $0.60$ & $0.07$ & $-0.55$ & $-0.54$ & $-0.36$ & $-0.04$ & $0.2$ & $3.9$ \\
    OpenFake Reddit & $0.72$ & $-0.13$ & $-0.68$ & $-0.59$ & $-0.54$ & $-0.33$ & $2.6$ & $12.6$ \\
    WildRF & $0.49$ & $-0.01$ & $-0.39$ & $-0.34$ & $-0.19$ & $0.00$ & $5.9$ & $7.9$ \\
    SocialRF & $0.04$ & $0.02$ & $0.14$ & $0.20$ & $0.22$ & $0.27$ & $11.4$ & $6.8$ \\
    \bottomrule
  \end{tabular}
  \end{adjustbox}
\end{table}

\noindpar{Generated images deviate in one direction.}
On the Core generators, the median of $\tilde\rho_0$ is $-1.38$, while the medians of the levels from $\ell=2$ upwards are between $0.71$ and $1.20$.
Moreover, $\tilde\rho_0$ is negative in $93\%$ of these images, and $\tilde\rho_2$ and $\tilde\rho_3$ are positive in $94\%$.
The level $\ell=1$, instead, carries almost no difference (median $0.12$).

\noindpar{Most anomalies deviate in the opposite direction.}
JPEG compression, WebP compression, the social-media chain and upscaling raise $\tilde\rho_0$ and lower the levels from $\ell=2$ upwards.
The real images of \ofs, OpenFake Reddit and WildRF have the same profile.
These images are far from the photographic reference, but on the side that $\max(0,\cdot)$ sets to zero in \cref{eq:scale}.

\noindpar{Effect of $\max(0,\cdot)$.}
The two-sided sum $\sum_{\ell=0}^{L-1}\tilde\rho_\ell^{\,2}$ measures the distance from the photographic reference in any direction, as an anomaly detector would do.
At the threshold that reports $5\%$ of the photographs of $\mathcal D_{\mathrm{eval}}$, it reports $28.5\%$ of the Core images, against $53.7\%$ for $SE$.
It also reports more real images, namely $8.3\%$ against $0.4\%$ for JPEG at quality $75$, and $12.6\%$ against $2.6\%$ for the real images of OpenFake Reddit.
Keeping one direction per level therefore detects more generated images and reports fewer processed photographs.

\noindpar{Exceptions.}
Downscaling a photograph moves it in the same direction as generation.
At a factor of $0.5$, the median of $\tilde\rho_0$ is $-0.66$ and $SE$ reports $34.4\%$ of the photographs.
The real images of SocialRF are also reported more often by $SE$ ($11.4\%$) than by the two-sided sum ($6.8\%$).
In these cases, $SE$ alone cannot separate the photograph from a generated image.

\subsection{Ablation of Scale Evidence}
\label{supp:abla-se}

This section ablates Scale Evidence $SE$ (\cref{sec:scale}).
We first compare $SE$ alone with the test statistic $s$.
We then evaluate its terms one level at a time, and we change its design choices.
Finally, we study its behaviour on low-resolution images.

\noindpar{Considering $SE$ alone.}
\cref{tab:abla_components} uses $SE$ or $PE$ alone as the score.
$SE$ alone reaches a mean AUC of $81.5$ over the thirteen benchmarks, $PE$ alone $76.4$, and their combination $s$ reaches $83.6$.
$SE$ is the stronger of the two where the real images are camera originals (Core $89.3$ against $81.8$, DMimage $94.6$ against $82.2$).
It is also stronger on the images collected from social media (WildRF $82.7$ against $50.0$).
$PE$ is the stronger one on Community Forensics ($94.9$ against $86.5$), on the local edits, and on GenImage ($80.3$ against $67.3$).

\noindpar{One level at a time.}
\cref{tab:abla_scales} uses a single term of \cref{eq:scale} as the score.
The strongest single terms are those of levels $\ell=0$, $\ell=2$ and $\ell=3$, with a mean AUC of $80.3$--$80.4$ over twelve benchmarks, while the weakest is that of level $\ell=1$ ($56.9$).
Their sum, $SE$, reaches $82.7$.
No single level carries the evidence, which is why $SE$ compares the variance across all of them.

\noindpar{Design choices.}
\cref{tab:abla_design} changes one design choice of $SE$ at a time and reports the AUC of $s$.
With tiles of $T=256$\,px, the quadtree has $L=5$ levels instead of $L=6$, and the AUC on Core goes from $87.7$ to $85.3$.
With $16$\,px blocks, which also give $L=5$, it goes to $86.4$.
Without the regression of the noise level on texture and brightness (\cref{supp:field}), it goes to $85.6$.
Blocks of $4$\,px give $90.5$ on these uncompressed photographs.
We nevertheless keep $8$\,px blocks, which are aligned with the grid of JPEG compression, as shown in \cref{tab:abla_jpeg}.
With $4$\,px blocks, the FPR on real photographs saved as JPEG rises from at most $2.0\%$ to between $15.3\%$ and $74.9\%$.
On uncompressed photographs, instead, the two block sizes have a similar FPR ($1.6\%$ and $0.9\%$), which shows that the increase is caused by the grid of JPEG compression and not by the block size itself.

\noindpar{Low-resolution images.}
As stated in \cref{sec:scale}, $SE$ is limited on low-resolution images, whose quadtree has fewer levels.
\cref{tab:abla_genimage} reports GenImage, where most images are read through tiles of $T=256$ or $T=128$\,px.
$SE$ alone reaches $67.3$ on average, $PE$ alone $80.3$, and $s$ reaches $82.7$.
This is the case for which $PE$ was introduced (\cref{sec:phase}).
$PE$ works on single pixels and does not depend on the number of levels.

\begin{table*}[ht]
  \centering
  \caption{\textbf{$SE$ and $PE$ alone.}
    AUC (\%) on the images of \cref{tab:main} when $SE$ or $PE$ alone is used as the score, against their combination $s$.
    The first row is the AUC of \methodname in \cref{tab:main}.
    The best of each column is in \textbf{bold}.}
  \label{tab:abla_components}
  \scriptsize
  \setlength{\tabcolsep}{3pt}
  \begin{adjustbox}{max width=\linewidth}
\begin{tabular}{l*{14}{c}}
\toprule
Score & \rot{AEROBLADE (7)} & \rot{Playground v2.5} & \rot{Core (12)} & \rot{Comm. Forensics} & \rot{DMimage} & \rot{OpenFake-core (20)} & \rot{WildRF} & \rot{OpenFake Reddit} & \rot{SocialRF} & \rot{B-Free} & \rot{TGIF} & \rot{TGIF2-FLUX} & \rot{GenImage} & \rot{\textbf{Mean (13)}} \\
\midrule
\rowcolor{nfpblue!6}\methodname ($s$) & \textbf{99.8} & \textbf{99.9} & 87.3 & 91.8 & 89.4 & \textbf{92.8} & 79.6 & \textbf{81.8} & 68.6 & \textbf{73.9} & 59.0 & 79.9 & \textbf{82.7} & \textbf{83.6} \\
\midrule
$SE$ alone & 99.6 & 99.7 & \textbf{89.3} & 86.5 & \textbf{94.6} & 90.8 & \textbf{82.7} & 81.1 & \textbf{70.9} & 64.7 & 54.5 & 77.7 & 67.3 & 81.5 \\
$PE$ alone & 99.5 & 99.5 & 81.8 & \textbf{94.9} & 82.2 & 76.1 & 50.0 & 64.3 & 51.5 & 71.2 & \textbf{60.2} & \textbf{81.4} & 80.3 & 76.4 \\
\bottomrule
\end{tabular}%
  \end{adjustbox}
\end{table*}

\begin{table*}[ht]
  \centering
  \caption{\textbf{The terms of $SE$, one level at a time.}
    AUC (\%) when a single term of \cref{eq:scale} is used as the score.
    The term is $\max(0,-\tilde\rho_0)^2$ for $\ell=0$ and $\max(0,\tilde\rho_\ell)^2$ for $\ell\ge1$.
    The side of the regions of each level is given in brackets.
    The last row is their sum, $SE$.
    GenImage is not included, because its images are read through smaller tiles, which have fewer levels.
    The best of each column is in \textbf{bold}.}
  \label{tab:abla_scales}
  \scriptsize
  \setlength{\tabcolsep}{3pt}
  \begin{adjustbox}{max width=\linewidth}
\begin{tabular}{l*{13}{c}}
\toprule
Score & \rot{AEROBLADE (7)} & \rot{Playground v2.5} & \rot{Core (12)} & \rot{Comm. Forensics} & \rot{DMimage} & \rot{OpenFake-core (20)} & \rot{WildRF} & \rot{OpenFake Reddit} & \rot{SocialRF} & \rot{B-Free} & \rot{TGIF} & \rot{TGIF2-FLUX} & \rot{\textbf{Mean (12)}} \\
\midrule
$\ell=0$ ($8$\,px) & 96.8 & 98.7 & 87.1 & 83.4 & 92.9 & 88.1 & 79.4 & 76.2 & 68.3 & 62.2 & \textbf{55.4} & 75.2 & 80.3 \\
$\ell=1$ ($16$\,px) & 69.6 & 66.9 & 56.9 & 59.8 & 45.8 & 57.1 & 53.5 & 60.3 & 54.0 & 58.5 & 49.3 & 50.8 & 56.9 \\
$\ell=2$ ($32$\,px) & 97.3 & 98.9 & 86.2 & 83.8 & 90.5 & 89.7 & 79.9 & 77.5 & \textbf{71.7} & \textbf{67.4} & 52.0 & 68.5 & 80.3 \\
$\ell=3$ ($64$\,px) & 96.8 & 98.6 & 86.0 & 82.5 & 92.9 & 89.2 & 81.8 & 77.2 & 71.3 & 59.1 & 53.9 & 75.4 & 80.4 \\
$\ell=4$ ($128$\,px) & 93.1 & 97.0 & 80.4 & 80.5 & 90.2 & 83.5 & 77.7 & 74.3 & 67.5 & 54.1 & 53.3 & 74.8 & 77.2 \\
$\ell=5$ ($256$\,px) & 85.9 & 92.7 & 72.1 & 76.9 & 78.8 & 73.7 & 71.3 & 71.1 & 62.3 & 48.0 & 53.6 & 68.2 & 71.2 \\
\midrule
$SE$ (all levels) & \textbf{99.6} & \textbf{99.7} & \textbf{89.3} & \textbf{86.5} & \textbf{94.6} & \textbf{90.8} & \textbf{82.7} & \textbf{81.1} & 70.9 & 64.7 & 54.5 & \textbf{77.7} & \textbf{82.7} \\
\bottomrule
\end{tabular}%
  \end{adjustbox}
\end{table*}

\begin{table}[ht]
  \centering
  \caption{\textbf{Design choices of $SE$, one at a time.}
    AUC (\%) of $s$ when one choice of $SE$ is changed from the default.
    $L$ is the number of levels of the quadtree.
    For Core, the real images are the photographs of $\mathcal D_{\mathrm{eval}}$.
    For AEROBLADE and Playground v2.5, they are the full-resolution RAISE photographs (\cref{supp:protocol}).
    Every variant has its own reference statistics.}

  \label{tab:abla_design}
  \scriptsize
  \setlength{\tabcolsep}{3pt}
  \begin{adjustbox}{max width=\columnwidth}
\begin{tabular}{lcccc}
\toprule
Variant & $L$ & Core & AEROBLADE & Playground \\
\midrule
default ($8$\,px blocks, $512$\,px tiles) & 6 & 87.7 & 99.3 & 99.4 \\
\midrule
$4$\,px blocks & 7 & 90.5 & 99.2 & 99.6 \\
$16$\,px blocks & 5 & 86.4 & 98.6 & 99.3 \\
$256$\,px tiles & 5 & 85.3 & 99.0 & 99.3 \\
residual = pixel $-$ $3{\times}3$ mean & 6 & 87.3 & 99.1 & 99.2 \\
no noise-level regression & 6 & 85.6 & 97.9 & 97.6 \\
linear regression & 6 & 87.1 & 99.1 & 99.0 \\
green channel & 6 & 88.6 & 99.0 & 99.4 \\
luminance & 6 & 88.4 & 99.3 & 99.3 \\
mean of the three channel scores & 6 & 88.6 & 99.2 & 99.5 \\
tiles shifted by $4$\,px & 6 & 89.6 & 99.1 & 99.6 \\
variances not constrained to increase & 6 & 87.7 & 99.3 & 99.4 \\
\bottomrule
\end{tabular}%
  \end{adjustbox}
\end{table}

\begin{table}[ht]
  \centering
  \caption{\textbf{Block size and JPEG compression.}
    FPR (\%) at $\alpha=0.05$ on real photographs, with $8$\,px and with $4$\,px blocks.
    Each block size has its own reference statistics and its own calibration, built from uncompressed photographs.
    The score is the term of level $\ell=0$ in \cref{eq:scale}, which is the term that the block size changes.
    It is read on at most four centre tiles.}

  \label{tab:abla_jpeg}
  \scriptsize
  \setlength{\tabcolsep}{3pt}
  \begin{adjustbox}{max width=\columnwidth}
\begin{tabular}{lcc}
\toprule
Real photographs & $8$\,px blocks & $4$\,px blocks \\
\midrule
RAISE originals, not compressed & 1.6 & 0.9 \\
\midrule
RAISE, JPEG quality $95$ & 0.5 & 17.5 \\
RAISE, JPEG quality $85$ & 0.4 & 28.1 \\
RAISE, JPEG quality $75$ & 0.2 & 28.8 \\
RAISE, JPEG quality $50$ & 0.0 & 15.3 \\
RAISE, halved and JPEG quality $85$ & 2.0 & 74.9 \\
\midrule
Smartphone photographs (JPEG) & 1.1 & 36.2 \\
DOCCI photographs (JPEG) & 1.9 & 57.7 \\
\bottomrule
\end{tabular}%
  \end{adjustbox}
\end{table}

\begin{table}[ht]
  \centering
  \caption{\textbf{$SE$ and $PE$ on low-resolution images.}
    AUC (\%) on GenImage, per generator.
    Most images are read through tiles of $T=256$ or $T=128$\,px, which give $L=5$ or $L=4$ levels.
    The first row is the row of \methodname in \cref{tab:det_genimage}.
    The best of each column is in \textbf{bold}.}
  \label{tab:abla_genimage}
  \scriptsize
  \setlength{\tabcolsep}{3pt}
  \begin{adjustbox}{max width=\columnwidth}
\begin{tabular}{l*{8}{c}}
\toprule
Score & \rot{ADM} & \rot{BigGAN} & \rot{GLIDE} & \rot{Midjourney} & \rot{SD 1.5} & \rot{VQDM} & \rot{Wukong} & \rot{\textbf{Mean (7)}} \\
\midrule
\rowcolor{nfpblue!6}\methodname ($s$) & 93.7 & 67.0 & 73.3 & \textbf{87.4} & \textbf{92.2} & 74.3 & \textbf{91.2} & \textbf{82.7} \\
\midrule
$SE$ alone & 56.3 & 55.3 & 48.8 & 77.3 & 87.9 & 58.6 & 87.2 & 67.3 \\
$PE$ alone & \textbf{95.7} & \textbf{69.9} & \textbf{81.7} & 82.8 & 78.5 & \textbf{76.9} & 76.8 & 80.3 \\
\bottomrule
\end{tabular}%
  \end{adjustbox}
\end{table}

\subsection{Empirical Evaluation of Phase Evidence}
\label{supp:phase_empirical}

This section verifies empirically what \cref{sec:phase} states, namely that $PE$ tends to be positive for a generated image and negative for a camera photograph, on the images of \cref{tab:main}.
The signs of the three terms of \cref{eq:phase} are not estimated from generated images.
They follow from how the row, column, and diagonal patterns arise (\cref{supp:phase}), and they are fixed before any generated image is tested.
The weight $\tfrac14$ of the diagonal term, instead, is a hyperparameter of \methodname, and we show that its range follows from the photographs of $\mathcal D_{\mathrm{ref}}$ alone.
For each weight $\omega$, we compute the $95$th percentile of $PE$ on a part of $\mathcal D_{\mathrm{ref}}$ and apply it as a threshold to the part left out, where the expected FPR is $5\%$ (\cref{tab:phase_weight_ref}).
When we leave out one camera source, the FPR is closest to $5\%$ at $\omega=\tfrac1{16}$ ($5.2\%$), while it is $8.5\%$ without the diagonal term and $9.0\%$ at $\omega=1$.
When we leave out one version of resolution and compression, it is lowest at $\omega=\tfrac12$ ($12.6\%$), against $25.7\%$ without the diagonal term and $22.1\%$ at $\omega=4$.
The best weights are therefore positive and below one, namely $\tfrac1{16}$ across cameras and $\tfrac12$ across processing.
The weight $\tfrac14$ lies between them, with $6.8\%$ and $15.2\%$, respectively.
We also note that $\tfrac14$ is the share of the pixels of the $2{\times}2$ cell at which red, or blue, is measured by the colour filter array.
In these two channels, the diagonal pattern is thus produced by one position out of four, which is consistent with a reduced weight for the diagonal term, although we do not derive the value directly from it.
In the following, we report the sign of $PE$ on camera photographs and on generated images, and then the contribution of its three terms.

\begin{table}[ht]
  \centering
  \caption{\textbf{Weight of the diagonal term, on the photographs of $\mathcal D_{\mathrm{ref}}$ alone.}
    For each weight $\omega$ of the diagonal term in \cref{eq:phase}, the $95$th percentile of $PE$ is computed on a part of $\mathcal D_{\mathrm{ref}}$ and applied as a threshold to the part left out.
    We report the highest FPR (\%) over the parts left out, which are either the three camera sources (RAISE, HDR+, MIT-Adobe FiveK) or the eight versions of resolution and compression.
    The expected value is $5\%$.
    The best of each row is in \textbf{bold}, and the shaded column is the weight used by \methodname.
    No generated image is used.}
  \label{tab:phase_weight_ref}
  \scriptsize
  \setlength{\tabcolsep}{3.5pt}
  \begin{adjustbox}{max width=\columnwidth}
\begin{tabular}{lccc>{\columncolor{nfpblue!6}}ccccc}
\toprule
Part left out & $\omega=0$ & $\tfrac1{16}$ & $\tfrac18$ & $\tfrac14$ & $\tfrac12$ & $1$ & $2$ & $4$ \\
\midrule
Camera source & 8.5 & \textbf{5.2} & 6.2 & 6.8 & 7.8 & 9.0 & 10.8 & 12.3 \\
Resolution and compression & 25.7 & 18.5 & 17.2 & 15.2 & \textbf{12.6} & 13.1 & 18.4 & 22.1 \\
\bottomrule
\end{tabular}%
  \end{adjustbox}
\end{table}

\noindpar{Sign of $PE$.}
\cref{tab:phase_sign} reports the share of images with a negative and with a positive $PE$.
On the camera photographs of $\mathcal D_{\mathrm{eval}}$, the diagonal coherence $\operatorname{coh}(P^{\mathrm{diag}})$ is large, while $\operatorname{coh}(P^{\mathrm{row}})$ and $\operatorname{coh}(P^{\mathrm{col}})$ are close to zero, so $PE$ is negative.
Only $18.9\%$ of these photographs have $PE>0$, and only $0.5\%$ of the full-resolution RAISE photographs.
In generated images, the diagonal coherence is absent, and $PE$ is positive.
For example, $84.5\%$ of the Core images have $PE>0$.
The tendency has exceptions on both sides.
Among the photographs, those of HDR+, which merge a burst of frames, have a weak diagonal coherence, and $41.0\%$ of them have $PE>0$.
Among the generators, SD-XL has a negative row coherence, and only $16.4\%$ of its images have $PE>0$.
The real images of the other benchmarks are not camera originals.
They were downscaled or re-compressed, which removes the diagonal pattern (\cref{sec:phase}).
Their $PE$ is close to zero, and it is positive in $84$--$88\%$ of the images.
On these benchmarks, $PE$ separates real and generated images by the size of the row and column coherences, not by its sign.

\noindpar{Terms of $PE$.}
\cref{tab:phase_terms} uses one term of \cref{eq:phase} at a time as the score.
Which term carries the evidence depends on the real images.
When they are camera originals, it is the diagonal term (AEROBLADE $99.9$, Core $78.7$).
The row and column terms alone are below chance there ($20.9$ and $22.3$ on AEROBLADE).
The reason is that camera photographs also have a small positive row and column coherence.
When the real images have lost the diagonal pattern, the evidence is in the row and column terms (\ofs $70.5$ and $69.7$, B-Free $69.0$ and $60.1$).
In that case, the diagonal term alone is not able to maintain performance ($35.9$ on \ofs).
Over the twelve benchmarks, the row, column, and diagonal terms alone reach a mean AUC of $46.6$, $48.0$, and $64.2$, respectively.
Their combination $PE$ reaches $76.0$.
$PE$ does not achieve good results alone on WildRF ($50.0$), whose real and generated images were both re-compressed by the social platforms.

\begin{table}[ht]
  \centering
  \caption{\textbf{Sign of $PE$.}
    Share of images with $PE<0$ and with $PE>0$ (\%).
    The camera photographs are those of $\mathcal D_{\mathrm{eval}}$, by source, and the full-resolution RAISE photographs (\cref{supp:protocol}).
    $n$ is the number of images.}
  \label{tab:phase_sign}
  \scriptsize
  \setlength{\tabcolsep}{3pt}
  \begin{adjustbox}{max width=\columnwidth}
\begin{tabular}{lrcc}
\toprule
Images & $n$ & $PE<0$ & $PE>0$ \\
\midrule
\multicolumn{4}{l}{\emph{Camera photographs}} \\
$\mathcal D_{\mathrm{eval}}$, all sources & 555 & 81.1 & 18.9 \\
\quad RAISE (a) & 157 & 96.2 & 3.8 \\
\quad RAISE (b) & 56 & 98.2 & 1.8 \\
\quad HDR+ & 222 & 59.0 & 41.0 \\
\quad FiveK & 120 & 94.2 & 5.8 \\
RAISE, full resolution & 550 & 99.5 & 0.5 \\
\midrule
\multicolumn{4}{l}{\emph{Generated images}} \\
Core (12) & 6{,}000 & 15.5 & 84.5 \\
\quad SD 1.3 & 500 & 13.0 & 87.0 \\
\quad SD 1.4 & 500 & 9.2 & 90.8 \\
\quad SD 2 & 500 & 3.6 & 96.4 \\
\quad SD-XL & 500 & 83.6 & 16.4 \\
\quad Midjourney v5 & 500 & 5.6 & 94.4 \\
\quad DALL$\cdot$E 3 & 500 & 5.0 & 95.0 \\
\quad DALL$\cdot$E 2 & 500 & 13.8 & 86.2 \\
\quad Firefly & 500 & 1.0 & 99.0 \\
\quad Kandinsky 2.1 & 500 & 12.6 & 87.4 \\
\quad Sana & 500 & 24.4 & 75.6 \\
\quad SD 3.5 M & 500 & 5.2 & 94.8 \\
\quad FLUX.1 s & 500 & 9.2 & 90.8 \\
AEROBLADE (7) & 5{,}950 & 12.5 & 87.5 \\
Playground v2.5 & 500 & 6.4 & 93.6 \\
OpenFake-core (20) & 2{,}502 & 8.2 & 91.8 \\
GenImage (7) & 3{,}500 & 12.6 & 87.4 \\
\midrule
\multicolumn{4}{l}{\emph{Real images of the other benchmarks}} \\
OpenFake-core (DOCCI) & 1{,}000 & 11.6 & 88.4 \\
WildRF & 1{,}054 & 12.4 & 87.6 \\
OpenFake Reddit & 1{,}500 & 14.6 & 85.4 \\
SocialRF & 1{,}000 & 13.4 & 86.6 \\
GenImage & 3{,}481 & 15.7 & 84.3 \\
\bottomrule
\end{tabular}%
  \end{adjustbox}
\end{table}

\begin{table*}[ht]
  \centering
  \caption{\textbf{The terms of $PE$, one at a time.}
    AUC (\%) on the images of \cref{tab:main} when one term of \cref{eq:phase} is used as the score.
    The three terms are the coherence of the row pattern, that of the column pattern, and the opposite of that of the diagonal pattern.
    The last row is $PE$.
    GenImage is not included because its images are read through tiles of different sizes and $PE$ is ranked within each size.
    The best of each column is in \textbf{bold}.}
  \label{tab:phase_terms}
  \scriptsize
  \setlength{\tabcolsep}{3pt}
  \begin{adjustbox}{max width=\linewidth}
\begin{tabular}{l*{13}{c}}
\toprule
Score & \rot{AEROBLADE (7)} & \rot{Playground v2.5} & \rot{Core (12)} & \rot{Comm. Forensics} & \rot{DMimage} & \rot{OpenFake-core (20)} & \rot{WildRF} & \rot{OpenFake Reddit} & \rot{SocialRF} & \rot{B-Free} & \rot{TGIF} & \rot{TGIF2-FLUX} & \rot{\textbf{Mean (12)}} \\
\midrule
$\operatorname{coh}(P^{\mathrm{row}})$ & 20.9 & 16.2 & 45.8 & 34.4 & 45.2 & 70.5 & 45.8 & \textbf{64.4} & 47.3 & 69.0 & 56.5 & 43.2 & 46.6 \\
$\operatorname{coh}(P^{\mathrm{col}})$ & 22.3 & 28.9 & 46.1 & 35.7 & 46.9 & 69.7 & 49.4 & 62.2 & \textbf{53.3} & 60.1 & 57.5 & 43.5 & 48.0 \\
$-\operatorname{coh}(P^{\mathrm{diag}})$ & \textbf{99.9} & \textbf{99.9} & 78.7 & 82.2 & 78.7 & 35.9 & 48.0 & 36.4 & 45.7 & 38.6 & 46.7 & 79.1 & 64.2 \\
\midrule
$PE$ & 99.5 & 99.5 & \textbf{81.8} & \textbf{94.9} & \textbf{82.2} & \textbf{76.1} & \textbf{50.0} & 64.3 & 51.5 & \textbf{71.2} & \textbf{60.2} & \textbf{81.4} & \textbf{76.0} \\
\bottomrule
\end{tabular}%
  \end{adjustbox}
\end{table*}

\section{Explainability}
\label{supp:explain}

This section supports the explanations of \cref{sec:explainability}.
It describes how each part of \methodname enables to understand a decision.
We first show at which scales $SE$ finds its evidence (\cref{supp:exp_se}).
We then show what the three terms of $PE$ measure and where in the image they are found (\cref{supp:phaseops}).
Finally, we apply the three queries to more images (\cref{supp:queries_more}).

\subsection{Explainability of Scale Evidence}
\label{supp:exp_se}

$SE$ is a sum of $L$ terms, one for each level $\ell=0,\ldots,L-1$ of the quadtree (\cref{eq:scale}).
The terms therefore tell at which scales an image departs from a camera photograph.
With tiles of $T=512$\,px, as in this section, $L=6$.

\begin{figure}[t]
  \centering
  \includegraphics[width=\linewidth]{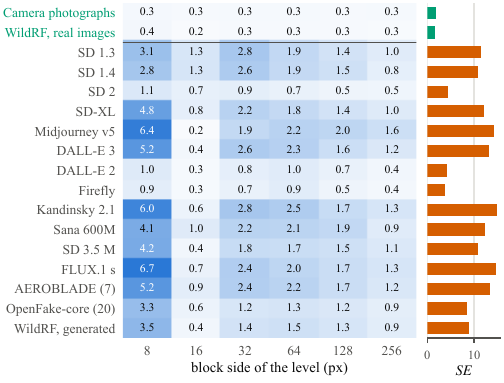}
  \caption{\textbf{Terms of $SE$ per group of images.}
  The left panel reports the mean of each term of \cref{eq:scale}, by the side of the regions of its level.
  The right panel reports the mean $SE$.
  The camera photographs are those of $\mathcal D_{\mathrm{eval}}$.
  Real images are in green and generated images in orange.}
  \label{fig:supp_se_terms}
\end{figure}

\noindpar{Terms per group of images.}
In \cref{fig:supp_se_terms}, we report the mean of each term for the camera photographs of $\mathcal D_{\mathrm{eval}}$ and for each group of generated images.
This shows how much each level contributes to the value of $SE$, and therefore to the decision.
On camera photographs, every term is about $0.3$, and none stands out.
The real images of WildRF behave in the same way.
On the other hand, on generated images, the largest term is the one of level $\ell=0$, which reaches $6.7$ for FLUX.1 schnell, $6.4$ for Midjourney v5 and $6.0$ for Kandinsky 2.1.
The levels from $\ell=2$ to $\ell=4$ follow, with terms between $1.4$ and $2.8$ for most generators.
The level $\ell=1$ is the weakest (at most $1.3$).
This is the same order found when each term is used alone as the score (\cref{tab:abla_scales}).
The generators with the lowest $SE$ are SD 2, DALL$\cdot$E 2 and Firefly.
All their terms are small (at most $1.1$), and these are also the generators on which $SE$ separates least.

\begin{figure*}[t]
  \centering
  \includegraphics[width=\linewidth]{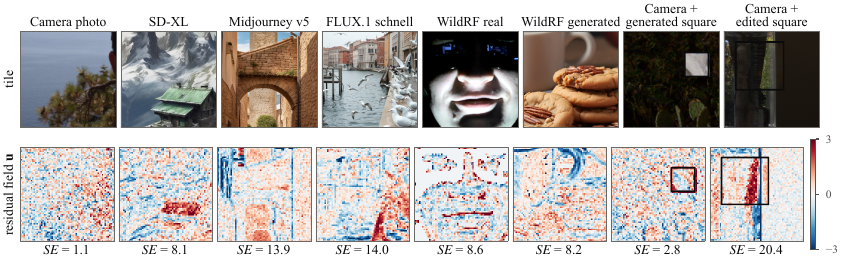}
  \caption{\textbf{Residual field of typical images.}
  The tile of $T=512$\,px and its residual field $\uu_0$ ($64\times64$ blocks) with the $SE$ of the tile.
  The black outline marks the pasted region.}
  \label{fig:supp_se_fields}
\end{figure*}

\noindpar{Residual field of typical images.}
In \cref{fig:supp_se_fields} we show the residual field $\uu_0$ from which the terms are computed, for the image with the median $s$ of each group.
The field of the camera photograph looks like independent noise, as neighbouring blocks have unrelated values, and $SE$ is $1.1$.
The fields of the generated images contain regions where neighbouring blocks share the same sign.
These regions follow the content of the image, and $SE$ is between $8.1$ and $14.0$; whereas, when a generated square is pasted into a camera photograph, the field changes inside the square, and $SE$ is $2.8$.
$SE$ can also be high on a real image; in the WildRF example, a dark and partly saturated image shared on a social platform can have a misleading score, as is $SE=8.6$.
This agrees with the higher FPR measured on WildRF (\cref{tab:det_wild}).

\subsection{Explainability of Phase Evidence}
\label{supp:phaseops}

$PE$ combines three coherences (\cref{eq:phase}); therefore, we look at them separately, first per group of images and then per region of an image.

\begin{figure*}[t]
  \centering
  \includegraphics[width=\linewidth]{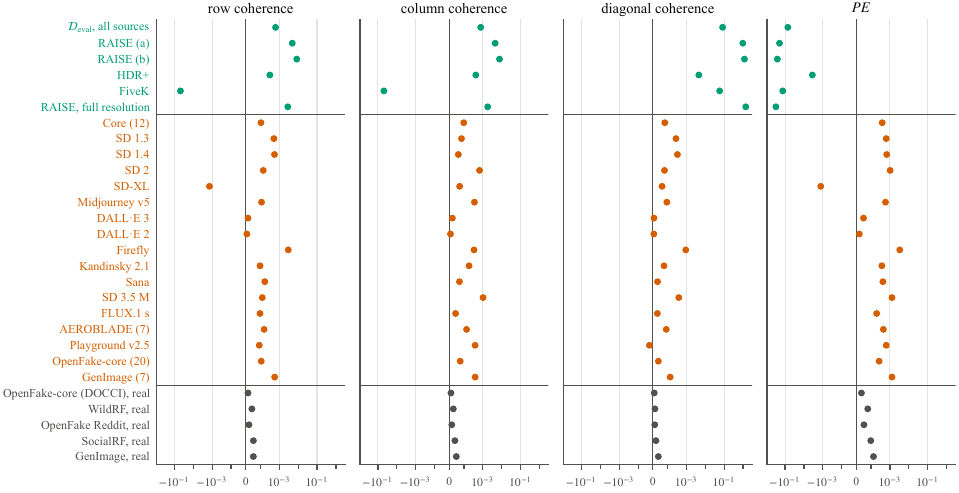}
  \caption{\textbf{The three coherences of $PE$ per group of images.}
  Median of the row, column, and diagonal coherence of \cref{eq:phase} and of $PE$.
  The axis is linear within $\pm10^{-4}$ and logarithmic outside.
  Camera photographs are in green, generated images in orange, and the real images of the other benchmarks in grey.
  The images are the same as in \cref{tab:phase_sign}.}
  \label{fig:supp_pe_coherences}
\end{figure*}

\noindpar{The three coherences.}
In \cref{fig:supp_pe_coherences} we reports the median of $\operatorname{coh}(P^{\mathrm{row}})$, $\operatorname{coh}(P^{\mathrm{col}})$ and $\operatorname{coh}(P^{\mathrm{diag}})$.
It is clear that diagonal coherence has large values only on camera photographs, showing how it is mainly dependent on the demosaicing patterns.
It is close to zero on generated images and on photographs that were downscaled or re-compressed.
This is consistent with a trace left by the demosaicing of the camera~\cite{gallagher2008demosaicing,popescu2005cfa} during the colour reconstruction of the camera, and it is what makes $PE$ negative on photographs.
On generated images, the row and column coherences are small but positive for almost every generator.
Their diagonal coherence is of the same small size and enters \cref{eq:phase} with a weight of $\tfrac14$, so $PE$ is positive.
However, the figure also shows the exceptions of \cref{tab:phase_sign}.
The processing removes the trace of the camera, and therefore $PE$ in these cases is unable to return a clear difference between camera images and generated ones.

\begin{figure*}[t]
  \centering
  \includegraphics[width=\linewidth]{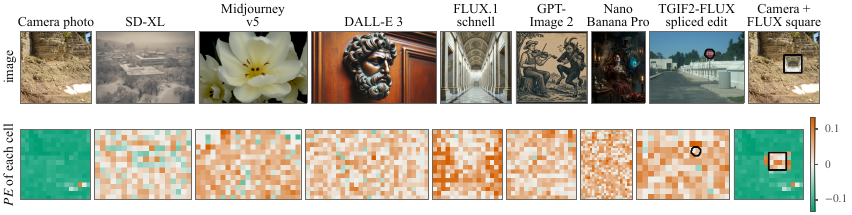}
  \caption{\textbf{$PE$ of each window of $64\times64$ pixels.}
  Green marks a negative $PE$, as in a camera photograph.
  Orange marks a positive $PE$, as in a generated image.
  The axis is linear within $\pm0.005$ and logarithmic outside.
  The black outline marks the edited region.}
  \label{fig:supp_pe_maps}
\end{figure*}

\noindpar{Where $PE$ is found.}
\cref{fig:supp_pe_maps} computes $PE$ separately in each window of $64\times64$ pixels.
It is visible how, in the camera photograph, almost every window is negative, while
in the generated images, most windows are positive, without a visible relation to the content.
In the photograph with a pasted FLUX.1 square, the windows of the square are positive, and the surrounding ones stay negative, so the map is able to locate the square.

\subsection{More Examples of the Queries}
\label{supp:queries_more}

\begin{figure*}[t]
  \centering
  \includegraphics[width=0.78\linewidth]{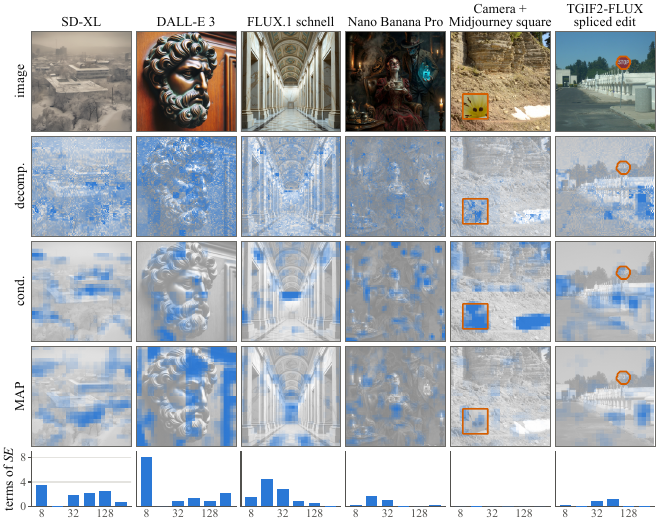}
  \caption{\textbf{More examples of the queries.}
  The rows are as in \cref{fig:explainqueries}, with the same colour ranges.
  The columns show the image with the median $s$ of four more generators, a camera photograph with a pasted $256$\,px Midjourney v5 square, and a spliced edit of TGIF2-FLUX.
  The last row reports the terms of $SE$ of the image, by the side of the regions of each level (px).
  The orange outline marks the edited region.}
  \label{fig:supp_queries_more}
\end{figure*}

\cref{fig:supp_queries_more} applies the three queries of \cref{sec:explainability} to six images that are not in \cref{fig:explainqueries}, with the same colour ranges.
Under each image, we report the terms of $SE$, where the last row gives the scales of $SE$, and the maps give the regions.

On the four generated images, the decomposition spreads over the whole image and, in particular, is strongest for SD-XL, DALL$\cdot$E 3, and FLUX.1 schnell, which have a high $SE$ ($10.6$ to $13.3$), and weaker for Nano Banana Pro ($SE=3.3$).
The terms differ between generators.
The evidence of DALL$\cdot$E 3 is mostly at level $\ell=0$, whereas that of FLUX.1 schnell is mostly at levels $\ell=1$ and $\ell=2$.
The conditional and the MAP mark the regions that differ from the rest of the same image.

The last image is a spliced edit of TGIF2-FLUX.
In this case, none of the queries follow the edited region.
The queries describe how the noise of an image departs from that of a camera photograph, and when the image was processed before the edit, its noise is no longer that of a camera.
Therefore, the edited region does not differ enough from its surroundings to be located.

\end{document}